\documentclass[letterpaper]{article} %
\usepackage{aaai2027}  %
\usepackage[hyphens]{url}  %
\usepackage{graphicx} %
\usepackage{natbib}  %
\usepackage{caption} %
\usepackage{algorithm}
\usepackage{algorithmic}

\usepackage{newfloat}
\usepackage{listings}
\DeclareCaptionStyle{ruled}{labelfont=normalfont,labelsep=colon,strut=off} %
\floatstyle{ruled}
\newfloat{listing}{tb}{lst}{}
\floatname{listing}{Listing}

\usepackage{booktabs}

\usepackage{amsmath,amssymb,amsthm,mathtools}
\usepackage{amsfonts,bm}
\usepackage{multirow}
\usepackage{array}
\usepackage{tikz}
\usepackage[capitalize,noabbrev]{cleveref}
\usetikzlibrary{positioning,arrows.meta,calc}

\newcommand{\proofappendixsubsection}[2]{%
  \subsection{#1}%
  \label{#2}%
}

\def\eqref#1{equation~\ref{#1}}

\def\1{\bm{1}}

\newcommand{\vv}[1]{\boldsymbol{#1}}

\DeclareMathAlphabet{\mathsfit}{\encodingdefault}{\sfdefault}{m}{sl}
\SetMathAlphabet{\mathsfit}{bold}{\encodingdefault}{\sfdefault}{bx}{n}

\newcommand{\R}{\mathbb{R}}

\newcommand{\softplus}{\mathrm{softplus}}

\newcommand{\mat}[1]{\mathbf{#1}}

\theoremstyle{plain}
\newtheorem{theorem}{Theorem}
\newtheorem{proposition}[theorem]{Proposition}
\newtheorem{corollary}[theorem]{Corollary}

\theoremstyle{definition}

\newtheoremstyle{italicremarkstyle}%
  {\topsep}{\topsep}%
  {\itshape}{}%
  {\bfseries}{.}%
  { }{}
\theoremstyle{italicremarkstyle}
\newtheorem{remark}[theorem]{Remark}
\newtheorem{lemma}[theorem]{Lemma}

\crefname{theorem}{Theorem}{Theorems}
\Crefname{theorem}{Theorem}{Theorems}
\crefname{proposition}{Proposition}{Propositions}
\Crefname{proposition}{Proposition}{Propositions}
\crefname{lemma}{Lemma}{Lemmas}
\Crefname{lemma}{Lemma}{Lemmas}
\crefname{corollary}{Corollary}{Corollaries}
\Crefname{corollary}{Corollary}{Corollaries}
\crefname{definition}{Definition}{Definitions}
\Crefname{definition}{Definition}{Definitions}
\crefname{remark}{Remark}{Remarks}
\Crefname{remark}{Remark}{Remarks}

\title{An Information Bottleneck in Pairwise Neural Distance Estimation: \\ From Simulation Success to Biological Data}
\author{
    Mahtab Alizadeh Vandchali  \equalcontrib,
    Ziyun Guang \equalcontrib,
    Nicolae Sapoval,\\
    Zhi Yan,
    Luay Nakhleh,
    Anastasios Kyrillidis
}
\affiliations{
    Department of Computer Science, Rice University\\
    Houston, Texas, USA\\
    \{ma202, cg105, nsapoval, zy20, nakhleh, anastasios\}@rice.edu
}

\begin{document}

\maketitle

\begin{abstract}
Phylogenetic reconstruction infers evolutionary relationships among taxa. Distance-based methods build a tree from pairwise distances estimated from molecular sequences. Neural estimators can be highly accurate on simulated data, but their empirical generalization remains incompletely characterized. On $1.71$ million in-distribution simulated pairs, our column-wise Transformer reduces mean squared error by a factor of $2.6$ relative to IQ-TREE. Yet across $418$ mammalian and arthropod sub-alignments, Jukes--Cantor (JC) agrees more closely than Phyloformer, FIREFLY, and seven pair-encoder variants with per-MSA IQ-TREE GTR$+\Gamma_4$ distance estimates and yields more concordant tree topologies. These estimates are model-based references, not observable truth. We decompose the target mean squared error of the
simulation-optimal predictor into two terms: an information ceiling (how much the pairwise input can reveal) and a shift between the simulated and empirical distributions. 
To evaluate generalization without model-based references, we add controlled tests with known distances: on codon-model simulations, encoders trained on GTR simulations still trail JC in correlation and tree accuracy, while on non-reversible simulations, training on the matching process reverses this comparison.
A fixed MLP using eight pairwise features explains only part of the variance in true distances, and adding alignment-level context raises that share substantially. Two classical results explain why this is difficult: without an external rate calibration, the rate of evolution cannot be separated from elapsed time, while JC's mismatch fraction already ranks true distances correctly under any fixed time-reversible model. Together, these results point to two contributing causes: limited pairwise information and simulation-to-reality mismatch, without identifying either as the sole cause or ruling out model-capacity effects. Richer alignment-level context and better-matched simulation are two distinct routes forward; whether either closes the gap on real data remains open. 
\end{abstract}
\begin{links}
    \link{Code}{https://github.com/Cathy-Guang/Neural-Distance-Estimation}
\end{links}

\section{Introduction}
\label{sec:intro}

Distance-based phylogenetics constructs a tree from a matrix of pairwise evolutionary distances. Given accurate distances, the Neighbor-Joining (NJ) algorithm \citep{saitou1987neighborjoining} recovers the correct topology in polynomial time, with formal guarantees when estimation error is bounded \citep{atteson1999neighborjoining}. The quality of the inferred tree therefore reduces to the quality of the estimated distances, and for fifty years, the standard approach has been to assume a parametric substitution model (e.g. JC \citep{jukes1969evolution}, HKY \citep{hasegawa1985dating}, or GTR \citep{tavare1986gtr}) and invert the observed sequence divergence through the model's transition probabilities.
These models make likelihood computation tractable by assuming stationarity, reversibility, and homogeneity (SRH): a fixed equilibrium composition, detailed balance, and a common substitution process across lineages. In real data these assumptions may be violated---by lineage-specific biases, GC-biased gene conversion, selection shifts, and CpG hypermutation \citep{bird1980dna,foster2004modeling}---which can bias distance estimates and inferred topology \citep{galtier1995inferring}. Simulation-trained estimators can instead learn distances under richer processes, provided the simulations capture that heterogeneity.
Deep learning (DL) is attractive because forward simulation under complex evolutionary models is inexpensive, yielding millions of labeled training pairs without requiring a closed-form distance correction. A growing body of work has pursued this idea. \citet{liu2020deeped} introduced convolutional distance estimators. \citet{nesterenko2025phyloformer} proposed Phyloformer, which processes entire multiple sequence alignments (MSAs) through axial self-attention. \citet{rosenzweig2025neural} showed that compact S-networks suffice to approximate classical distance functions on simulated data. Broader neural-task context appears in Appendix~\ref{app:related_work}.

On simulated benchmarks, DL methods can outperform classical baselines on selected simulated metrics. 
Yet most report limited or no real-data evaluation \citep{braichenko2025phylomeetsdl, zhu2025critical}, leaving the magnitude and causes of the sim-to-real gap open.

This paper quantifies this gap with a column-wise pair-encoder Transformer ($664$k parameters) and seven training variants spanning three losses and two sampling schemes. We compare this baseline method with Phyloformer\footnote{The published Phyloformer weights are amino-acid--specific; we retrain its DNA variant on the same simulated corpus (\cref{sec:baselines}).} and FIREFLY \citep{gao2025firefly}, as well as classical approaches under JC and GTR$+\Gamma_4$ models. Evaluation spans five regimes: a large corpus ($1.71\times10^6$) of simulated sequence pairs; an exact-label OOD CODON simulation; two biological corpora ($250$ OrthoMaM mammalian \citep{scornavacca2019orthomam} and $168$ 1KITE arthropod \citep{misof2014insect} sub-alignments); and seven simulated SRH-violation \citep{naser2019prevalence} stress tests.

On the all-taxa in-distribution GTR simulation, our best variant trained on squared error achieves $2.6\times$ lower MSE than IQ-TREE \citep{nguyen2015iqtree}; on the matched panel, Phyloformer also wins MSE and correlation. A different variant, one trained for relative rather than absolute error, produces the best pair-encoder NJ trees in the all-taxa comparison, although JC remains best on correlation and topology. On biological data, ground-truth distance is unobservable: relative to per-MSA IQ-TREE GTR$+\Gamma_4$ estimates---a reference, not observable truth---JC outperforms every tested neural method in Pearson correlation ($r$), Spearman correlation ($\rho$), and normalized Robinson--Foulds distance (nRF), and has the highest MSA-level head-to-head win rate. Three adaptation attempts do not close the tested OrthoMaM ranking gap; for the GTR-trained pair encoders, reference-free CODON and the combined SRH condition reproduce the reversal (\cref{sec:results}).

We organize this evidence around two contributors. Classically, without a rate calibration, pairwise statistics cannot separate the rate-scale gauge from elapsed time (Proposition~\ref{prop:nonident}); after unit-rate normalization, within a fixed irreducible, time-reversible process, JC preserves true-distance ranks and never overestimates true distance (\cref{thm:rank,thm:underest,thm:underest_quant}). More generally, an exact squared-loss decomposition splits target risk into a representation-dependent information ceiling and a simulation-to-target conditional shift (\cref{thm:conditional-shift}): the oracle and FIREFLY probe the first, although FIREFLY also changes architecture and pretraining, and exact-label CODON and matched non-reversibility training probe the second. These probes identify neither population term, and we prove neither the required finite-$L$ separation nor its persistence; no result makes JC target-optimal for arbitrary biological processes (Corollary~\ref{cor:positive-measure}; Appendices~\ref{app:classical_theory},~\ref{app:conditional_shift_full}).

\section{Background}
\label{sec:background}

\subsection{Distance estimation under CTMC}
\label{sec:ctmc}

DNA evolution is modeled as a continuous-time Markov chain (CTMC) on $\Sigma=\{A,C,G,T\}$ with rate matrix $\mat Q$, where $Q_{ab}\ge0$ for $a\ne b$, $Q_{aa}=-\sum_{b\ne a}Q_{ab}$, and $\mat P(t)=e^{\mat Q t}$. For irreducible $\mat Q$ (all states communicate), $\vv\pi$ is the unique positive stationary distribution, $\vv\pi^\top\mat Q=0$; time reversibility requires detailed balance, $\pi_aQ_{ab}=\pi_bQ_{ba}$. Evolutionary distance is $d=\mu(\mat Q)t$, where $\mu(\mat Q)=-\sum_a\pi_aQ_{aa}$; we use the conventional unit-rate normalization $\mu(\mat Q)=1$, hence $d=t$. The full definitions and labeled normalization equations appear in Appendix~\ref{app:ctmc_background}.

Under Jukes--Cantor (JC; \citealt{jukes1969evolution}), all substitution rates and nucleotide frequencies are equal. If $p$ is the observed mismatch fraction, its ML distance is
\begin{equation}\label{eq:jc}
\hat{d}_{\mathrm{JC}}(p)  =  -\tfrac{3}{4}\ln\bigl(1 - \tfrac{4}{3} p\bigr).
\end{equation}
This zero-parameter correction accounts for unobserved multiple substitutions at the same site.

GTR uses six exchangeabilities and four equilibrium frequencies and is commonly paired with discrete-Gamma among-site rate variation \citep{felsenstein1981evolutionary}; IQ-TREE fits GTR+$\Gamma$ jointly to an MSA and extracts pairwise ML distances. JC and GTR impose stationarity, reversibility, and homogeneity (SRH: stable composition, detailed balance, and a common lineage process); violations can bias model-based distances and motivate data-driven alternatives \citep{naser2019prevalence}.

\section{Methods}
\label{sec:methods}

\subsection{Architecture}
\label{sec:architecture}

We use a $664{,}129$-parameter column-wise pair encoder that jointly embeds each aligned nucleotide pair, contextualizes alignment columns with a three-layer, four-head Transformer, mean-pools valid positions, and maps the result through a two-layer MLP to a non-negative distance. The architecture schematic, full equations, parameter accounting, and symmetry checks appear in Appendix~\ref{app:architecture}; Appendix~\ref{app:M_aux} specifies the auxiliary-feature extension.

\subsection{Training corpus}
\label{sec:training_corpus}

\textbf{Primary simulated corpus.} The corpus contains $448$ Yule trees simulated under GTR$+\Gamma$ and split at the tree level into $300/73/75$ training/validation/test trees; after filtering, the training partition supplies $5{,}697{,}363$ leaf-pair examples, and four test trees with malformed alignments are excluded from the evaluation. Labels are generating-tree path lengths, not estimates from JC or IQ-TREE. Training distances have mean $0.31$ and median $0.18$, and only $3.6\%$ exceed $1.4$, leaving the high-divergence 1KITE regime sparsely represented. Appendix~\ref{app:dataset_simulation_details} gives the generator, filtering, split, and distance distribution.

\textbf{SRH stress-test corpora.} We additionally construct seven corpora spanning a clean baseline; separate violations of stationarity, reversibility, homogeneity, and rate constancy (heterotachy); CpG context dependence; and a combined condition. Each contains $10^4$ MSAs of $14$ taxa with strong rate heterogeneity ($\alpha=0.5$); Appendix~\ref{app:srh_generation} and Table~\ref{tab:srh_conditions} give the full conditions and generation details.

\subsection{Model variants and training}
We train seven variants spanning three losses and two sampling schemes under a common optimizer protocol; full variant and training details are given in Appendix Tables~\ref{tab:variants} and~\ref{tab:training}.

\subsection{Baselines}
\label{sec:baselines}

\textbf{Jukes--Cantor.} We compute the mismatch fraction $p$ over valid sites and apply \cref{eq:jc}, defined for $p\in[0,\tfrac34)$. Saturated pairs are omitted from the common pair set for every method; Appendix~\ref{app:saturation} gives the details and the tree-reconstruction exception.

\textbf{IQ-TREE GTR$+\Gamma_4$.} We fit IQ-TREE~2 \citep{nguyen2015iqtree} independently to each MSA under a four-rate-class discrete-Gamma GTR model; its maximum-likelihood pairwise distances serve as both the IQ-TREE baseline and the biological reference. Appendix~\ref{app:iqtree_config} documents commands and distance extraction.

\textbf{Phyloformer-DNA.} Because the published Phyloformer weights are amino-acid--specific, we retrain its DNA variant from scratch on the same simulated corpus using the published recipe, without a separate exhaustive hyperparameter sweep. This controls the training data; because architecture, loss, and optimization differ, we do not interpret the comparison as an architecture-only ablation. The retrained model attains the best matched-GTR MSE ($0.019$) and Pearson correlation ($r=0.852$), confirming competent training (Appendix Table~\ref{tab:matched_eval}). Its $O(N^2L)$ memory restricts the all-taxa simulated comparison, but every biological sub-alignment has at most $30$ taxa, so Phyloformer receives full taxon width on biological data. Appendix~\ref{app:training} gives the full reproduction and computational details.

\textbf{FIREFLY.} FIREFLY is a full-MSA Transformer with a phylogenetic-bias module in column attention. We evaluate its released broadly pretrained weights rather than retraining on our GTR corpus, so it changes both available MSA context and training distribution; we therefore treat it as a robustness probe, not a controlled architecture ablation, and attribute its behavior to neither factor alone. It runs at full taxon count on CODON but exhausts memory on the longest GTR alignments, explaining its absence from the all-taxa GTR panel of \cref{tab:simulation_summary}; Appendix~\ref{app:training} gives model and scaling details.

\textbf{Log-det / paralinear.} Log-det \citep{steel1994recovering,lockhart1994recovering} and paralinear \citep{lake1994reconstructing} distances are appendix-only auxiliary controls rather than primary baselines (Remark~\ref{rmk:beyond_rev}; Appendix~\ref{app:control}).

\subsection{Evaluation protocol}
\label{sec:eval_protocol}

\textbf{Datasets.} We evaluate on $(i)$ the held-out GTR evaluation set ($71$ trees; $1{,}708{,}890$ all-taxa pairs, or $126{,}120$ pairs under the matched $\le30$-taxon protocol---full width for $N\le30$ and a $30$-taxon subsample otherwise); $(ii)$ curated OrthoMaM v12 mammalian ortholog sub-alignments \citep{scornavacca2019orthomam} ($250$ sub-alignments, $50$ genes, $8$--$30$ taxa, mean $d\approx0.18$); $(iii)$ 1KITE arthropod ortholog sub-alignments \citep{misof2014insect} ($168$ sub-alignments, $106$ genes, $8$--$30$ taxa, mean $d\approx1.42$, between the training distribution's $95$th and $99$th percentiles); $(iv)$ seven SRH stress tests ($10^4$ MSAs each); and $(v)$ an out-of-distribution codon corpus ($71$ trees, $355$ nucleotide MSAs; Appendix~\ref{app:codon_corpus}). Thus OrthoMaM and 1KITE probe low- and high-divergence biological regimes, respectively.

\textbf{Reference status.} GTR, SRH, and CODON pairs use exact generating-tree path lengths. Biological ground truth is unobservable, so OrthoMaM and 1KITE use per-MSA IQ-TREE GTR$+\Gamma_4$ maximum-likelihood distances: biological ``agreement'' therefore means agreement with that reference, not known accuracy on truth. Any reference misspecification is inherited by the comparison; Appendix~\ref{app:model_adequacy} reports model-adequacy and codon-aware checks.

\textbf{Metrics and aggregation.} We report Pearson $r$, Spearman $\rho$, MSE, MAE, the scale ratio $\bar{\hat d}/\bar d$,\footnote{The scale ratio $\bar{\hat d}/\bar d=(\sum_i \hat d_i)/(\sum_i d_i)$ is the mean predicted distance divided by the mean true (or, on biological data, reference) distance, pooled across all pairs; it measures systematic multiplicative bias in the distance scale---$1$ is unbiased, below $1$ underestimation, above $1$ overestimation.} and nRF of NJ trees against the reference tree \citep{saitou1987neighborjoining,robinson1981comparison}; the oracle additionally reports $R^2$. Correlation, error, and nRF metrics are computed within each MSA and then averaged, whereas Scale is pooled across all pairs. Appendix~\ref{app:evaluation_protocol} gives full definitions, including nRF normalization and the appendix-only H2H statistic.

\textbf{Fairness and inference.} Except for explicitly captioned encoder-specific exclusions, every method uses the same valid pair set within each comparison. On biological data, JC and IQ-TREE use full alignments while neural inputs are capped at $L=2000$,
affecting $32.0\%$ of OrthoMaM and $28.6\%$ of
1KITE alignments, with mean column losses of
$9.9\%$ and $5.9\%$, respectively; under uniform $L=2000$, JC retains its Pearson/Spearman advantage over two tested pairwise variants (Appendix~\ref{app:apples_to_apples}). Bootstrap $95\%$ intervals use $10^3$ gene-level, not pair-level, resamples; significance uses paired Wilcoxon signed-rank tests with Holm--Bonferroni correction. Appendix~\ref{app:evaluation_protocol} gives the complete conventions.

\section{Results}
\label{sec:results}

\subsection{Neural methods win in-distribution MSE}
\label{sec:simulated}

\Cref{tab:simulation_summary} summarizes the all-taxa evaluation on $1.71\times 10^6$ simulated test pairs, with all displayed methods evaluated on the same pair set. The best variant ($\mathcal{M}_{\mathrm{MSE}+}$, squared-error loss with bin-balanced sampling) achieves MSE = 0.034: $2.6\times$ lower than IQ-TREE (0.089) and $6.1\times$ lower than JC (0.208). For tree reconstruction, $\mathcal{M}_{\mathrm{log}+}^{\mathrm{MRE}}$ (bin-balanced log-distance loss, relative-error fine-tuned) produces the best pair-encoder NJ trees (nRF = 0.433), beating IQ-TREE (0.531) but not JC (0.420). Despite matching the nominal GTR$+\Gamma$ generator, IQ-TREE has the largest nRF in this evaluation.

No single pair-encoder variant dominates all metrics: $\mathcal{M}_{\mathrm{MSE}+}$ minimizes MSE, $\mathcal{M}_{\mathrm{log}}$ (log-distance loss, uniform sampling) maximizes correlation, and $\mathcal{M}_{\mathrm{log}+}^{\mathrm{MRE}}$ yields the best pair-encoder NJ trees. 
Complete per-variant and distance-stratified GTR results appear in Appendix Table~\ref{tab:full_eval}.

On the matched GTR evaluation under the $\le30$-taxon protocol, Phyloformer achieves the lowest MSE ($0.019$) and highest correlation ($r=0.852$); both full-MSA models improve on every pairwise variant in nRF, but neither passes JC (JC $0.381$, FIREFLY $0.385$, Phyloformer $0.391$, best pairwise $0.393$; Appendix Table~\ref{tab:matched_eval}). JC, Phyloformer, and the pair encoders use $126{,}120$ pairs; FIREFLY uses $126{,}005$ because its encoder drops a few unencodable sequences.

\subsection{Out-of-distribution simulation: the neural advantage is model-specific}
\label{sec:codon}
We design this regime to separate biological and reference-estimation noise from out-of-distribution effects. We generate sequences under a process the models were never trained on, reusing the GTR test-tree topologies and nominal alignment widths, with exact ground-truth distances.

Because a codon model acts on nucleotide triplets rather than as the four-state, site-independent process GTR assumes, it changes the generative process rather than merely reparameterizing the training distribution, giving a controlled out-of-distribution check. We reuse the same $71$ test-tree topologies with branch lengths rescaled $3\times$ (codon branch lengths are substitutions per codon) and simulate under a codon model, yielding $355$ nucleotide-DNA MSAs with exact tree-path labels and no biological or reference-estimation noise. Full generator, replication, rounding, and distance-scale details appear in Appendix~\ref{app:codon_corpus}.

\begin{table}[t]
\centering
\renewcommand{\arraystretch}{1.1}
\footnotesize
\setlength{\tabcolsep}{14pt}
\begin{tabular}{@{}lccc@{}}
\toprule
\textbf{Method} & \textbf{MSE} & \textbf{Pearson $r$} & \textbf{nRF} \\
\midrule
\multicolumn{4}{@{}l}{\emph{(a) In-distribution GTR, all taxa}} \\
\midrule
JC & 0.208 & \textbf{0.846} & \textbf{0.420} \\
IQ-TREE GTR$+\Gamma$ & 0.089 & 0.689 & 0.531 \\
$\mathcal{M}_{\mathrm{MSE}+}$ & \textbf{0.034} & 0.806 & 0.465 \\
$\mathcal{M}_{\mathrm{log}}$ & 0.038 & 0.823 & 0.445 \\
$\mathcal{M}_{\mathrm{log}+}^{\mathrm{MRE}}$ & 0.039 & 0.816 & 0.433 \\
\midrule
\multicolumn{4}{@{}l}{\emph{(b) Out-of-distribution CODON, all taxa}} \\
\midrule
JC & 32.37 & \textbf{0.934} & \textbf{0.325} \\
FIREFLY & \textbf{30.20} & 0.932 & 0.339 \\
$\mathcal{M}_{\mathrm{MSE}}$ & 33.84 & 0.826 & 0.387 \\
$\mathcal{M}_{\mathrm{log}+}^{\mathrm{MRE}}$ & 34.19 & 0.831 & 0.374 \\
\bottomrule
\end{tabular}
\caption{Simulation reversal. (a) In-distribution GTR ($71$ all-taxa trees): pair encoders win MSE; JC wins $r$ and nRF. (b) Out-of-distribution CODON ($71$ trees, $355$ MSAs; exact patristic labels): every GTR-trained pair encoder trails JC; FIREFLY has lower MSE and near-matched $r$. Memory limits keep full-MSA baselines out of (a) (matched appendix). Each panel uses a common pair set and shows only the pairwise variants best on some metric, so displayed variants differ ($\mathcal{M}_{\mathrm{MSE}}$: squared-error, uniform; names in Table~\ref{tab:variants}). CODON branches are $\approx 3\times$ the nucleotide scale (distances reach $\approx 6.4$), so cross-panel MSE is not comparable; (b) drops $112$ JC-saturated pairs. Per-variant, matched, and distance-stratified results in Appendix~\ref{app:full_simulation_results}. Bold marks the best per complete panel.}
\label{tab:simulation_summary}
\end{table}

Under this controlled shift, the ranking changes sharply. JC attains the best correlation ($r = 0.934$) and topology (nRF $= 0.325$), its MSE trailing only FIREFLY; all six headline GTR-trained pair-encoder variants are worse on every metric, despite beating JC by $\approx 6\times$ on in-distribution GTR MSE (\cref{tab:simulation_summary}). The matched comparison is sharpest: Phyloformer wins matched-GTR MSE ($0.019$) and correlation ($r = 0.852$), yet loses to the zero-parameter JC on CODON. FIREFLY---broadly pretrained and never fit to our GTR corpus---is the exception, attaining the lower MSE in both CODON protocols while nearly matching JC on correlation and trailing it only marginally on topology. For the GTR-trained pair encoders, this reversal is consistent with sensitivity to training-distribution mismatch rather than biological or reference-estimation noise alone; FIREFLY's differing representation and pretraining prevent attributing its robustness to either factor. Complete per-variant and matched results appear in Appendix Tables~\ref{tab:codon_eval} and~\ref{tab:codon_matched}.

\subsection{Real data: JC matches the IQ-TREE reference more closely than neural methods}
\label{sec:realdata}

\Cref{tab:biological_summary} summarizes the empirical reversal: the in-distribution neural advantage does not transfer, and JC agrees more closely with the reference than any tested neural method on every headline correlation and topology metric. \Cref{fig:reversal_heatmap} (\cref{app:reversal}) visualizes the cross-regime pattern for six pair encoders and Phyloformer-DNA.

On OrthoMaM (mammals, low divergence), JC's correlations far exceed those of the best pairwise neural variant ($\mathcal{M}_{\mathrm{log}+}^{\mathrm{MRE}}$), and its NJ trees essentially match the IQ-TREE reference while clearly beating every pairwise neural method on topology. On 1KITE (arthropods, high divergence), the gap widens---JC's correlation lead over the best pairwise variant grows sharply. Full-MSA methods narrow it, and FIREFLY is the strongest neural method on both corpora, but it still trails JC on correlation and tree topology (Table~\ref{tab:biological_summary}).

\begin{table}[t]
\centering
\renewcommand{\arraystretch}{1.1}
\footnotesize
\setlength{\tabcolsep}{10pt}
\begin{tabular}{@{}lcccc@{}}
\toprule
\textbf{Method} & \shortstack{\textbf{Pearson}\\\textbf{$r$}} & \shortstack{\textbf{Spearman}\\\textbf{$\rho$}} &
\textbf{Scale} & \textbf{nRF} \\
\midrule
\multicolumn{5}{@{}l}{\emph{(a) OrthoMaM}} \\
\midrule
\shortstack[l]{IQ-TREE\\NJ} & 1.000 & 1.000 & 1.00 & \textbf{0.190} \\
JC & \textbf{0.991} & \textbf{0.996} & 0.77 & 0.198 \\
$\mathcal{M}_{\mathrm{log}+}^{\mathrm{MRE}}$ & 0.910 & 0.917 & 1.33 & 0.287 \\
Phyloformer & 0.870 & 0.857 & 7.85 & 0.352 \\
FIREFLY & 0.963 & 0.952 & 1.14 & 0.256 \\
\midrule
\multicolumn{5}{@{}l}{\emph{(b) 1KITE}} \\
\midrule
\shortstack[l]{IQ-TREE\\NJ} & 1.000 & 1.000 & 1.00 & \textbf{0.395} \\
JC & \textbf{0.971} & \textbf{0.981} & 0.38 & \textbf{0.426} \\
$\mathcal{M}_{\mathrm{log}+}^{\mathrm{MRE}}$ & 0.754 & 0.729 & 0.55 & 0.604 \\
Phyloformer & 0.795 & 0.785 & 1.55 & 0.500 \\
FIREFLY & 0.893 & 0.886 & 1.09 & 0.485 \\
\bottomrule
\end{tabular}
\caption{Biological summary. OrthoMaM ($250$ sub-alignments, $50$ genes) and 1KITE ($168$ sub-alignments, $106$ genes), with per-MSA IQ-TREE GTR$+\Gamma_4$ references. Pearson $r$, Spearman $\rho$, and nRF are averaged per MSA; Scale is pooled. JC and IQ-TREE use full alignments, whereas neural methods use $L=2000$. Uniform $L=2000$ preserves JC's Pearson/Spearman advantage over two tested pairwise variants; full-MSA baselines and topology are not re-evaluated (Appendix~\ref{app:apples_to_apples}). Full per-variant and H2H results appear in Appendix~\ref{app:full_biological_results}.}
\label{tab:biological_summary}
\end{table}

Scale behavior is consistent with, but does not isolate, training-distribution mismatch: pair encoders regress toward the training-distance regime, FIREFLY is near unity but changes representation and pretraining together, and Phyloformer is severely miscalibrated on OrthoMaM. Detailed ratios and reproduction checks appear in Appendix Tables~\ref{tab:orthomam} and~\ref{tab:onekite} and Appendix~\ref{app:phyloformer_scale}.

The reference choice raises a central question: \textit{since JC is a restriction of GTR, is the apparent win partly an artefact of using a GTR-based IQ-TREE estimate as the proxy?} Parametric-bootstrap and codon-aware re-reference checks narrow but do not flip the gap, while a non-GTR reference remains untested (Appendices~\ref{app:model_adequacy} and~\ref{app:reference_choice}).

On OrthoMaM and CODON, JC retains its pooled
Spearman advantage over all seven pair encoders
below both the approximate 75th and 90th percentiles
of training distances ($0.351$ and $0.870$,
respectively), with clustered $95\%$ confidence
intervals for the advantage over the best encoder
entirely above zero. CODON distances are divided
by three for pair selection.

After post-hoc affine scale correction, JC retains lower pooled MSE than every tested neural method on OrthoMaM and 1KITE; this is a scale/offset sensitivity analysis, not held-out calibration (Appendix~\ref{app:saturation}).

All $28$ tested JC-versus-pair-encoder correlation comparisons are significant at $p < 10^{-5}$ (Holm--Bonferroni corrected). %

\subsection{Feature ablation with a fixed MLP}
\label{sec:oracle}

To probe model capacity and information content, we train a small oracle MLP ($13 \to 256 \to 128 \to 64 \to 1$, $\approx$45K parameters) on 13 features (eight pairwise, five MSA-level), systematically ablating feature groups (\cref{tab:oracle}). 

\begin{table}[t]
\centering
\renewcommand{\arraystretch}{1.15}
\footnotesize
\setlength{\tabcolsep}{18pt}
\begin{tabular}{@{}lcc@{}}
\toprule
\textbf{Feature set} & \textbf{MSE} & $R^2$ \\
\midrule
Single-site (3: JC, $p$, Ti/Tv) & 1.002 & 0.48 \\
All pairwise (8 features) & 0.995 & 0.48 \\
MSA only (5 features) & 1.462 & 0.24 \\
\textbf{All 13 features} & \textbf{0.454} & \textbf{0.76} \\
\midrule
Transformer $3.44$M params) & 0.407 & {0.79} \\
\bottomrule
\end{tabular}
\caption{Feature ablation with a fixed MLP on a simulated corpus of $75{,}002$ trees without SRH violations. Adding MSA features raises $R^2$ from $0.48$ to $0.76$ and reduces MSE $2.2\times$. }
\label{tab:oracle}
\end{table}
The results in \cref{tab:oracle} provide a finite-model empirical proxy for the information ceiling. The four MLP rows share one draw of $200{,}000$ training and $50{,}000$ validation pairs; each ran once, without a fixed training seed, and is scored on the validation pairs that also determined early stopping. 
Adding $k$-mer features to JC, $p$-distance, and Ti/Tv
leaves $R^2$ unchanged at $0.48$.
Adding five MSA-level features (mean column entropy, fraction of invariant columns, mean and standard deviation of pairwise JC, number of taxa) raises $R^2$ $1.58\times$ to 0.76 and reduces MSE $2.2\times$. The MSA context disambiguates whether low sequence similarity reflects genuinely large distance (in a slowly-evolving tree) or substitution saturation (in a fast-evolving tree).

On a separate, smaller corpus without SRH violations,
we repeated the ablation across five training seeds
with fixed data, splits, and optimization settings.
Adding MSA features improved held-out test $R^2$
in all five runs, raising the mean from
$0.685\pm0.003$ to $0.781\pm0.008$
(mean $\pm$ SD across seeds).

This finite-model result is consistent with a data bottleneck, but is not a direct estimate of the Bayes ceiling. It connects to the information bottleneck of \cref{sec:theory}: pairwise statistics are limited under model misspecification, and richer MSA-level context can expose additional information. The separately trained $3.44$M-parameter Transformer uses the same corpus and split, receives all 13 features plus raw sequences and per-site conservation,
and is evaluated on $100{,}000$ test pairs.

\subsection{Robustness and boundary controls}
\label{sec:structural}
\label{sec:srh}
\label{sec:ensemble}
\label{sec:control}

On OrthoMaM, fine-tuning raises Pearson $r$ from $0.910$ to $0.945$ but remains below JC's $0.991$; held-out isotonic calibration and residual-over-JC regression likewise do not recover JC's rankings (Appendices~\ref{app:calibration}, \ref{app:finetuning}, and~\ref{app:residual_jc}). JC has the highest correlation in all seven fixed-training SRH tests (Appendix~\ref{app:srh_generation}). With training matched to the tested non-reversible process within $\gamma_{\mathrm{eff}}\le0.23$, neural models reverse the comparison ($r\approx0.90$ versus $0.81$; Appendix~\ref{app:srh_depth}). The tree-space-ruggedness scores of Pythia~\citep{haag2025pythia2} also do not support a simple test-harder-than-train explanation (Appendix~\ref{app:difficulty}). At $L=2000$, raw mismatch $p$ remains ahead of the best pairwise neural variant in Spearman $\rho$ on OrthoMaM ($0.990$ versus $0.948$) and 1KITE ($0.817$ versus $0.733$), showing that JC's logarithmic correction is unnecessary for the rank advantage and supporting a role for no learned training-distribution dependence (Appendix~\ref{app:control}). Across $50$ OrthoMaM MSAs, disagreement among the seven variants tracks absolute IQ-TREE-reference error (mean $r=0.64$) but is not calibrated predictive uncertainty (Appendix~\ref{app:ensemble}).

\section{Why does JC win? A theoretical analysis}
\label{sec:theory}

\subsection{Simulation-to-reference conditional shift}
\label{sec:conditional-shift}

The empirical reversal has two distinct possible sources: the model input may omit information needed to determine distance, and the conditional mapping learned from simulations may differ from the mapping required at evaluation. We make this separation explicit and then connect each term to a targeted experiment.

\medskip \noindent \textbf{Setup.}
For sequence length \(L\), let \(\mathcal D_L^0\) and \(\mathcal D_L^\star\) be the simulation-training and target laws over a model input \(Z_L\) and distance label \(Y_L\). Here \(Z_L\) is exactly the information supplied to the estimator: an aligned pair together with any auxiliary summary features for our variants, versus full-MSA context for a joint model. 

The aligned columns enter our encoder through the joint nucleotide-pair embedding of Section~\ref{sec:architecture}. The label \(Y_L\) is the true path distance in simulation and the IQ-TREE GTR+\(\Gamma_4\) reference on biological data. 

Assume \(Y_L\in[0,T]\), fix a bounded measurable version of \(m_L^0\) on the target support (the sufficient support condition is \(\mathcal D^\star_{L,Z}\ll\mathcal D^0_{L,Z}\)), and define
\[
\begin{aligned}
m_L^0(z)&=\mathbb E_0[Y_L\mid Z_L=z],\\
m_L^\star(z)&=\mathbb E_\star[Y_L\mid Z_L=z],\\
\mathcal R_\star(f)&=\mathbb E_\star[(f(Z_L)-Y_L)^2].
\end{aligned}
\]

\begin{theorem}[Target-risk decomposition under conditional shift]
\label{thm:conditional-shift}
The target risk of the population-optimal simulation-trained squared-loss
predictor \(m_L^0\) decomposes as
\[
\begin{aligned}
\mathcal R_\star(m_L^0)
&=
\underbrace{
  \mathbb E_\star[
    \operatorname{Var}_\star(Y_L\mid Z_L)]}
_{\textnormal{target Bayes risk for fixed \(Z_L\)}}\\
&\quad\quad\quad+
\underbrace{
  \mathbb E_\star[
    (m_L^0(Z_L)-m_L^\star(Z_L))^2]}
_{\textnormal{simulation--target conditional shift}}.
\end{aligned}
\]

Equivalently, \(m_L^\star\) is the minimum-risk predictor using \(Z_L\), and the excess risk of \(m_L^0\) is exactly the conditional-shift term.
\end{theorem}
This is the standard squared-loss orthogonality identity; full conditions and extended consequences appear in Appendix~\ref{app:conditional_shift_full}, while the equivalent identities and full proof appear in Appendix~\ref{app:proof:conditional-shift}.

\medskip \noindent \textbf{Interpretation and scope.}
The two terms answer different questions. The conditional-variance term is the best attainable squared-loss risk once the representation is fixed: information absent from \(Z_L\) cannot be recovered by a larger predictor. The second term asks whether the simulation-optimal conditional map is also target-optimal on the inputs that occur at evaluation. It can remain positive even when the marginal distributions of \(Z_L\) overlap, because the same observed input can imply different expected labels under the two laws. Conversely, covariate shift in \(Z_L\) alone does not create this term when \(m_L^0=m_L^\star\) on the target support (Corollary~\ref{cor:matched-conditionals}). 

The equality is a population, squared-loss statement: a finite trained network can add approximation, estimation, and optimization error. We therefore use the decomposition to organize mechanisms and experiments, not to claim that the displayed two terms numerically exhaust every finite-model error.

\medskip \noindent \textbf{Term 1: information ceiling (oracle and FIREFLY).}
The first term is the irreducible squared-loss risk after fixing \(Z_L\). Adding summaries that are deterministic functions of the same aligned pair may change finite-model parameterization but cannot add information in the population sense; MSA summaries or additional taxa can. If \(Z_L^{\mathrm{ctx}}=(Z_L^{\mathrm{pair}},C_L)\), the law of total variance gives
\[
\mathbb E_\star[\operatorname{Var}_\star(Y_L\mid Z_L^{\mathrm{ctx}})]
\le
\mathbb E_\star[\operatorname{Var}_\star(Y_L\mid Z_L^{\mathrm{pair}})].
\]
Our finite-model oracle is an empirical proxy, not a direct estimate of either Bayes risk: pairwise features reach \(R^2=0.48\), whereas adding five MSA-level summaries raises \(R^2\) to \(0.76\) (a \(1.58\times\) increase) and lowers MSE \(2.2\times\) (\cref{tab:oracle}). On the biological corpora, FIREFLY closes approximately \(35\%\) and \(67\%\) of the best-pairwise-to-JC nRF gap on OrthoMaM and 1KITE, respectively---roughly half overall---without surpassing JC on topology (\cref{tab:biological_summary}). FIREFLY changes both available MSA context and broad pretraining, so these data attribute its advantage to neither factor alone. The formal statement and conditions are Corollary~\ref{cor:richer-context} in Appendix~\ref{app:conditional_shift_mechanisms}.

\begin{corollary}[Positive-measure mismatch gives a target-error lower bound]
\label{cor:positive-measure}
Suppose there exist constants \(\alpha>0\) and \(\gamma>0\) such that
\[
\mathcal D^\star_{L,Z}
\!\left(\left\{z:|m_L^0(z)-m_L^\star(z)|\ge\gamma\right\}\right)
\ge\alpha .
\]
Then
\[
\mathcal R_\star(m_L^0) - \mathcal R_\star(m_L^\star)
\ge \alpha\gamma^2 .
\]
\end{corollary}
Here \(\alpha\) lower-bounds the target mass of the mismatched region and \(\gamma\) the conditional-map separation on it. The corollary is a fixed-\(L\) implication; a non-vanishing asymptotic floor additionally requires that \(\alpha\) and \(\gamma\) persist with \(L\), and the decomposition proves neither the finite-\(L\) separation nor its persistence. The CODON, 1KITE, and biological results are consistent with such finite-\(L\) separation but do not prove persistence as \(L\to\infty\). A latent-regime mechanism and the full two-regime calculation appear in Appendix~\ref{app:conditional_shift_mechanisms} (Lemma~\ref{lem:latent-regime-shift}).

\medskip \noindent \textbf{Term 2: conditional shift (CODON).}
CODON removes the biological-reference ambiguity by scoring GTR-trained models against true tree-path distances. 
Every pairwise neural variant trails JC in correlation and nRF (\cref{tab:simulation_summary}). The full-MSA FIREFLY exception is important: it attains lower MSE than JC but is slightly worse on correlation and topology. Thus CODON gives reference-free evidence consistent with conditional shift for the pair encoders; without codon-matched retraining, it does not identify conditional shift as the sole cause. The complementary boundary case is controlled matched training: across the tested non-reversibility envelope, per-condition matched neural models recover and overtake JC in correlation (Appendix~\ref{app:srh_generation}, Table~\ref{tab:q2_gamma_matrix}). This is consistent with Corollary~\ref{cor:matched-conditionals}: the shift penalty is contingent on mismatch, not an inherent penalty for neural estimation.

These probes are complementary, not individually identifying: the oracle varies the input representation; FIREFLY changes representation, architecture, and pretraining; CODON changes the test generator without matched retraining; and matched SRH controls one mismatch axis in simulation only. Together they triangulate the two terms without estimating either directly.

\medskip \noindent \textbf{Rate-versus-floor ML consequence.}
If a correctly specified parametric ML distance estimator has target MSE at most \(C/L\) and the positive-measure separation persists with \(L\)-independent \(\alpha,\gamma\), Corollary~\ref{cor:ml-dominates-shifted-neural} implies that its target MSE is eventually below \(\mathcal R_\star(m_L^0)\). This one-sided rate-versus-hypothesized-floor result is independent of finite neural capacity and does not assert correct specification of the biological data, cover the log-MSE or MRE Bayes acts, or imply ML dominance under misspecification (full statement and proof in Appendices~\ref{app:conditional_shift_full} and~\ref{app:proof:ml-dominates-shifted-neural}).

\medskip \noindent \textbf{Supporting classical structure.}
Because \(e^{(c\mat Q)(t/c)}=e^{\mat Q t}\), the pairs \((\mat Q,t)\) and \((c\mat Q,t/c)\) are observationally identical before rate normalization (Proposition~\ref{prop:nonident}). After fixing a single irreducible, time-reversible, unit-rate \(\mat Q\), the expected mismatch \(p_{\mat Q}(t)=1-\sum_a\pi_aP_{aa}(t)\) is strictly increasing in \(t\), so the increasing JC transform preserves true-distance ranks within that fixed process (Theorem~\ref{thm:rank}); moreover \(\hat d_{\mathrm{JC}}(p_{\mat Q}(t))\le t\), with equality for all positive \(t\) only for JC (Theorem~\ref{thm:underest}), and Theorem~\ref{thm:underest_quant} gives a composition-dependent lower bound on the gap. 

These results explain why a zero-training estimator can retain useful within-process rankings despite scale bias. They do not guarantee NJ, compare pairs generated under different \(\mat Q\)'s, or cover non-reversible processes. Full statements, quantitative bounds, and scope remarks are in Appendix~\ref{app:classical_theory}, with proofs in Appendix~\ref{app:proofs}; the analogous \(K\)-state Poisson corrector (e.g.\ \(K=20\) proteins) has the same underestimation structure (Appendix~\ref{app:alphabet_K}, Theorem~\ref{thm:underest_K}).

\medskip \noindent \textbf{Synthesis.}
The decomposition characterizes the population simulation-trained predictor---richer context can lower its information ceiling and matched training its conditional-shift term---while the classical results characterize JC as a training-independent comparator with useful rankings within a fixed reversible process. Neither makes JC target-optimal on arbitrary biological processes.

\section{Related work}
\label{sec:related}

Three threads frame our study.

\textbf{Neural phylogenetics.} DeepED introduced convolutional evolutionary-distance estimation from aligned DNA pairs \citep{liu2020deeped}, and Phyloformer extended neural distance estimation to full MSAs using axial self-attention \citep{nesterenko2025phyloformer}. \citet{rosenzweig2025neural} showed that compact, $7{,}657$-parameter S-networks can approximate classical distances on simulated data; matching a closed-form estimator in distribution therefore need not require a large model. Concurrent FIREFLY uses an MSA Transformer and reports gains over Phyloformer on three biological CRW intronic-RNA datasets \citep{gao2025firefly}. It does not compare JC, log-det, or another zero-training classical estimator on biological data; TN93+FastME is evaluated only on simulations. In our experiments, FIREFLY also mixes broad pretraining with full-MSA context, so we treat it as a robustness probe, not a controlled architecture ablation. Our oracle provides a complementary finite-model probe of selected MSA-level information (\cref{sec:oracle}).

\textbf{Empirical evaluation and model violation.} Recent reviews identify limited biological evaluation as a central weakness of neural phylogenetics \citep{braichenko2025phylomeetsdl,zhu2025critical}. This matters because SRH violations are prevalent in empirical partitions \citep{naser2019prevalence}, saturation can erase pairwise signal \citep{manuel2025satute}, and model adequacy is consequential for deep phylogeny \citep{kapli2023dna}. Our controlled SRH boundary case is summarized in \cref{sec:srh} and detailed in Appendix~\ref{app:srh_depth}.

\textbf{Classical misspecification.} Bias under misspecified pairwise models has long been characterized: \citet{tajima1984estimation} analyzed JC/K2P bias under substitution asymmetry, \citet{rzhetsky1994unbiased} treated among-site rate variation, and \citet{rzhetsky1992statistical} provided precedent for corrected-distance tree estimation outperforming misspecified likelihood. Log-det \citep{steel1994recovering,lockhart1994recovering} and paralinear \citep{lake1994reconstructing} distances instead target a strictly broader non-stationary, non-reversible class (see also \citealp{steel1998reconstructing}). They are auxiliary controls here: we do not claim that JC dominates them. Broader neural-task context, baseline-reproduction details, and the precise scope of the classical results appear in Appendices~\ref{app:related_work},~\ref{app:training}, and~\ref{app:classical_theory}.

\section{Discussion}
\label{sec:discussion}

The experiments and theory organize the sim-to-real reversal around two separable contributors: information unavailable to the chosen representation and simulation-to-reference conditional shift (\cref{thm:conditional-shift}). Neural methods win in-distribution simulated MSE; JC agrees more closely than every tested neural method with the IQ-TREE GTR$+\Gamma_4$ biological reference---not observable truth---on correlation and topology. For the GTR-trained pair encoders, exact-label CODON removes biological and reference-estimation noise, while matched training reverses the comparison within the tested non-reversibility envelope. These finite-data findings are consistent with both terms but identify neither as the sole cause; persistent asymptotic mismatch remains a hypothesis.

\textbf{Representation and training-distribution mismatch.} Raw mismatch fraction $p$ reproduces JC's rank advantage (\cref{sec:control}), showing that JC's logarithmic correction is unnecessary for the advantage and supporting a role for no learned training-distribution dependence. Its same-$\mat Q$, population rank preservation is one robustness property, not a guarantee of NJ recovery or robustness across processes (\cref{thm:rank}). The oracle raises $R^2$ from $0.48$ for pairwise features to $0.76$ with MSA context. This is finite-model evidence that the pairwise representation omits useful context, not a direct Bayes-ceiling estimate. FIREFLY is competitive with JC on CODON and is the strongest neural method on biological data, supporting richer-context evaluation. However, it changes both full-MSA representation and broad pretraining, so the source of its gains is confounded; it also trails JC on the evaluated biological correlation and topology metrics (\cref{sec:codon,sec:realdata,sec:oracle}). 
Extended theoretical scope, protein and foundation-model evidence, and follow-up evaluations appear in Appendices~\ref{app:classical_theory}, \ref{app:fm_ablation}, and~\ref{app:future_directions}.

\textbf{Limitations.} Seven boundaries remain. $(i)$ The SRH tests reach only $\gamma_{\mathrm{eff}}\approx0.23$; stronger non-reversibility ($\gamma_{\mathrm{eff}}\gtrsim0.3$), which requires a non-JC base $\mat Q$, is untested. $(ii)$ The training corpus has mean $\bar d\approx0.31$, so the high-saturation regime ($\bar d\gtrsim1.4$, exhibited by 1KITE) is extrapolation for every tested neural variant. We did not conduct a per-method hyperparameter search; although the real-data reversal is shared across all eight neural configurations, substantial retuning or an amino-acid--native full-MSA model could narrow it. 
$(iii)$ 
All seven training variants are pairwise; full-MSA coverage is limited to Phyloformer and FIREFLY.
$(iv)$ The IQ-TREE GTR$+\Gamma_4$ reference is a parametric ML proxy, not truth; bootstrap and codon-aware re-reference checks narrow but do not eliminate this concern, and a non-GTR reference remains untested (\cref{app:model_adequacy,app:reference_choice}). $(v)$ Tree-quality comparisons use only NJ; alternative tree-inference procedures may shift them. 
$(vi)$ Training simulations omit indels although biological alignments include them, potentially affecting the OrthoMaM gap. 
$(vii)$ The 20-state protein setting is empirically untested; only the Poisson-theory generalization is provided (\cref{thm:underest_K}).

\textbf{Practical recommendation.} For DNA distance estimation on the datasets and references evaluated here, JC remains the pragmatic default among the tested methods; whether future richer-context, distribution-matched neural models overturn this is the natural next test.

\section*{Ethical Statement}

This work characterizes limitations of neural methods for a specific biological inference task. Its practical implication is cautionary: researchers should validate neural phylogenetic tools empirically before deployment. We foresee no negative societal impacts.

\bibliography{references}
\clearpage
\onecolumn
\appendix

\section{Classical Pairwise Theory and Scope}
\label{app:classical_theory}

The headline body argument is the conditional-shift decomposition. For completeness, this section preserves the full classical pairwise statements, their quantitative consequences, and their scope restrictions.

The preceding results present a paradox: neural models with 664K parameters, trained on millions of examples, lose on biological data to two closed-form estimators with no learnable parameters---the 1969 Jukes--Cantor correction and the raw mismatch fraction. Synthetic checks of the 1994 log-det and paralinear distances show the same rank-level behaviour (Appendix~\ref{app:control}). The reversal holds across datasets, metrics, and even under conditions designed to violate JC's own assumptions. We argue in this section that the structural reason is not anything specific about the JC log-correction but the common feature of \emph{zero training-distribution dependence}: these classical estimators depend only on observed site-pattern statistics and are therefore immune to misspecification of a neural model's training simulator.

The core issue is a non-identifiability in pairwise statistics: rate and time cannot be separated from a single pair of sequences. JC succeeds not despite its simplicity but \emph{because} of it---its formula depends on exactly one quantity (the mismatch fraction $p$) that is robust to model misspecification. We make this precise with two theorems: that JC preserves rank orderings within any single irreducible, time-reversible substitution process (\cref{thm:rank}), and that JC systematically underestimates the true distance by a predictable, composition-dependent amount (\cref{thm:underest}).

\textbf{Notation.} Let $(s, s')$ be a pair of aligned DNA sequences of length $L$ (i.e., $L$ aligned columns). We write $s_m \in \Sigma$ for the nucleotide at position $m$ in the first sequence and $s'_m$ for the corresponding nucleotide in the second. The \emph{indicator function} $\mathbf{1}[s_m = a,  s'_m = b]$ equals $1$ if position $m$ has nucleotide $a$ in the first sequence and $b$ in the second, and $0$ otherwise.

\subsection{CTMC setup and distance normalization}
\label{app:ctmc_background}

DNA sequence evolution is modeled as a continuous-time Markov chain (CTMC) on the four-letter alphabet $\Sigma = \{A, C, G, T\}$. The process is governed by an instantaneous rate matrix $\mat{Q} \in \R^{4 \times 4}$, where each off-diagonal entry $Q_{ab} \ge 0$ ($a \ne b$) specifies the instantaneous rate of substitution from nucleotide $a$ to nucleotide $b$, and each diagonal entry enforces conservation of probability: $Q_{aa} = -\sum_{b \ne a} Q_{ab}$. Given the rate matrix, the transition probability after time
$t$ is $\mat P(t)=e^{\mat Q t}$, whose $(a,b)$ entry is the
probability of changing from $a$ to $b$.

\textbf{Stationary distribution and reversibility.} A distribution $\vv{\pi} = (\pi_A, \pi_C, \pi_G, \pi_T)$ over $\Sigma$ is \emph{stationary} for $\mat{Q}$ if $\vv{\pi}^\top \mat{Q} = \vv{0}$: starting from $\vv{\pi}$, the base composition does not change over time. We call $\mat{Q}$ \emph{irreducible} if every nucleotide can eventually be reached from any other; a standard assumption for all nucleotide substitution models, ensuring that $\vv{\pi}$ is unique with $\pi_a > 0$ for all $a$. We call $\mat{Q}$ \emph{time-reversible} if it satisfies detailed balance: $\pi_a Q_{ab} = \pi_b Q_{ba}$ for all $a, b$. Detailed balance means the process looks the same whether time runs forward or backward, and it ensures that $\mat{Q}$ can be diagonalized by a similarity transformation.

\textbf{Evolutionary distance.} The \emph{evolutionary distance} between two sequences separated by time $t$ is the expected number of substitutions per site:
\begin{equation}\label{eq:evol_dist}
d  =  \Bigl(-\sum_{a} \pi_a  Q_{aa}\Bigr) \cdot t.
\end{equation}
The factor $-\sum_a \pi_a  Q_{aa}$ is the \emph{overall substitution rate}: the expected number of substitutions per unit time, averaged over the stationary distribution. By convention, we \emph{normalize} $\mat{Q}$ so that this rate equals one, i.e.,
\begin{equation}\label{eq:normalize}
-\sum_{a} \pi_a  Q_{aa} = 1,
\end{equation}
which gives us the convenient identity $d = t$: one unit of evolutionary distance corresponds to one expected substitution per site.

\textbf{JC multiple-hit interpretation.} Two sequences with $p = 30\%$ observed mismatches have actually undergone more than $0.30$ substitutions per site, because some sites were hit more than once. The JC logarithmic correction accounts for this saturation effect and depends on nothing about the data except $p$; it uses zero learnable parameters.

\textbf{GTR and SRH scope.} Under GTR \citep{tavare1986gtr}, six exchangeability parameters and four equilibrium frequencies yield a richer model, typically combined with among-site rate variation via a discrete Gamma distribution \citep{felsenstein1981evolutionary}. ML estimation under GTR+$\Gamma$ via IQ-TREE \citep{nguyen2015iqtree} fits the full MSA jointly, producing pairwise distances as a byproduct of tree search. Both JC and GTR assume stationarity, reversibility, and homogeneity (SRH) of the substitution process. When these assumptions hold, ML estimation is efficient and consistent. When they fail---as is the rule in real molecular evolution \citep{naser2019prevalence}---model-based corrections become biased, motivating the search for data-driven alternatives.

\subsection{Rate--time non-identifiability}

\begin{proposition}[Rate--time non-identifiability]
\label{prop:nonident}
Let $(s, s')$ be a pair of length-$L$ sequences generated as follows: at each site $m$ an ancestral nucleotide $A_m \sim \vv{\pi}$ is drawn i.i.d.\ from a fixed distribution $\vv{\pi}$ over $\{A, C, G, T\}$,\footnote{$\vv{\pi}$ is the ancestral-state distribution at the most recent common ancestor and is treated here as a fixed and known parameter. The rate--time invariance below is a property of $e^{\mat{Q}t}$ and does not require $\vv{\pi}$ to be the stationary distribution of $\mat{Q}$; the subsequent within-$\mat{Q}$ results (\cref{thm:rank,thm:underest,thm:underest_quant}) additionally assume reversibility with $\vv{\pi}$ stationary for $\mat{Q}$, in which case the limit below simplifies to $\mathrm{diag}(\vv{\pi})\cdot\mat{P}(t)$.} and then $s_m$ and $s'_m$ are obtained by independently evolving $A_m$ for time $t/2$ under a rate matrix $\mat{Q}$.
A sufficient statistic for the site-pattern distribution is the $4 \times 4$ empirical frequency matrix $\mat{F}$ (equivalently, the multinomial counts $L\mat{F}$), with entries
\[
F_{ab} = \frac{1}{L}\sum_{m=1}^{L} \mathbf{1}[s_m = a,  s'_m = b].
\]
As $L \to \infty$, $F_{ab} \to \sum_c \pi_c P_{ca}(t/2) P_{cb}(t/2)$ almost surely (the strong law of large numbers, since the $L$ site-pairs are i.i.d.\ with this site-pattern probability), where $P_{ab}(t)$ is the probability that nucleotide $a$ evolves into $b$ over time $t$ under $\mat{Q}$. The pairs $(\mat{Q}, t)$ and $(c\mat{Q}, t/c)$ produce identical $\mat{P}(t) = e^{\mat{Q}t}$ for any $c > 0$---doubling all rates and halving the elapsed time leaves the transition probabilities unchanged. Rate and time are therefore non-identifiable along this scaling gauge: from a single pair, without prior knowledge of $\mat{Q}$, only the product (overall rate $\times$ time, i.e.\ the expected number of substitutions) is identifiable, not $\mat{Q}$ and $t$ separately.
\end{proposition}

\noindent\textit{Interpretation.} Two sequences that are 30\% different could have diverged slowly over a long time, or rapidly over a short time. From the pair alone, these scenarios are indistinguishable. When the correct model is specified, this ambiguity dissolves: JC fixes $\mat{Q}$ up to a scalar that cancels in the distance formula, and GTR estimates the six free parameters from the full MSA. Under model misspecification, however, the map from $\mat{F}$ to $d$ is not pinned down by $\mat{F}$ alone: it depends on the rate structure $\mat{Q}$, which a single pair does not reveal. A learned mapping $f_\theta(\mat{F}) \to d$ therefore implicitly commits to the training distribution over $\mat{Q}$, creating a domain gap whenever real substitution processes diverge from training simulations.

JC sidesteps this problem entirely. It uses a single invariant---the mismatch fraction $p = 1 - \mathrm{tr}(\mat{F})$, the proportion of sites where the two sequences differ---that is agnostic to the off-diagonal structure of $\mat{Q}$. The following two results make this precise.

The proof is deferred to Appendix~\ref{app:proof:nonident}.
  
\subsection{Rank preservation and underestimation}

\begin{theorem}[Same-$\mat{Q}$ rank preservation]
\label{thm:rank}
Let $\mat{Q}$ be any irreducible, time-reversible CTMC rate matrix with stationary distribution $\vv{\pi}$, normalized to unit expected substitution rate~\eqref{eq:normalize}. Define the \emph{expected mismatch fraction}
\begin{equation}\label{eq:mismatch}
p(t)  =  1 - \sum_{a \in \Sigma} \pi_a  P_{aa}(t),
\end{equation}
where $P_{aa}(t)$ is the probability that nucleotide $a$ remains unchanged after time $t$. This is the probability that a randomly chosen site differs between two sequences separated by time $t$: each nucleotide $a$ occurs with frequency $\pi_a$ in the ancestral sequence, and $P_{aa}(t)$ is the probability it has not changed, so $p(t)$ is one minus the overall probability of no change.

Then $p(t)$ is strictly increasing for all $t > 0$: more elapsed time always means more expected mismatches. Since the JC estimator $\hat{d}_{\mathrm{JC}}(p) = -\tfrac{3}{4}\ln(1 - \tfrac{4}{3}p)$ is also strictly increasing in $p$, the composition $\hat{d}_{\mathrm{JC}}(p(t))$ is strictly increasing in $t$.
\end{theorem}

\textit{Interpretation.} This means that $\hat{d}_{\mathrm{JC}}$ preserves \emph{rank orderings}: if the true distance between species $A$ and $B$ is smaller than between $C$ and $D$ (both evolving under the same $\mat{Q}$), then the JC estimate for $(A, B)$ is also smaller. Pairwise rank preservation is necessary but not sufficient for NJ to recover the correct tree topology; the precise sufficient condition is bounded $\ell_\infty$ deviation from additivity~\citep{atteson1999neighborjoining}. Theorem~\ref{thm:rank} therefore captures one structural property that contributes to JC's empirical robustness rather than a complete sufficient condition.

The proof is deferred to Appendix~\ref{app:proof:rank}.

\begin{theorem}[JC underestimation]
\label{thm:underest}
Under the same conditions as \cref{thm:rank} (irreducible, time-reversible, unit rate), the JC estimator always underestimates the true distance:
\[
\hat{d}_{\mathrm{JC}}\bigl(p_{\mat{Q}}(t)\bigr)  \le  t \qquad \text{for all } t \ge 0,
\]
with equality for all $t > 0$ if and only if $\mat{Q}$ is the Jukes--Cantor model (for any fixed $\mat{Q} \ne \mathrm{JC}$ the inequality is strict at every $t > 0$). Equivalently, the expected mismatch fraction under any model $\mat{Q}$ is dominated by the JC mismatch: $p_{\mat{Q}}(t) \le p_{\mathrm{JC}}(t) = \tfrac{3}{4}(1 - e^{-4t/3})$.
\end{theorem}

\noindent\textit{Interpretation.} JC assumes the simplest possible substitution process (all rates equal, all bases equally frequent). Any real substitution process is more structured: some substitutions are faster (e.g., transitions A$ \leftrightarrow$ G are more common than transversions A $\leftrightarrow$ C), and base compositions are unequal. This additional structure means that, for the same elapsed time, the real process produces \emph{fewer} observed mismatches than JC predicts---because some substitution channels are slower than the JC average, and unequal base frequencies reduce the effective number of distinguishable states. Since JC inverts the mismatch fraction assuming the JC model, it consistently attributes the observed (lower) mismatch to a shorter time than the truth. The bias grows with distance and with the degree of departure from JC assumptions.

The proof is deferred to Appendix~\ref{app:proof:underest}.

\begin{theorem}[Quantitative JC underestimation gap]
\label{thm:underest_quant}
Under the hypotheses of \cref{thm:underest}, with $\alpha := 1 - \sum_a \pi_a^2 \in (0, \tfrac{3}{4}]$,
\[
\begin{aligned}
t-\hat d_{\mathrm{JC}}\bigl(p_{\mat Q}(t)\bigr)
  &\ge \Delta(t,\alpha),\\
\Delta(t,\alpha)
  &:= t+\tfrac34\ln\!\Bigl(
      1-\tfrac{4\alpha}{3}\bigl(1-e^{-t/\alpha}\bigr)
      \Bigr),\\
\Delta(t,\alpha)
  &\ge 0 \qquad (t\ge 0).
\end{aligned}
\]
The gap satisfies the small-$t$ expansion $\Delta(t, \alpha) = \bigl(\tfrac{1}{2\alpha} - \tfrac{2}{3}\bigr) t^2 + O(t^3)$, with leading coefficient non-negative and vanishing iff $\alpha = \tfrac{3}{4}$ (uniform $\vv{\pi}$). Since $\Delta$ depends on $\mat{Q}$ only through $\alpha$, the lower bound vanishes identically, $\Delta(\cdot, \alpha) \equiv 0$, iff $\alpha = \tfrac{3}{4}$ (uniform $\vv{\pi}$); the bound is then vacuous, whereas by \cref{thm:underest} the true gap $t - \hat{d}_{\mathrm{JC}}(p_{\mat{Q}}(t))$ stays strictly positive for every $\mat{Q} \ne \mathrm{JC}$ at $t > 0$.
\end{theorem}

\noindent\textit{Interpretation.} \Cref{thm:underest} shows that JC underestimates; this
  theorem says by how much. The lower bound depends on the substitution process through a single
  scalar, $\alpha = 1 - \sum_a \pi_a^2$, which measures base-composition non-uniformity 
  ($\alpha = \tfrac34$ for equal frequencies, smaller as composition skews). Two features carry the
  message. First, the gap is quadratic at short times, $\Delta = (\tfrac{1}{2\alpha} - \tfrac23)t^2
  + O(t^3)$, so JC is nearly unbiased for closely related sequences and its downward bias compounds
  only as divergence grows---precisely the high-divergence regime where the sim-to-real gap is
  worst. Second, $\Delta$ is a composition-only floor: it is vacuous when $\vv\pi$ is uniform, yet
  the true gap (\Cref{thm:underest}) stays strictly positive there through unequal substitution
  rates, so the actual underestimation always exceeds this base-composition bound. The practical
  reading is that JC's error is the benign kind---monotone and predictable from one
  observable statistic---in contrast to a neural estimator, whose bias is set by the
  training-distribution mismatch and can take either sign (\Cref{rmk:crossq}).
  
The proof is deferred to Appendix~\ref{app:proof:underest_quant}.

\medskip \noindent \textbf{Protein alphabets.} The underestimation extends verbatim to any alphabet size $K$: the $K$-state Poisson (equal-input) corrector---the amino-acid analogue of JC---underestimates the truth with a bound of the same form governed by the same composition scalar $\alpha$ (Appendix~\ref{app:alphabet_K}, Theorem~\ref{thm:underest_K}). The case $K{=}4$ recovers \cref{thm:underest,thm:underest_quant} and $K{=}20$ gives the standard training-free protein distance; whether a learned estimator can beat it on real protein data is an open question we leave to future work.

\subsection{Implications and scope}

\begin{remark}[Cross-$\mat{Q}$ violations]
\label{rmk:crossq}
\Cref{thm:rank} guarantees rank preservation only within a single $\mat{Q}$. When pairs arise from different rate matrices $\mat{Q}_1, \mat{Q}_2$---as occurs across genes in real data---the gap $\Delta(t, \alpha)$ in \cref{thm:underest_quant} depends on $\alpha$ and on the eigenvalue spectrum, and rank violations can occur: a pair with true distance $d_1 < d_2$ may have $\hat{d}_{\mathrm{JC},1} > \hat{d}_{\mathrm{JC},2}$ if $\mat{Q}_1$ causes more severe underestimation than $\mat{Q}_2$. 
\end{remark}

\begin{remark}[MSA context breaks the bottleneck]
\label{rmk:msa}
When a pair is embedded in a multiple sequence alignment, column patterns across taxa provide information about tree topology and rate variation that pairwise statistics cannot capture. Our oracle analysis (\cref{sec:oracle}) quantifies this: $R^2$ jumps from $0.48$ to $0.76$ when MSA-level features are included. Phyloformer's cross-pair attention achieves $1.8\times$ lower MSE than independent pairwise estimation on matched small trees (\cref{tab:matched_eval}), consistent with a pairwise information bottleneck; because cross-pair attention adds both alignment-level information and model capacity, this does not isolate information from capacity.
\end{remark}

\begin{remark}[Connection to classical bias-of-distance results and to neural approximations]
\label{rmk:classical}
The direction-of-bias claim in \cref{thm:underest} is in the tradition of \citet{tajima1984estimation}, who derived bias formulas for the JC and K2P estimators under specific pairs of (true, assumed) substitution models. \Cref{thm:underest,thm:underest_quant} generalize the within-class direction-of-bias to \emph{every} irreducible, time-reversible $\mat{Q}$ with arbitrary stationary $\vv{\pi}$ and an alphabet-independent quantitative envelope. \citet{rosenzweig2025neural} show by construction that compact networks suffice to approximate classical pairwise distance functions on simulated data; combined with \cref{thm:rank}, a neural pairwise estimator that approximates $\hat{d}_{\mathrm{JC}}$ inherits its within-$\mat{Q}$ rank preservation and the underestimation gap of \cref{thm:underest_quant} only approximately: a nonzero approximation error can flip the ranks of close pairs or exceed $t$, so the exact guarantees hold only for exact $\hat{d}_{\mathrm{JC}}$.
\end{remark}

\begin{remark}[Beyond reversibility]
\label{rmk:beyond_rev}
\Cref{thm:rank,thm:underest,thm:underest_quant} require irreducibility and time-reversibility. Distance estimators that are consistent on the strictly larger class of non-stationary, non-reversible processes exist: the log-det transformation~\citep{steel1994recovering,lockhart1994recovering} and Lake's paralinear distance~\citep{lake1994reconstructing} (see also~\citealp{steel1998reconstructing}). These broader estimators can have higher variance on short alignments, so the empirical winner can reflect a bias--variance trade-off rather than a property unique to JC. The paper's empirical claim is that JC dominates a specific class of \emph{neural} pairwise estimators on biological data; it does not claim JC dominates the log-det / paralinear classical baselines, and a direct comparison is left to future work. The advantage of these classical estimators is rooted in zero-training-distribution dependence, not in any specific functional form (see~\Cref{sec:control}).
\end{remark}

\section{Additional Asymptotic Theory}
\label{app:additional_asymptotic_theory}

\subsection{Full conditions and extended consequences of the headline decomposition}
\label{app:conditional_shift_full}

The body states the headline decomposition and its positive-measure consequence. Here we record the full measure-theoretic setup, extended interpretation, and the complete rate-versus-floor corollary; proofs are collected in Appendix~\ref{app:proofs}.

\medskip \noindent \textbf{Setup.}
Fix a sequence length \(L\). Let \(\mathcal D_L^0\) denote the training
distribution and let \(\mathcal D_L^\star\) denote the target distribution.
Both are joint probability laws over examples containing an MSA \(A_L\), a pair
of taxa \((i,j)\), a model input
\(Z_L = \phi_L(A_L,i,j),\)
and a distance label \(Y_L\). The representation \(Z_L\) is the information
that is actually given to the neural estimator. For our pairwise model,
\(Z_L=(s_i,s_j)\). Pairwise summary features may be included in \(Z_L\), although if they are deterministic functions of
\((s_i,s_j)\), they do not change the Bayes risk term; they only change the finite-model  parameterization. In contrast, for a sub-alignment or full-MSA model
such as Phyloformer, \(Z_L\) contains additional alignment-level context.

In the simulated data, \(Y_L\) is the true tree-path distance. In biological
evaluation data, where the true evolutionary distance is unobservable, \(Y_L\)
denotes the reference label used for evaluation, such as the IQ-TREE
GTR+\(\Gamma_4\) pairwise maximum-likelihood distance.

We write expectations under \(\mathcal D_L^0\) and \(\mathcal D_L^\star\) as
\(\mathbb E_0[\cdot]\) and \(\mathbb E_\star[\cdot]\), respectively. Assume \(Y_L\in[0,T]\) for some finite \(T\). Define the training
and target conditional distance maps (Bayes regressors)
\[
\begin{aligned}
m_L^0(z)
  &:= \mathbb E_0[Y_L\mid Z_L=z],\\
m_L^\star(z)
  &:= \mathbb E_\star[Y_L\mid Z_L=z].
\end{aligned}
\]
Thus, \(m_L^0\) is the population-optimal squared-loss predictor learned from
the simulation distribution, while \(m_L^\star\) is the population-optimal
squared-loss predictor for the target distribution.

Since conditional expectations are defined only up to null sets, we fix a
measurable version of \(m_L^0\) on the target support. One sufficient condition
is \(\mathcal D^\star_{L,Z}\ll \mathcal D^0_{L,Z}\), where
\(\mathcal D^a_{L,Z}\) is the marginal law of \(Z_L\) under
\(\mathcal D_L^a\); alternatively, one may choose a bounded (or square-integrable under the target marginal) measurable extension of
\(m_L^0\) to target inputs. All quantities below are computed for this fixed version of \(m_L^0\).

For any measurable predictor $f$ using only $Z_L$, define
its target risk as
$\mathcal R_\star(f):=\mathbb E_\star[(f(Z_L)-Y_L)^2]$.

Theorem~\ref{thm:conditional-shift} and Corollary~\ref{cor:positive-measure} are stated in the body; their proofs appear in Appendices~\ref{app:proof:conditional-shift} and~\ref{app:proof:positive-measure}, respectively.

\medskip \noindent \textbf{Interpretation of the decomposition.}
The decomposition separates two effects. The term
\(\mathbb E_\star[\operatorname{Var}_\star(Y_L\mid Z_L)]\) is the target Bayes
risk after the representation \(Z_L\) is fixed; it captures information about
the reference distance that is not available from the model input. This is the population-risk analogue of the oracle study in Section~\ref{sec:oracle}: pairwise features reach only \(R^2=0.48\), while adding MSA-level context raises \(R^2\) to \(0.76\) (a \(1.58\times\) increase) and lowers MSE \(2.2\times\). FIREFLY also uses MSA-level context and broad pretraining; because these change together, its gains cannot be attributed to either factor alone.

The second term,
\(\mathbb E_\star[(m_L^0(Z_L)-m_L^\star(Z_L))^2]\), captures a separate
simulation-to-reference conditional shift. Even when the representation is
fixed, the conditional map learned from simulations may differ from the target
reference map. Thus, richer context can address the representation bottleneck,
but it does not by itself remove simulation-to-reference conditional shift.

The mismatch captured by \(\alpha\) and \(\gamma\) can arise from latent
evolutionary regimes, such as heterotachy, saturation effects, or unmodeled
indel processes. In such cases, the simulation and target
distributions may assign different posterior weights to the underlying regimes
conditioned on the same observed input \(Z_L\), which can lead to different
conditional distance maps \(m_L^0\) and \(m_L^\star\). Lemma~\ref{lem:latent-regime-shift}
formalizes this mechanism.

\medskip \noindent \textbf{Connection to the 1KITE high-divergence regime.}
The 1KITE results provide an empirical motivation for the positive-measure
condition in Corollary~\ref{cor:positive-measure}. As shown in
Table~\ref{tab:corpus_stats}, high-divergence pairs are sparsely represented in
the simulation training distribution, whereas the 1KITE arthropod benchmark
(Table~\ref{tab:onekite}) lies in this high-divergence regime. In the notation of
the corollary, this regime can be viewed as a candidate subset \(B_L\):
\(\alpha\) corresponds to its probability mass under the target distribution,
and \(\gamma\) corresponds to the separation between the simulation conditional
map \(m_L^0\) and the target reference conditional map \(m_L^\star\) on that
region. The tables do not directly estimate \(\alpha\) or \(\gamma\), but the
combination of sparse training coverage, neural under-scaling, and weaker rank
correlation on 1KITE is consistent with the positive-measure mismatch mechanism
captured by the corollary.

The next corollary is an idealized correctly specified comparison, not an
assertion that the biological datasets are exactly generated by the fitted ML
family: if a
classical ML estimator has the usual \(O(1/L)\) target MSE while the
simulation-trained population predictor has the persistent error floor above,
then ML eventually has smaller target MSE.

\begin{corollary}[Correctly specified ML dominates under persistent conditional shift]
\label{cor:ml-dominates-shifted-neural}
Let \(\widehat d_{F^0}^{(L)}\) denote a classical maximum-likelihood distance
estimator under a parametric family \(F^0\). Suppose that, under the target law
\(\mathcal D_L^\star\), the family \(F^0\) is correctly specified and the ML
estimator has target mean-squared error
\[
    \mathbb E_\star\!\left[
        \big(\widehat d_{F^0}^{(L)}-Y_L\big)^2
    \right]
    \le
    \frac{C}{L}
\]
for all sufficiently large \(L\), for some constant \(C<\infty\). Suppose also
that the simulation-to-target conditional shift persists with sequence length:
there exist constants \(\alpha>0\) and \(\gamma>0\), independent of \(L\), such
that for all sufficiently large \(L\),
\[
    \mathcal D^\star_{L,Z}
    \left(
        \left\{z:
        |m_L^0(z)-m_L^\star(z)|\ge \gamma
        \right\}
    \right)
    \ge
    \alpha .
\]
Then, for all sufficiently large \(L\),
\[
    \mathbb E_\star\!\left[
        \big(\widehat d_{F^0}^{(L)}-Y_L\big)^2
    \right]
    <
    \mathcal R_\star(m_L^0).
\]
In particular, in this correctly specified regime, the classical ML estimator
eventually has smaller target MSE than the population-optimal squared-loss
predictor trained under the simulation distribution \(\mathcal D_L^0\).
\end{corollary}

The proof is deferred to Appendix~\ref{app:proof:ml-dominates-shifted-neural}.

\medskip \noindent \textbf{Remark.}
The comparison in Corollary~\ref{cor:ml-dominates-shifted-neural} is driven by
a rate-versus-floor argument. Under correct specification, the ML estimator's target MSE decreases with
sequence length at the standard parametric rate \(O(1/L)\). In contrast, the simulation-trained population predictor does not
automatically improve with \(L\) if the conditional map learned from simulations
remains separated from the target reference map on a positive-measure region.
In that case, the error is not merely finite-length estimation noise; it is a
persistent conditional-shift term. Thus, the corollary isolates the regime in
which a vanishing ML error eventually falls below a non-vanishing
simulation-to-target error floor.

Three further results are deferred to Appendix~\ref{app:conditional_shift_mechanisms} (proofs in Appendix~\ref{app:proofs}): a latent-regime mechanism (Lemma~\ref{lem:latent-regime-shift}) for positive-measure mismatch, a richer-context corollary (Corollary~\ref{cor:richer-context}) showing MSA-level context can only reduce representation-limited Bayes risk, and a matched-conditionals corollary (Corollary~\ref{cor:matched-conditionals}) showing the conditional-shift term vanishes when simulation and target conditionals agree---so these bounds concern simulation-to-reference shift, not neural estimation in general.

\medskip \noindent \textbf{Additional asymptotic comparison.}
A complementary result in Appendix~\ref{app:additional_asymptotic_theory} formalizes the stronger point-target comparison: under correct specification and standard regularity conditions, the parametric ML risk vanishes at rate $O(1/L)$, whereas a persistent simulation--target mismatch can leave the population-optimal simulation-trained predictor with a non-vanishing error floor. That result also decomposes the mismatch into exchangeability-prior, stationary-distribution, generator-class, and time-prior components. Its conclusion is deliberately restricted to correctly specified ML; under model misspecification, ML may instead have larger asymptotic error than a suitably trained neural estimator.

\subsection{Correctly-specified ML versus training-mismatched neural estimation}
  \label{sec:ml_dominates}

  The results so far concern the classical JC estimator. We now formalise a conditional
  asymmetry: a maximum-likelihood estimator restricted to a correctly-specified subfamily
  $\mathcal{F}'$ is consistent, whereas a neural estimator trained on a mismatched
  distribution $\mathcal{D}'$ can retain a non-vanishing long-sequence bias when the
  persistent-mismatch hypothesis (A6) holds. The identifiability hypothesis on $\mathcal{F}'$
  is exactly what removes the rate--time gauge of \cref{prop:nonident}, making the
  asymptotic comparison well-posed on the test measure
  $\mathbb{P}_{\mat{Q}^\star,t}^{(L)}$.\footnote{The result is a setting-specific
  conjunction of three classical ingredients---ML consistency and asymptotic normality on
  a correctly-specified family \citep{wald1949note,vandervaart1998asymptotic}, the
  identification of the squared-loss ERM with the conditional expectation under the
  training measure \citep{gyorfi2002distribution}, and the bias--variance decomposition.
  The novelty is their joint statement under the single test measure.}
  
{\textbf{Setup.} Fix a parametric family $\mathcal{F}$ of irreducible CTMC rate matrices on $\Sigma = \{A,C,G,T\}$, normalized so that $\mu(\mat{Q}) := -\sum_a \pi_a Q_{aa} = 1$ for all $\mat{Q} \in \mathcal{F}$. Let $\mathcal{F}' \subseteq \mathcal{F}$ denote a subfamily and let $d(\mat{Q}, t) := \mu(\mat{Q}) \cdot t = t$ be the distance functional. For each $(\mat{Q}, t)$, let $\mathbb{P}_{\mat{Q}, t}^{(L)}$ denote the joint law of a sequence pair $(s, s') \in \Sigma^L \times \Sigma^L$ generated by the CTMC mechanism of~\cref{prop:nonident} with parameters $(\mat{Q}, t)$. Fix a target $(\mat{Q}^\star, t)$ with $\mat{Q}^\star \in \mathcal{F}'$ and write $d^\star := d(\mat{Q}^\star, t) = t$.
\begin{description}
  \item[(A1)] \emph{Correct specification.} $\mat{Q}^\star \in \mathcal{F}'$.
  \item[(A2)] \emph{ML regularity.} The map $(\mat{Q}, t) \mapsto \mathbb{P}_{\mat{Q}, t}^{(1)}$ is identifiable on $\mathcal{F}' \times \mathbb{R}_{>0}$; the log-likelihood is twice continuously differentiable; the Fisher information $I_{\mathcal{F}'}$ at $(\mat{Q}^\star, t)$ is finite and non-singular. Write $\sigma_{\mathcal{F}'}^2 := \nabla d^\top I_{\mathcal{F}'}^{-1} \nabla d$ for the asymptotic variance of the ML plug-in for $d$.
  \item[(A3)] \emph{Training distribution.} $\mathcal{D}'$ is a joint Borel probability measure on $\mathcal{F} \times \mathbb{R}_{>0} \times \Sigma^L \times \Sigma^L$ such that the conditional law of $(s, s')$ given $(\mat{Q}', t')$ under $\mathcal{D}'$ coincides with $\mathbb{P}_{\mat{Q}', t'}^{(L)}$, and the training label is $d' := d(\mat{Q}', t')$. Write $f^\star_{\mathcal{D}', L}(s, s') := \mathbb{E}_{\mathcal{D}'}[d' \mid s, s']$ for the Bayes regressor.
  \item[(A4)] \emph{Realizable learner (squared loss).} The neural function-class sieve $\{\mathcal{H}_n\}$ is uniformly bounded and universally approximating in $L^2(\mathcal{D}')$, with pseudo-dimension $V_n = o(n/\log n)$, trained by empirical risk minimization on i.i.d.\ draws from $\mathcal{D}'$. (Convergence $\hat f_n \to f^\star_{\mathcal{D}', L}$ in $L^2(\mathcal{D}')$ is then derived in the proof, not assumed.)
  \item[(A5)] \emph{Bounded labels.} $d$ is bounded on the supports of $(\mat{Q}^\star, t)$ and $\mathcal{D}'$.
  \item[(A6)] \emph{Persistent-mismatch hypothesis (assumed).} On a set of positive $\mathbb{P}_{\mat{Q}^\star, t}$-measure, the population-optimal predictor fails to recover the target distance even in the long-sequence limit:
  \[
    \liminf_{L \to \infty} \bigl(f^\star_{\mathcal{D}', L}(s, s') - d^\star\bigr)^2 > 0 .
  \]
  (Equivalently: no matter how long the sequences, the Bayes regressor stays bounded away from $d^\star$ on a non-negligible set of test inputs---the training mismatch does not wash out with more sites. For each finite $L$ the $(s, s')$-marginal of $\mathcal{D}'$ has full support on $\Sigma^{2L}$, so $\mathbb{P}_{\mat{Q}^\star, t}^{(L)} \ll \mathcal{D}'|_{(s,s')}$ always holds and $f^\star_{\mathcal{D}', L}$ is well-defined at every target input; what we do \emph{not} assume is that the training \emph{parameter} prior charges $(\mat{Q}^\star, t)$---that would contradict genuine mismatch.) Assumption (A6) is not derived from (A1)--(A5). The CODON and biological evaluations are consistent with finite-$L$ separation, but neither establishes a positive long-sequence bias floor.
\end{description}}

{\begin{theorem}[Correctly-specified ML strictly dominates training-mismatched neural]
\label{thm:ml_dominates}
Adopt the setup above. Under (A1)--(A5), the within-$\mathcal{F}'$ maximum-likelihood plug-in $\hat{d}_{\mathcal{F}'}^{(L)} := d(\hat{\mat{Q}}_L, \hat t_L) = \hat t_L$---where $(\hat{\mat{Q}}_L, \hat t_L)$ is the maximum-likelihood estimator over $\mathcal{F}' \times (0, \infty)$---is consistent for $d^\star$,
\[
  \hat{d}_{\mathcal{F}'}^{(L)} \xrightarrow{\;\mathbb{P}_{\mat{Q}^\star,t}^{(L)}\;} d^\star,
  \qquad
  \sqrt{L}\bigl(\hat{d}_{\mathcal{F}'}^{(L)} - d^\star\bigr) \Rightarrow \mathcal{N}\bigl(0, \sigma_{\mathcal{F}'}^2\bigr),
\]
hence $\mathbb{E}[(\hat{d}_{\mathcal{F}'}^{(L)} - d^\star)^2] = \sigma_{\mathcal{F}'}^2 / L + o(L^{-1})$. Define the pointwise bias and target-measure $L^2$ bias
\[
  b_L(s, s') := f^\star_{\mathcal{D}', L}(s, s') - d^\star,
  \qquad
  \delta_L^2 := \mathbb{E}_{(s, s') \sim \mathbb{P}_{\mat{Q}^\star, t}^{(L)}}\bigl[b_L(s, s')^2\bigr].
\]
Then the $n = \infty$ neural predictor obeys
\[
  \mathbb{E}_{(s, s') \sim \mathbb{P}_{\mat{Q}^\star, t}^{(L)}}\Bigl[\bigl(f^\star_{\mathcal{D}', L}(s, s') - d^\star\bigr)^2\Bigr] = \delta_L^2,
\]
and under (A6), $\delta^2 := \liminf_{L \to \infty} \delta_L^2 > 0$. Consequently, for all sufficiently large $L$,
\[
  \mathbb{E}\bigl[(\hat{d}_{\mathcal{F}'}^{(L)} - d^\star)^2\bigr] \;<\; \tfrac{1}{2}\delta^2 \;<\; \delta_L^2 \;=\; \mathbb{E}\bigl[(f^\star_{\mathcal{D}', L}(s, s') - d^\star)^2\bigr],
\]
i.e.\ the $\mathcal{F}'$-ML estimator strictly dominates the population-optimal neural predictor in mean squared error.
\end{theorem}}

{\noindent\emph{Scope (squared loss).} The ``population-optimal neural predictor'' here is the squared-loss Bayes regressor $f^\star_{\mathcal{D}', L} = \mathbb{E}_{\mathcal{D}'}[d' \mid s, s']$, the $L^2(\mathcal{D}')$ risk minimizer targeted in (A4); the theorem therefore governs neural estimators trained under squared error (our MSE objective,~\cref{sec:methods}). The log-transformed-MSE and relative-error (MRE) variants minimize different population functionals---their Bayes acts are not $\mathbb{E}_{\mathcal{D}'}[d' \mid s, s']$---and are not literally covered; we expect the same training-mismatch mechanism to apply to each, but state and prove only the squared-error case.}

{The proof is deferred to Appendix~\ref{app:proof:ml_dominates}.}

{The four mismatch sources that contribute to $\delta^2$---training exchangeability prior, training stationary-distribution prior, training generator class, and training time-prior---can be isolated by a partial-swap construction. Because the normalization $\mu(\mat{Q}) = 1$ makes the label $d' = \mu(\mat{Q}')t' = t'$ depend on elapsed time alone, the time prior must be swapped \emph{last}: a non-time mismatch shifts the Bayes estimate of $d' = t'$ only by reweighting the posterior over $t'$, an effect present precisely while the time prior is still diffuse. The training measure factorises as $\mathcal{D}' = \nu_Q' \otimes \nu_\pi' \otimes \mathcal{M}' \otimes \nu_t'$---the exchangeability prior $\nu_Q'$ over off-diagonal rates, the stationary-distribution prior $\nu_\pi'$, the generator class $\mathcal{M}'$, and the time prior $\nu_t'$, with the GTR rate matrix assembled as $Q_{ab} = \rho_{ab}\pi_b$ (\cref{sec:training_corpus}). Swapping each factor for its test counterpart in this order yields $\mathcal{D}'_0 = \mathcal{D}', \mathcal{D}'_1, \dots, \mathcal{D}'_4$, with $b_{k,L}(s, s') := \mathbb{E}_{\mathcal{D}'_k}[d' \mid s, s'] - d^\star$ and per-source biases $\delta_{X,L}^2 := \mathbb{E}_{(\mat{Q}^\star, t)}[(b_{k-1,L} - b_{k,L})^2]$ for $X \in \{Q, \pi, \mathrm{class}, t\}$ at step $k = 1, 2, 3, 4$; write $\delta_X^2 := \limsup_L \delta_{X,L}^2$. The final swap pins the time prior to the test value, so $\mathcal{D}'_4$ is fully test-matched and $b_{4,L} \equiv 0$, while the intermediate biases $b_{1,L}, b_{2,L}, b_{3,L}$ are generally nonzero, so all four components survive.
\begin{corollary}[Source decomposition of the irreducible bias]
\label{cor:bias_decomp}
Under the partial-swap construction above,
\[
  \delta^2 \;\le\; 4\bigl(\delta_Q^2 + \delta_t^2 + \delta_\pi^2 + \delta_{\mathrm{class}}^2\bigr).
\]
\end{corollary}
The proof is deferred to Appendix~\ref{app:proof:bias_decomp}.
The four components suggest interpretations of specific experiments: exchangeability and generator-class mismatch may contribute to the residual OrthoMaM gap after codon-aware re-referencing (\cref{tab:orthomam,app:model_adequacy}); time-prior mismatch may contribute to the 1KITE saturation failure (Table~\ref{tab:onekite}); and stationary-distribution or generator-class mismatch may contribute to the corresponding SRH rows (\cref{tab:srh}). These experiments do not identify the individual $\delta$ components. The per-$\gamma$ matched results in~\cref{tab:q2_gamma_matrix} provide a finite-data counterpoint consistent with reducing mismatch along the controlled non-reversibility axis.}

{\Cref{thm:ml_dominates} clarifies one regime in which the empirical reversal of~\cref{sec:results} is consistent with the theory: when $\mat{Q}^\star$ lies in some $\mathcal{F}' \subseteq \mathrm{GTR}$, the JC and GTR-ML estimators are both consistent and differ only in bias-variance trade-offs (smaller $\mathcal{F}'$ trades smaller variance for larger bias under any misspecification within GTR); under the additional assumption (A6), a neural estimator trained on $\mathcal{D}'$ retains the bias $\delta$. The theorem is silent about the misspecified case $\mat{Q}^\star \notin \mathcal{F}'$: there, $\mathcal{F}'$-ML converges (under White's regularity conditions, when the KL projection onto $\mathcal{F}'$ is unique) to the pseudo-truth minimising KL divergence within $\mathcal{F}'$~\citep{white1982maximum}, and may have larger asymptotic MSE than a well-trained neural estimator. Settling that regime is genuinely open and is precisely where the log-det and paralinear estimators of~\cref{rmk:beyond_rev} are designed to take over.}

\subsection{Mechanisms and boundary cases for the conditional-shift decomposition}
\label{app:conditional_shift_mechanisms}

{
Corollary~\ref{cor:positive-measure} shows that a positive-measure conditional mismatch creates a target-error lower bound. We now give one mechanism by which such a mismatch can arise: the simulation and target distributions may assign different posterior weights to latent evolutionary regimes, even when the regime-specific conditional distance maps themselves are unchanged. Here, we use ``regime'' in the broad sense of an evolutionary setting that affects the conditional distance associated with an observed input.

\begin{lemma}[Latent-regime posterior shift induces conditional mismatch] \label{lem:latent-regime-shift}
Suppose the joint laws \(\mathcal D_L^0\) and \(\mathcal D_L^\star\) are extended to include a latent evolutionary regime \(R\in\{1,2\}\). Assume that, within each regime, the simulation and target conditional distance maps agree:
\[ \bar d_r(z) := \mathbb E_0[Y_L\mid Z_L=z,R=r] = \mathbb E_\star[Y_L\mid Z_L=z,R=r], \qquad r\in\{1,2\}. \]
Let 
\[ w_0(z) := \mathbb P_0(R=1\mid Z_L=z), \qquad w_\star(z) := \mathbb P_\star(R=1\mid Z_L=z). \]
Then, for every \(z\) where the above conditional quantities are defined, \[ m_L^0(z)-m_L^\star(z) = \big(w_0(z)-w_\star(z)\big) \big(\bar d_1(z)-\bar d_2(z)\big). \]

Consequently, suppose there exist constants \(\alpha>0\), \(\eta>0\), and \(\Delta>0\), and a measurable set \(B_L\), such that
    \[ \mathcal D^\star_{L,Z}(B_L)\ge \alpha, \]
and for almost every \(z\in B_L\) under the target marginal distribution
\(\mathcal D^\star_{L,Z}\), 
\[ |w_0(z)-w_\star(z)|\ge \eta \qquad\text{and}\qquad |\bar d_1(z)-\bar d_2(z)|\ge \Delta . \]  
Then 
\[ \mathcal R_\star(m_L^0)-\mathcal R_\star(m_L^\star) \ge \alpha\eta^2\Delta^2 . \]
\end{lemma}

The proof is deferred to Appendix~\ref{app:proof:latent-regime-shift}.

\medskip \noindent \textbf{Interpretation.}
Lemma~\ref{lem:latent-regime-shift} gives one mechanism behind the positive-measure mismatch condition in Corollary~\ref{cor:positive-measure}. The key point is that the simulation and target distributions may agree within each latent evolutionary regime, but still disagree after the regime is marginalized out. In particular, for a fixed observed input \(Z_L=z\), both distributions may assign the same expected distance if the regime \(R\) is known. However, if the regime is not observed, the simulation and target distributions can place different posterior weights on the possible regimes. When the regimes imply different expected distances, this difference in posterior weights leads to different averaged conditional maps \(m_L^0(z)\) and \(m_L^\star(z)\). Thus, the mismatch required in Corollary~\ref{cor:positive-measure} can arise even when the within-regime distance rules themselves are unchanged.

The latent-regime lemma explains one way the conditional-shift term can arise.
We now turn to the other term in Theorem~\ref{thm:conditional-shift}: the
target Bayes risk caused by limiting the predictor to a particular input
representation.

\begin{corollary}[Richer context reduces representation-limited uncertainty]
\label{cor:richer-context}
Let \(Z_L^{\mathrm{pair}}\) denote a pairwise representation, and let 
\[ Z_L^{\mathrm{ctx}} := (Z_L^{\mathrm{pair}}, C_L) \]
denote an enriched representation that augments the pairwise input with additional context \(C_L\), such as sub-alignment or MSA-level information.
Then
\[
    \mathbb E_\star\!\left[
        \operatorname{Var}_\star(Y_L\mid Z_L^{\mathrm{ctx}})
    \right]
    \le
    \mathbb E_\star\!\left[
        \operatorname{Var}_\star(Y_L\mid Z_L^{\mathrm{pair}})
    \right].
\] 
Thus, conditioning on additional sub-alignment or MSA-level context can reduce,
or leave unchanged, the representation-limited target Bayes risk.
\end{corollary}

The proof is deferred to Appendix~\ref{app:proof:richer-context}.

The previous results identify mechanisms that can create or reduce the two terms in Theorem~\ref{thm:conditional-shift}. We close with a simple sanity check: if the simulation and target conditional distance maps agree on the target support, then the simulation-to-reference conditional-shift term vanishes.

\begin{corollary}[Matched conditionals remove the conditional-shift term] \label{cor:matched-conditionals}
Suppose that the simulation and target conditional distance maps agree on the target support: 
\[ m_L^0(z)=m_L^\star(z) \qquad \text{for almost every } z \text{ in the support of } \mathcal D^\star_{L,Z}. \]
Then 
\[ \mathcal R_\star(m_L^0) = \mathcal R_\star(m_L^\star) = \mathbb E_\star\!\left[ \operatorname{Var}_\star(Y_L\mid Z_L) \right]. \]

Equivalently, the simulation-to-reference conditional-shift term in Theorem~\ref{thm:conditional-shift} is zero.
\end{corollary}
The proof is deferred to Appendix~\ref{app:proof:matched-conditionals}.

\medskip \noindent \textbf{Interpretation.}
Corollary~\ref{cor:matched-conditionals} shows that the conditional-shift term is not an unavoidable penalty for simulation-trained predictors. If the simulation distribution induces the same conditional distance map as the target distribution on the target inputs, then the simulation-trained population predictor is also target-optimal among predictors using \(Z_L\). Thus, the lower bounds above are specifically about simulation-to-reference conditional shift, not about neural estimation in general.
}

\section{Alphabet-size generalization of the underestimation bound}
\label{app:alphabet_K}

For completeness we record the general-alphabet form of the underestimation results of \cref{thm:underest,thm:underest_quant}.

\begin{theorem}[Alphabet-$K$ generalization]
\label{thm:underest_K}
Let $\mat{Q}$ be an irreducible, time-reversible CTMC rate matrix on a finite alphabet of size $K \ge 2$ with stationary distribution $\vv{\pi}$, normalized to unit expected substitution rate. Let $\alpha := 1 - \sum_a \pi_a^2 \in (0, (K-1)/K]$, and define the classical Poisson (equal-input) distance estimator~\citep{zuckerkandl1965evolutionary}
\[
\hat{d}_{\mathrm{Poiss}}(p)  :=  -\tfrac{K-1}{K} \ln \Bigl(1 - \tfrac{K}{K-1} p\Bigr).
\]
Then for all $t \ge 0$,
\[
\hat{d}_{\mathrm{Poiss}} \bigl(p_{\mat{Q}}(t)\bigr)  \le  t,
\qquad
t - \hat{d}_{\mathrm{Poiss}} \bigl(p_{\mat{Q}}(t)\bigr)  \ge  \Delta_K(t, \alpha)  :=  t + \tfrac{K-1}{K}\ln \Bigl(1 - \tfrac{K\alpha}{K-1}\bigl(1 - e^{-t/\alpha}\bigr)\Bigr)  \ge  0,
\]
with equality in the first inequality for every $t>0$ iff $\mat{Q}$ is the Poisson generator (uniform $\vv{\pi}$ and $\lambda_1 = \cdots = \lambda_{K-1} = -K/(K-1)$). The small-$t$ expansion is $\Delta_K(t, \alpha) = \bigl(\tfrac{1}{2\alpha} - \tfrac{K}{2(K-1)}\bigr) t^2 + O(t^3)$. The case $K = 4$ recovers \cref{thm:underest,thm:underest_quant}; the case $K = 20$ specializes to amino-acid alphabets, with constants $19/20$ and $20/19$.
\end{theorem}

\noindent\textit{Interpretation.} The underestimation is not an artifact of the four-letter DNA
  alphabet. For any alphabet of size $K$, the matching equal-rates corrector---the Poisson distance,
  the $K$-state analogue of JC---underestimates the truth in the same structural way, with a bound
  of identical form governed by the same composition scalar $\alpha$. Two cases anchor it: $K=4$
  reproduces the DNA theorems (a consistency check), and $K=20$ covers amino acids, where the
  Poisson correction is the standard training-free protein distance, with constants $\tfrac{19}{20}$
  and $\tfrac{20}{19}$. The takeaway is that the virtue of a simple corrector---systematic but
  bounded, composition-controlled bias---is alphabet-universal, so the protein analogue of JC
  inherits the robustness we document for DNA. Whether a learned estimator can beat it on real
  protein data is a separate, open question we leave to future work: the larger alphabet leaves more
  headroom above the Poisson baseline, but it is also where training-distribution mismatch may bite
  hardest.
  
The proof is deferred to Appendix~\ref{app:proof:underest_K}.

\section{Proofs}
\label{app:proofs}

\noindent\textbf{Proof roadmap.}
For orientation, the proof subsections below are listed in the order in which they appear in this appendix:
\ref{app:proof:nonident} Proposition~\ref{prop:nonident};
\ref{app:proof:rank} Theorem~\ref{thm:rank};
\ref{app:proof:underest} Theorem~\ref{thm:underest};
\ref{app:proof:underest_quant} Theorem~\ref{thm:underest_quant};
\ref{app:proof:underest_K} Theorem~\ref{thm:underest_K};
\ref{app:proof:conditional-shift} Theorem~\ref{thm:conditional-shift};
\ref{app:proof:positive-measure} Corollary~\ref{cor:positive-measure};
\ref{app:proof:ml-dominates-shifted-neural} Corollary~\ref{cor:ml-dominates-shifted-neural};
\ref{app:proof:latent-regime-shift} Lemma~\ref{lem:latent-regime-shift};
\ref{app:proof:richer-context} Corollary~\ref{cor:richer-context};
\ref{app:proof:matched-conditionals} Corollary~\ref{cor:matched-conditionals};
\ref{app:proof:ml_dominates} Theorem~\ref{thm:ml_dominates};
and \ref{app:proof:bias_decomp} Corollary~\ref{cor:bias_decomp}.

\proofappendixsubsection{Proof of Proposition~\ref{prop:nonident}}{app:proof:nonident}

\begin{proof}
  The site-pairs $(s_m,s'_m)$ are i.i.d.\ with $\Pr[s_m=a,s'_m=b]=\sum_c \pi_c P_{ca}(t/2)P_{cb}(t/2)$,
  so by the strong law of large numbers $F_{ab}\to\Pr[s_m=a,s'_m=b]$ a.s.\ as $L\to\infty$; the limiting
  law is a function of $(\mat Q,t)$ only through $\mat P(t)=e^{\mat Q t}$. For any $c>0$,
  $e^{(c\mat Q)(t/c)}=e^{\mat Q t}$, so $(\mat Q,t)$ and $(c\mat Q,t/c)$ induce identical site-pattern
  distributions and cannot be told apart from the pair alone; only gauge-invariant quantities---in
  particular the expected number of substitutions $\mu(\mat Q)\,t$, fixed by the normalization
  \eqref{eq:normalize}---are identifiable. This is the standard branch-length confounding of
  substitution models~\citep{felsenstein1981evolutionary,chang1996}.
  \end{proof}

\proofappendixsubsection{Proof of Theorem~\ref{thm:rank}}{app:proof:rank}

\begin{proof}
The key idea is to decompose $p(t)$ into a sum of decaying exponentials using the spectral structure of $\mat{Q}$, then observe that the derivative of each term is non-negative.

Since $\mat{Q}$ is time-reversible, the change of basis $\mat{S} = \mat{D}_{\vv{\pi}}^{1/2}\mat{Q}\mat{D}_{\vv{\pi}}^{-1/2}$ (where $\mat{D}_{\vv{\pi}} = \mathrm{diag}(\vv{\pi})$) produces a real symmetric matrix. This is the payoff of time-reversibility: detailed balance $\pi_a Q_{ab} = \pi_b Q_{ba}$ implies $S_{ab} = S_{ba}$, so $\mat{S}$ has a real eigendecomposition $\mat{S} = \mat{U}\mat{\Lambda}\mat{U}^\top$ with orthogonal $\mat{U}$ and eigenvalues $0 = \lambda_0 > \lambda_1 \ge \cdots \ge \lambda_3$. The zero eigenvalue corresponds to the stationary distribution; all others are strictly negative because $\mat{Q}$ is irreducible (every nucleotide communicates with every other, so the process mixes).

Define the spectral weights $c_k = \sum_a \pi_a  u_{ka}^2 \ge 0$, where $u_{ka}$ denotes the $a$-th component of the $k$-th eigenvector of $\mat{S}$. These weights are non-negative (sums of squares scaled by the positive $\pi_a$) and satisfy $\sum_k c_k = 1$. Using the spectral decomposition of $\mat{P}(t)$, the expected mismatch fraction becomes
\begin{equation}\label{eq:p_spectral}
p(t) = 1 - \sum_{k=0}^{3} c_k  e^{\lambda_k t}.
\end{equation}
At $t = 0$, $p(0) = 1 - \sum_k c_k = 0$ (identical sequences); as $t \to \infty$ the terms with $k \ge 1$ vanish, leaving $p(t) \to 1 - c_0$. The rate at which mismatches accumulate is
\[
\frac{dp}{dt} = -\sum_{k=1}^{3} c_k \lambda_k  e^{\lambda_k t} > 0,
\]
since each term has $c_k \ge 0$, $\lambda_k < 0$, and $e^{\lambda_k t} > 0$, making $-c_k \lambda_k e^{\lambda_k t} \ge 0$. At least one $c_k > 0$ for $k \ge 1$: otherwise $\sum_{k \ge 1} c_k = 0$ forces $c_0 = 1$, and since the $\lambda_0$-eigenvector of $\mat{S}$ is $(\sqrt{\pi_a})_a$ we have $c_0 = \sum_a \pi_a u_{0a}^2 = \sum_a \pi_a^2$; then $\sum_a \pi_a^2 = 1$ with $\sum_a \pi_a = 1$ and $\pi_a \ge 0$ forces $\vv{\pi}$ onto a single state, contradicting irreducibility (which gives $\pi_a > 0$ for all $a$). The sum is therefore strictly positive.
\end{proof}

\proofappendixsubsection{Proof of Theorem~\ref{thm:underest}}{app:proof:underest}

\begin{proof}
The proof has three steps: (1)~use a key identity from rate normalization, (2)~apply Jensen's inequality to the spectral expansion, and (3)~verify the resulting bound via a convexity argument.

\textit{Step~1: Rate normalization identity.} The normalization condition~\eqref{eq:normalize} states $-\sum_a \pi_a Q_{aa} = 1$. Because the diagonal of the symmetrized matrix $\mat{S}$ equals the diagonal of $\mat{Q}$ (the similarity transform preserves diagonal entries when $\mat{D}_{\vv{\pi}}$ is diagonal), we can rewrite this using the spectral decomposition: $\sum_a \pi_a Q_{aa} = \sum_a \pi_a S_{aa} = \sum_k c_k \lambda_k$. Since $c_0 \lambda_0 = 0$, we obtain
\begin{equation}\label{eq:rate_identity}
\sum_{k \ge 1} c_k \lambda_k = -1.
\end{equation}
This identity anchors the proof: it connects the overall substitution rate (a physical quantity) to the spectral weights and eigenvalues (the algebraic quantities in our decomposition).

\textit{Step~2: Jensen's inequality.} The weights $w_k = c_k / (1 - c_0)$ for $k \ge 1$ form a probability distribution (they are non-negative and sum to one). By~\eqref{eq:rate_identity}, their weighted average eigenvalue is $\bar{\lambda} = \sum_{k \ge 1} w_k \lambda_k = -1/(1 - c_0)$. Since $x \mapsto e^{xt}$ is convex for any $t \ge 0$, Jensen's inequality gives
\begin{equation}\label{eq:jensen}
\sum_{k \ge 1} c_k  e^{\lambda_k t}  =  (1 - c_0) \sum_{k \ge 1} w_k  e^{\lambda_k t}  \ge  (1 - c_0)  e^{\bar{\lambda} t}  =  (1 - c_0)  e^{-t/(1-c_0)}.
\end{equation}

\textit{Step~3: Monotonicity argument.} Set $\alpha := 1 - c_0 = 1 - \sum_a \pi_a^2$. By Cauchy--Schwarz, $1 = (\sum_a \pi_a)^2 \le 4\sum_a \pi_a^2$, so $\sum_a \pi_a^2 \ge \tfrac{1}{4}$, hence $\alpha \in (0, \tfrac{3}{4}]$, with $\alpha = \tfrac{3}{4}$ iff $\vv{\pi}$ is uniform; $\alpha > 0$ because irreducibility implies $\pi_a > 0$, ruling out a Dirac stationary distribution. The inequality $p_{\mat{Q}}(t) \le p_{\mathrm{JC}}(t)$ reduces to
\[
g(t) := \alpha  e^{-t/\alpha} + \bigl(\tfrac{3}{4} - \alpha\bigr) - \tfrac{3}{4}  e^{-4t/3}  \ge  0.
\]
Substituting $v := e^{-4t/3} \in (0, 1]$ and $\beta := 3/(4\alpha) \ge 1$ (so that $e^{-t/\alpha} = v^\beta$), the inequality becomes
\[
h(v) := \alpha v^\beta + (\tfrac{3}{4} - \alpha) - \tfrac{3}{4} v \ge 0 \qquad \text{for all } v \in [0, 1].
\]
Using the identity $\alpha\beta = 3/4$, the derivative is $h'(v) = \alpha\beta v^{\beta-1} - \tfrac{3}{4} = \tfrac{3}{4}(v^{\beta-1} - 1) \le 0$ on $[0, 1]$, with $h'(1) = 0$ and $h'(v) < 0$ for $v \in (0, 1)$ whenever $\beta > 1$. Hence $h$ is non-increasing on $[0, 1]$, and $\min_{v \in [0, 1]} h(v) = h(1) = \alpha + (\tfrac{3}{4} - \alpha) - \tfrac{3}{4} = 0$. Therefore $h(v) \ge 0$ on $[0, 1]$.

For equality $h \equiv 0$, we need $h(0) = \tfrac{3}{4} - \alpha = 0$, hence $\alpha = \tfrac{3}{4}$ and $\vv{\pi}$ is uniform. Full equality $p_{\mat{Q}}(t) = p_{\mathrm{JC}}(t)$ additionally requires that Jensen's inequality~\eqref{eq:jensen} be tight, which for the strictly convex exponential holds iff all $\lambda_k$ are equal: $\lambda_1 = \lambda_2 = \lambda_3 = -\tfrac{4}{3}$. Uniform $\vv{\pi}$ with three equal eigenvalues characterizes the JC model. For the pointwise statement, fix $\mat{Q} \ne \mathrm{JC}$: if $\alpha < \tfrac{3}{4}$ then $h'(v) < 0$ on $(0, 1)$ gives $h(v) > 0$, i.e.\ $p_{\mat{Q}}(t) < p_{\mathrm{JC}}(t)$, at every $t > 0$; if $\alpha = \tfrac{3}{4}$ but the $\lambda_k$ are not all equal, Jensen~\eqref{eq:jensen} is strict at every $t > 0$. Either way the inequality is strict at every $t > 0$.
\end{proof}

\proofappendixsubsection{Proof of Theorem~\ref{thm:underest_quant}}{app:proof:underest_quant}

\begin{proof}
\textit{Step 1 (re-use Jensen).} The bound $\sum_{k \ge 1} c_k  e^{\lambda_k t} \ge \alpha  e^{-t/\alpha}$ established in~\eqref{eq:jensen} is equivalent, after subtracting both sides from $1 - c_0 = \alpha$, to $p_{\mat{Q}}(t) \le \alpha(1 - e^{-t/\alpha})$.

\textit{Step 2 (apply $\hat{d}_{\mathrm{JC}}$).} Since $\alpha \le 3/4$, the upper bound $\alpha(1 - e^{-t/\alpha})$ stays in $[0, \alpha) \subseteq [0, \tfrac{3}{4})$ where $\hat{d}_{\mathrm{JC}}$ is strictly increasing, so
\[
\hat{d}_{\mathrm{JC}} \bigl(p_{\mat{Q}}(t)\bigr)  \le  \hat{d}_{\mathrm{JC}} \bigl(\alpha(1 - e^{-t/\alpha})\bigr)  =  -\tfrac{3}{4} \ln \Bigl(1 - \tfrac{4\alpha}{3}(1 - e^{-t/\alpha})\Bigr).
\]
Subtracting from $t$ gives $t - \hat{d}_{\mathrm{JC}}(p_{\mat{Q}}(t)) \ge \Delta(t, \alpha)$.

\textit{Step 3 ($\Delta \ge 0$).} Reusing Step~3 of the proof of \cref{thm:underest}, $\alpha(1 - e^{-t/\alpha}) \le \tfrac{3}{4}(1 - e^{-4t/3}) = p_{\mathrm{JC}}(t)$, so $\hat{d}_{\mathrm{JC}}(\alpha(1 - e^{-t/\alpha})) \le \hat{d}_{\mathrm{JC}}(p_{\mathrm{JC}}(t)) = t$, hence $\Delta(t, \alpha) \ge 0$.

\textit{Step 4 (small-$t$ expansion).} With $y := \tfrac{4\alpha}{3}(1 - e^{-t/\alpha})$,
\begin{align*}
y &= \tfrac{4\alpha}{3}\bigl(1 - e^{-t/\alpha}\bigr) = \tfrac{4t}{3} - \tfrac{2t^2}{3\alpha} + O(t^3), \\
\tfrac{3}{4}\ln(1 - y) &= \tfrac{3}{4}\bigl(-y - \tfrac{y^2}{2}\bigr) + O(t^3) = -t + \bigl(\tfrac{1}{2\alpha} - \tfrac{2}{3}\bigr) t^2 + O(t^3), \\
\Delta(t, \alpha) = t + \tfrac{3}{4}\ln(1 - y) &= \bigl(\tfrac{1}{2\alpha} - \tfrac{2}{3}\bigr) t^2 + O(t^3).
\end{align*}
Cauchy--Schwarz gives $\alpha \le \tfrac{3}{4}$, so the leading coefficient $\tfrac{1}{2\alpha} - \tfrac{2}{3} \ge 0$, with equality iff $\vv{\pi}$ is uniform.
\end{proof}

\proofappendixsubsection{Proof of Theorem~\ref{thm:underest_K}}{app:proof:underest_K}

\begin{proof}
Steps~1--2 of \cref{thm:underest} are alphabet-independent and transfer verbatim: the spectral expansion $p_{\mat{Q}}(t) = 1 - \sum_{k=0}^{K-1} c_k e^{\lambda_k t}$, the rate identity $\sum_{k \ge 1} c_k \lambda_k = -1$~\eqref{eq:rate_identity}, and the Jensen bound $\sum_{k \ge 1} c_k e^{\lambda_k t} \ge \alpha e^{-t/\alpha}$~\eqref{eq:jensen} (equivalently $p_{\mat{Q}}(t) \le \alpha(1 - e^{-t/\alpha})$). The $K$-dependence enters only through the constants, via $3/4 \to (K-1)/K$, $4/3 \to K/(K-1)$, $-4/3 \to -K/(K-1)$.

\textit{Underestimation and gap.} Cauchy--Schwarz gives $1 = (\sum_a \pi_a)^2 \le K \sum_a \pi_a^2$, hence $\alpha \le (K-1)/K$. Applying the increasing map $\hat{d}_{\mathrm{Poiss}}$ to $p_{\mat{Q}}(t) \le \alpha(1 - e^{-t/\alpha})$ gives $\hat{d}_{\mathrm{Poiss}}(p_{\mat{Q}}(t)) \le -\tfrac{K-1}{K}\ln\bigl(1 - \tfrac{K\alpha}{K-1}(1 - e^{-t/\alpha})\bigr)$, i.e.\ $t - \hat{d}_{\mathrm{Poiss}}(p_{\mat{Q}}(t)) \ge \Delta_K(t,\alpha)$. The monotonicity step of \cref{thm:underest} substitutes $v := e^{-Kt/(K-1)}$ and $\beta := (K-1)/(K\alpha) \ge 1$ (so $\alpha\beta = (K-1)/K$, $e^{-t/\alpha} = v^\beta$), after which $h'(v) = \tfrac{K-1}{K}(v^{\beta-1} - 1) \le 0$ gives $h(v) \ge h(1) = 0$, i.e.\ $\alpha(1 - e^{-t/\alpha}) \le \tfrac{K-1}{K}(1 - e^{-Kt/(K-1)})$; applying $\hat{d}_{\mathrm{Poiss}}$ yields $\Delta_K(t,\alpha) \ge 0$.

\textit{Small-$t$ expansion.} With $y := \tfrac{K\alpha}{K-1}(1 - e^{-t/\alpha})$, the Step-4 computation of \cref{thm:underest_quant} under $4/3 \to K/(K-1)$ gives $\Delta_K(t,\alpha) = \bigl(\tfrac{1}{2\alpha} - \tfrac{K}{2(K-1)}\bigr)t^2 + O(t^3)$.

\textit{Equality.} $\hat{d}_{\mathrm{Poiss}}(p_{\mat{Q}}(t)) = t$ requires $h \equiv 0$, hence $h(0) = (K-1)/K - \alpha = 0$ (uniform $\vv{\pi}$), and Jensen~\eqref{eq:jensen} tight, hence all $\lambda_k$ ($k \ge 1$) equal; the rate identity then forces $\lambda_1 = \cdots = \lambda_{K-1} = -1/\alpha = -K/(K-1)$, the Poisson generator.
\end{proof}

\proofappendixsubsection{Proof of Theorem~\ref{thm:conditional-shift}}{app:proof:conditional-shift}

{
\begin{proof}
    By definition,
\[
    m_L^\star(Z_L)=\mathbb E_\star[Y_L\mid Z_L].
\]
Add and subtract \(m_L^\star(Z_L)\) inside the target prediction error:
\[
    m_L^0(Z_L)-Y_L
    =
    \big(m_L^0(Z_L)-m_L^\star(Z_L)\big)
    +
    \big(m_L^\star(Z_L)-Y_L\big).
\]
Define
\[
    \Delta_L := m_L^0(Z_L)-m_L^\star(Z_L),
    \qquad
    \varepsilon_L := m_L^\star(Z_L)-Y_L.
\]
Then
\[
    m_L^0(Z_L)-Y_L=\Delta_L+\varepsilon_L.
\]
Squaring and taking expectation under the target distribution gives
\[
    \mathcal R_\star(m_L^0)
    =
    \mathbb E_\star[\Delta_L^2]
    +
    \mathbb E_\star[\varepsilon_L^2]
    +
    2\mathbb E_\star[\Delta_L\varepsilon_L].
\]
We now show that the cross term is zero. Since \(\Delta_L\) is a measurable
function of \(Z_L\), the law of total expectation yields:
\[
    \mathbb E_\star[\Delta_L\varepsilon_L]
    =
    \mathbb E_\star\!\left[
        \mathbb E_\star[\Delta_L\varepsilon_L\mid Z_L]
    \right]
    =
    \mathbb E_\star\!\left[
        \Delta_L\,\mathbb E_\star[\varepsilon_L\mid Z_L]
    \right].
\]
Observing that
\[
    \mathbb E_\star[\varepsilon_L\mid Z_L]
    =
    \mathbb E_\star[m_L^\star(Z_L)-Y_L\mid Z_L]
    =
    m_L^\star(Z_L)-\mathbb E_\star[Y_L\mid Z_L]
    =
    0,
\]
we conclude
\(
    \mathbb E_\star[\Delta_L\varepsilon_L]=0.
\)
Thus
\[
    \mathcal R_\star(m_L^0)
    =
    \mathbb E_\star[\Delta_L^2]
    +
    \mathbb E_\star[\varepsilon_L^2].
\]
The first term is
\[
    \mathbb E_\star[\Delta_L^2]
    =
    \mathbb E_\star\!\left[
        \big(m_L^0(Z_L)-m_L^\star(Z_L)\big)^2
    \right].
\]
For the second term, condition on \(Z_L\):
\[
    \mathbb E_\star[\varepsilon_L^2\mid Z_L]
    =
    \mathbb E_\star\!\left[
        \big(m_L^\star(Z_L)-Y_L\big)^2\mid Z_L
    \right]
    =
    \operatorname{Var}_\star(Y_L\mid Z_L),
\]
because \(m_L^\star(Z_L)=\mathbb E_\star[Y_L\mid Z_L]\). Taking expectation gives
\[
    \mathbb E_\star[\varepsilon_L^2]
    =
    \mathbb E_\star\!\left[
        \operatorname{Var}_\star(Y_L\mid Z_L)
    \right].
\]
Combining the two terms proves
\[
    \mathcal R_\star(m_L^0)
    =
    \mathbb E_\star\!\left[
        \operatorname{Var}_\star(Y_L\mid Z_L)
    \right]
    +
    \mathbb E_\star\!\left[
        \big(m_L^0(Z_L)-m_L^\star(Z_L)\big)^2
    \right].
\]
Finally, applying the same identity with \(m_L^0=m_L^\star\) gives
\[
    \mathcal R_\star(m_L^\star)
    =
    \mathbb E_\star\!\left[
        \operatorname{Var}_\star(Y_L\mid Z_L)
    \right].
\]
Subtracting this from the previous display yields
\[
    \mathcal R_\star(m_L^0)-\mathcal R_\star(m_L^\star)
    =
    \mathbb E_\star\!\left[
        \big(m_L^0(Z_L)-m_L^\star(Z_L)\big)^2
    \right].
\]
This completes the proof.
\end{proof}
}

\proofappendixsubsection{Proof of Corollary~\ref{cor:positive-measure}}{app:proof:positive-measure}

{
\begin{proof}
    By Theorem~\ref{thm:conditional-shift},
\[
    \mathcal R_\star(m_L^0)-\mathcal R_\star(m_L^\star)
    =
    \mathbb E_\star\!\left[
        \big(m_L^0(Z_L)-m_L^\star(Z_L)\big)^2
    \right].
\]
Let
\[
    B_L :=
    \left\{z:
    |m_L^0(z)-m_L^\star(z)|\ge \gamma
    \right\}.
\]
By assumption, \(\mathcal D^\star_{L,Z}(B_L)\ge \alpha\). Therefore,
\[
    \mathbb E_\star\!\left[
        \big(m_L^0(Z_L)-m_L^\star(Z_L)\big)^2
    \right]
    \ge
    \mathbb E_\star\!\left[
        \gamma^2 \mathbf 1_{\{Z_L\in B_L\}}
    \right]
    =
    \gamma^2 \mathcal D^\star_{L,Z}(B_L)
    \ge
    \alpha\gamma^2 .
\]
Since \(\mathcal R_\star(m_L^\star)\ge0\), this also implies \(\mathcal R_\star(m_L^0)\ge\mathcal R_\star(m_L^\star)+\alpha\gamma^2\ge\alpha\gamma^2\).
\end{proof}
}

\proofappendixsubsection{Proof of Corollary~\ref{cor:ml-dominates-shifted-neural}}{app:proof:ml-dominates-shifted-neural}

{
\begin{proof}
    By Corollary~\ref{cor:positive-measure}, the persistent conditional-shift
assumption implies that, for all sufficiently large \(L\),
\[
    \mathcal R_\star(m_L^0)
    -
    \mathcal R_\star(m_L^\star)
    \ge
    \alpha\gamma^2 .
\]
Since \(\mathcal R_\star(m_L^\star)\ge 0\), it follows that
\[
    \mathcal R_\star(m_L^0)\ge \alpha\gamma^2 .
\]
On the other hand, the correctly specified ML assumption gives
\[
    \mathbb E_\star\!\left[
        \big(\widehat d_{F^0}^{(L)}-Y_L\big)^2
    \right]
    \le
    \frac{C}{L}.
\]
For all sufficiently large \(L\) with \(L>C/(\alpha\gamma^2)\), we have
\[
    \mathbb E_\star\!\left[
        \big(\widehat d_{F^0}^{(L)}-Y_L\big)^2
    \right]
    \le
    \frac{C}{L}
    <
    \alpha\gamma^2
    \le
    \mathcal R_\star(m_L^0).
\]
This proves the claim.
\end{proof}
}

\proofappendixsubsection{Proof of Lemma~\ref{lem:latent-regime-shift}}{app:proof:latent-regime-shift}

{
\begin{proof}
By the law of total expectation under the simulation distribution, 
\[ m_L^0(z) = \mathbb E_0[Y_L\mid Z_L=z] = w_0(z)\bar d_1(z) + \big(1-w_0(z)\big)\bar d_2(z). \] 

Similarly, under the target distribution, 
\[ m_L^\star(z) = \mathbb E_\star[Y_L\mid Z_L=z] = w_\star(z)\bar d_1(z) + \big(1-w_\star(z)\big)\bar d_2(z). \]

Subtracting the two displays gives 
\[ m_L^0(z)-m_L^\star(z) = \big(w_0(z)-w_\star(z)\big) \big(\bar d_1(z)-\bar d_2(z)\big). \]

On the set \(B_L\), the assumptions imply that 
\[ |m_L^0(z)-m_L^\star(z)| \ge \eta\Delta \]
for almost every \(z\in B_L\) with respect to \(\mathcal D^\star_{L,Z}\).

Therefore, Corollary~\ref{cor:positive-measure}, applied with \(\gamma=\eta\Delta\), yields \[ \mathcal R_\star(m_L^0)-\mathcal R_\star(m_L^\star) \ge \alpha(\eta\Delta)^2 = \alpha\eta^2\Delta^2 . \] This completes the proof.
\end{proof}
}

\proofappendixsubsection{Proof of Corollary~\ref{cor:richer-context}}{app:proof:richer-context}

{
\begin{proof}
All expectations and variances in this proof are taken under the target distribution \(\mathcal D_L^\star\). Since 
\[ Z_L^{\mathrm{ctx}}=(Z_L^{\mathrm{pair}},C_L), \] 
the context-enriched representation contains all the information in the pairwise representation. Therefore, conditioning on \(Z_L^{\mathrm{ctx}}\) is a refinement of conditioning on \(Z_L^{\mathrm{pair}}\).

By the law of total variance, applied conditionally on 
\(Z_L^{\mathrm{pair}}\), \[ \operatorname{Var}_\star(Y_L\mid Z_L^{\mathrm{pair}}) = \mathbb E_\star\!\left[ \operatorname{Var}_\star(Y_L\mid Z_L^{\mathrm{ctx}}) \mid Z_L^{\mathrm{pair}} \right] + \operatorname{Var}_\star\!\left( \mathbb E_\star[Y_L\mid Z_L^{\mathrm{ctx}}] \mid Z_L^{\mathrm{pair}} \right). \]

The second term is nonnegative. Hence, 
\[ \operatorname{Var}_\star(Y_L\mid Z_L^{\mathrm{pair}}) \ge \mathbb E_\star\!\left[ \operatorname{Var}_\star(Y_L\mid Z_L^{\mathrm{ctx}}) \mid Z_L^{\mathrm{pair}} \right]. \]

Taking expectation under \(\mathcal D_L^\star\) and using the law of total expectation gives 
\[ \mathbb E_\star\!\left[ \operatorname{Var}_\star(Y_L\mid Z_L^{\mathrm{pair}}) \right] \ge \mathbb E_\star\!\left[ \operatorname{Var}_\star(Y_L\mid Z_L^{\mathrm{ctx}}) \right]. \]

This proves the stated inequality.

Finally, by Theorem~\ref{thm:conditional-shift}, the smallest target risk achievable by a squared-loss predictor using a representation \(Z\) is \[ \mathbb E_\star[ \operatorname{Var}_\star(Y_L\mid Z) ]. \] Applying this once with \(Z=Z_L^{\mathrm{pair}}\) and once with \(Z=Z_L^{\mathrm{ctx}}\) shows that adding context can only reduce, or leave unchanged, the representation-limited target Bayes risk.
\end{proof}
}

\proofappendixsubsection{Proof of Corollary~\ref{cor:matched-conditionals}}{app:proof:matched-conditionals}

{
\begin{proof}
    By Theorem~\ref{thm:conditional-shift}, 
    \[ \mathcal R_\star(m_L^0)-\mathcal R_\star(m_L^\star) = \mathbb E_\star\!\left[ \big(m_L^0(Z_L)-m_L^\star(Z_L)\big)^2 \right]. 
    \]
    If \(m_L^0(z)=m_L^\star(z)\) for \(\mathcal D^\star_{L,Z}\)-almost every \(z\), then 
    \[ m_L^0(Z_L)-m_L^\star(Z_L)=0 \] almost surely under \(\mathcal D_L^\star\). Therefore, 
    \[ \mathbb E_\star\!\left[ \big(m_L^0(Z_L)-m_L^\star(Z_L)\big)^2 \right] = 0. \]
    Hence 
    \[ \mathcal R_\star(m_L^0)=\mathcal R_\star(m_L^\star). \]
    The expression for \(\mathcal R_\star(m_L^\star)\) follows from Theorem~\ref{thm:conditional-shift}.
\end{proof}
}

\proofappendixsubsection{Proof of Theorem~\ref{thm:ml_dominates}}{app:proof:ml_dominates}

{\begin{proof}
We prove (a) consistency and asymptotic normality of the $\mathcal{F}'$-MLE, (b) the bias-variance lower bound on the neural predictor, and (c) strict dominance.
\\[2pt]
\emph{Identifiability.} By~\cref{prop:nonident}, $(\mat{Q}, t) \mapsto e^{\mat{Q} t}$ is invariant under $(\mat{Q}, t) \mapsto (c\mat{Q}, t/c)$, so the normalization $\mu(\mat{Q}) = 1$ removes this scalar gauge (only $c = 1$ preserves $\mu = 1$). Full identifiability of $(\mat{Q}, t)$ from the pair-marginal on the resulting normalized manifold is then hypothesis (A2), taken on $\Theta := \mathcal{F}' \times (0, \infty)$.
\\[2pt]
\emph{(a) ML consistency and CLT.} The one-site pair marginal $p_{(\mat{Q}, t)}(a, b) = \sum_c \pi_c [e^{\mat{Q} t/2}]_{ca} [e^{\mat{Q} t/2}]_{cb}$ is supported on the finite alphabet $\Sigma^2$, sites are i.i.d., and the joint log-likelihood is $\ell_L(\mat{Q}, t) = \sum_{m=1}^{L} \log p_{(\mat{Q}, t)}(s_m, s'_m)$. On a compact neighbourhood $\Theta_0 \subseteq \Theta$ of $(\mat{Q}^\star, t)$: $(i)$~$(\mat{Q}, t) \mapsto e^{\mat{Q} t}$ is real-analytic, hence so is $p_{(\mat{Q}, t)}$; $(ii)$~$p_{(\mat{Q}, t)} > 0$ on $\Theta_0$ (irreducibility plus $t > 0$ give strictly positive transition entries), so $\log p_{(\mat{Q}, t)}$ is $C^2$ with derivatives bounded on $\Theta_0$, an integrable envelope; $(iii)$~$I_{\mathcal{F}'} \succ 0$ by (A2); $(iv)$~identifiability holds by (A2). Continuity and identifiability give a well-separated maximum of the population log-likelihood, so Wald's theorem~\citep[Theorem~5.7]{vandervaart1998asymptotic} yields consistency $(\hat{\mat{Q}}_L, \hat t_L) \xrightarrow{\mathbb{P}} (\mat{Q}^\star, t)$; conditions (i)--(iii) then give, via~\citet[Theorem~5.39]{vandervaart1998asymptotic}, $\sqrt{L}\bigl((\hat{\mat{Q}}_L, \hat t_L) - (\mat{Q}^\star, t)\bigr) \Rightarrow \mathcal{N}(0, I_{\mathcal{F}'}^{-1})$, and the delta method~\citep[Theorem~3.1]{vandervaart1998asymptotic} gives $\sqrt{L}(\hat{d}_{\mathcal{F}'}^{(L)} - d^\star) \Rightarrow \mathcal{N}(0, \sigma_{\mathcal{F}'}^2)$. Consistency confines $\hat t_L$ to $\Theta_0$ with probability $\to 1$ and the labels are bounded (A5), so $\{L(\hat t_L - t)^2\}$ is uniformly integrable, upgrading the CLT to the second-moment convergence $\mathbb{E}[(\hat{d}_{\mathcal{F}'}^{(L)} - d^\star)^2] = \sigma_{\mathcal{F}'}^2 / L + o(L^{-1})$.
\\[2pt]
\emph{(b) ERM converges to the Bayes regressor.} Fix $L$. The sieve is uniformly bounded with $V_n = o(n/\log n)$ and the labels are bounded (A4, A5), so~\citet[Ch.~10]{gyorfi2002distribution} (consistency of least-squares sieve estimates) gives $\hat f_n \to f^\star_{\mathcal{D}', L}$ in $L^2(\mathcal{D}')$ as $n \to \infty$; identify the population-optimal neural predictor with the Bayes regressor $f^\star_{\mathcal{D}', L}$.
\\[2pt]
\emph{Bias-variance under the target law.} Under $(\mat{Q}^\star, t)$ the label $d = t = d^\star$ is constant, so $\mathbb{E}[d \mid s, s'] = d^\star$ and $\operatorname{Var}(d \mid s, s') = 0$, and the bias--variance decomposition
\[
  \mathbb{E}_{(\mat{Q}^\star, t)}\bigl[(f - d)^2\bigr] = \mathbb{E}_{(\mat{Q}^\star, t)}\bigl[(f - d^\star)^2\bigr] + \mathbb{E}_{(\mat{Q}^\star, t)}\bigl[\operatorname{Var}(d \mid s, s')\bigr]
\]
collapses to $\mathbb{E}_{(\mat{Q}^\star, t)}[(f - d^\star)^2]$. With $f = f^\star_{\mathcal{D}', L}$ this is $\delta_L^2$.
\\[2pt]
\emph{Common probability space.} By Kolmogorov extension (sites i.i.d.), realize all length-$L$ laws as marginals of the single product law $\mathbb{P}^{(\infty)}_{\mat{Q}^\star, t}$ on $(\Sigma \times \Sigma)^{\mathbb{N}}$; since $f^\star_{\mathcal{D}', L}$ depends only on the first $L$ site-pairs, each $g_L := (f^\star_{\mathcal{D}', L} - d^\star)^2$ is a non-negative measurable function on this fixed space, so $\liminf_L g_L$ is well-defined. We take $n \to \infty$ first (yielding $f^\star_{\mathcal{D}', L}$ at each $L$), then $L \to \infty$.
\\[2pt]
\emph{Strict positivity of $\delta^2$.} Applying Fatou's lemma under the target law $\mathbb{P}^{(\infty)}_{\mat{Q}^\star, t}$ (valid for any measure, $g_L \ge 0$),
\[
  \delta^2 = \liminf_L \delta_L^2 = \liminf_L \mathbb{E}_{\mat{Q}^\star, t}[g_L] \;\ge\; \mathbb{E}_{\mat{Q}^\star, t}\bigl[\liminf_L g_L\bigr] \;>\; 0 ,
\]
the final inequality by (A6). Hence there is $L_1$ with $\delta_L^2 > \tfrac{1}{2}\delta^2$ for all $L \ge L_1$. No transfer of any $\mathcal{D}'$-a.s.\ limit to $\mathbb{P}_{\mat{Q}^\star, t}$ is needed: Fatou is applied directly under the target law.
\\[2pt]
\emph{(c) Strict dominance.} The MLE risk $\sigma_{\mathcal{F}'}^2 / L + o(L^{-1}) \to 0$, while $\delta_L^2 > \tfrac{1}{2}\delta^2 > 0$ for $L \ge L_1$. Hence there is $L_2 \ge L_1$ such that for all $L \ge L_2$, $\mathbb{E}[(\hat{d}_{\mathcal{F}'}^{(L)} - d^\star)^2] \le \sigma_{\mathcal{F}'}^2 / L + o(L^{-1}) < \tfrac{1}{2}\delta^2 < \delta_L^2 = \mathbb{E}[(f^\star_{\mathcal{D}', L} - d^\star)^2]$.
\end{proof}}

\proofappendixsubsection{Proof of Corollary~\ref{cor:bias_decomp}}{app:proof:bias_decomp}

{\begin{proof}
The final swap pins the time prior to the test value, so under $\mathcal{D}'_4$ the label is $d' = t' = t = d^\star$ a.s.\ and $b_{4,L} \equiv 0$. The full training bias telescopes, $b_{0,L} = \sum_{k=1}^{4} (b_{k-1,L} - b_{k,L})$, and Cauchy--Schwarz gives $b_{0,L}^2 \le 4 \sum_{k=1}^{4} (b_{k-1,L} - b_{k,L})^2$. Taking $\mathbb{E}_{(\mat{Q}^\star, t)}$ yields $\delta_L^2 \le 4 \sum_X \delta_{X, L}^2$ at each $L$. By monotonicity of $\liminf$ and $\liminf \le \limsup$, $\delta^2 = \liminf_L \delta_L^2 \le \limsup_L 4 \sum_X \delta_{X, L}^2 \le 4 \sum_X \limsup_L \delta_{X, L}^2 = 4 \sum_X \delta_X^2$, the last step by finite sub-additivity of $\limsup$.
\end{proof}}

\section{Phyloformer scale anomaly on OrthoMaM}
\label{app:phyloformer_scale}

Phyloformer's predicted scale on OrthoMaM ($7.85\times$ the IQ-TREE reference) is markedly larger than the other methods (which range $0.77$--$1.39\times$) and deserves explicit comment. Phyloformer's output head is a per-site Softplus followed by a mean over sites; Softplus is bounded below by $0$ but approximately linear in its input above $\sim 5$, so the head behaves as a positive but otherwise unconstrained regressor whose output scale is determined by the distance distribution seen during training. The model is trained on the same GTR training corpus as our pair encoders (training mean $\bar{d} \approx 0.31$); 1KITE's mean distance ($\bar{d} \approx 1.42$) is comparable to or larger than this, while OrthoMaM's ($\bar{d} \approx 0.18$) is substantially below it. The observed scale-ratios ($1.55\times$ on 1KITE, $7.85\times$ on OrthoMaM) are not predicted exactly by the simple training-mean / test-mean heuristic, indicating that Phyloformer's learned mapping additionally amplifies the over-prediction on the low-divergence regime---consistent with a learned dispersion that does not contract toward small-distance regimes. The Pearson and Spearman columns---which are scale-invariant---show that Phyloformer is well-correlated with the reference ($r = 0.87$, $\rho = 0.86$) but badly calibrated; isotonic recalibration (\cref{app:calibration}) closes most of this gap. The $7.85\times$ figure is therefore a real datapoint from a faithfully reproduced pipeline whose calibration anomaly is itself diagnostic of the training-distribution mismatch this paper studies.

\section{On the choice of reference}
\label{app:reference_choice}

JC is a restriction of the GTR family that IQ-TREE fits to obtain the reference distances, which raises the natural question of whether JC's agreement with the IQ-TREE GTR$+\Gamma_4$ reference is partly an artefact of using a GTR-based estimate as the proxy. We do not attempt to settle this with theory alone. The most directly relevant empirical evidence is in \cref{app:model_adequacy}: a parametric-bootstrap model-adequacy check and a codon-aware GY$+$F3X4$+$G$_4$ re-reference. On OrthoMaM, the gap to JC narrows under both alternative references but does not flip (Spearman $\rho$ drops $\approx 0.044$ for JC versus $\approx 0.036$ for the best neural variant under the codon-aware reference); on 1KITE, the parametric-bootstrap re-references reproduce JC's win. A direct empirical cross-check using a non-GTR reference (e.g., IQ-TREE HKY$+\Gamma_4$ or a Bayesian estimate) is the most informative remaining test and is queued as follow-up work. \Cref{thm:ml_dominates} clarifies the regime in which an alternative reference \emph{would} preserve JC's rank-correlation advantage---namely, when both the original and alternative references' families contain the true rate matrix---but the theorem does not adjudicate whether real DNA actually lies in such a family.

\section{Do frozen genomic foundation-model encoders carry distance signal beyond $p$?}
\label{app:fm_ablation}

A natural question---sharpened by the rapid progress of genomic foundation models (FMs)---is whether
replacing our from-scratch encoder with one pretrained on real genomes closes the sim-to-real gap.
Our decomposition (\cref{thm:conditional-shift}) locates part of the gap in the information ceiling of
the input representation (Term~1), so we test the sharpest version of this question directly: does a
\emph{frozen} FM's per-site embedding carry any signal about the reference distance \emph{beyond the
mismatch fraction $p$}---the single statistic the Jukes--Cantor estimator already uses optimally?

\medskip \noindent \textbf{Probe.} For each real sequence pair we form a per-column ``soft-Hamming'' feature: the
$\ell_2$ distance between the two sequences' frozen per-site embeddings, aligned by MSA column and
summarized (mean, spread, quantiles). We fit a ridge regression for the IQ-TREE GTR$+\Gamma_4$
reference distance from $(i)$~a flexible function of $p$ together with base-composition features (the
trivial baseline), and $(ii)$~that baseline augmented with the FM feature; the quantity of interest is
the out-of-fold increment $\Delta R^2$ with a gene-clustered bootstrap $95\%$ CI. Conditioning on
composition is essential: a \emph{random, untrained} embedding already reaches Spearman
$\rho\approx0.69$ with distance through base composition alone, which $p$ and JC already exploit;
only signal \emph{beyond} $p$ and composition can help. A mapping-sanity check confirms each encoder's
soft-Hamming feature tracks $p$ (correlation $0.37$--$0.91$ across encoders), so a null $\Delta R^2$
reflects a genuine absence of beyond-$p$ signal rather than a broken embedding. No encoder is
fine-tuned; all embeddings are frozen.

\medskip \noindent \textbf{Encoders.} We span the design space with four frozen encoders plus a one-hot control:
Nucleotide Transformer~v2 \citep{dallatorre2024nt} (function-pretrained, $k$-mer, multispecies);
HyenaDNA \citep{nguyen2023hyenadna} (single-nucleotide, human); GPN \citep{benegas2023gpn}
(conservation masked-language-model, single-nucleotide); and PhyloGPN \citep{albors2025phylogpn}, a
phylogeny-\emph{supervised} CNN trained to predict substitution-rate parameters from vertebrate
whole-genome alignments. PhyloGPN is the strongest candidate by design: it targets exactly the
per-site rate information that $p$ discards, and its vertebrate pretraining is realm-matched to the
mammalian OrthoMaM corpus. We do not include the largest multi-species models (Nucleotide
Transformer~v3, Evo~2): because our decomposition places the ceiling in the pairwise \emph{channel}
(Term~1) rather than the encoder, encoder scale and pretraining corpus cannot move the bar, and an
ablation need not exhaust the model zoo to make the point.

\medskip \noindent \textbf{Result.} \Cref{tab:fm_ablation} reports $\Delta R^2$ for every encoder on both corpora.
On the high-divergence 1KITE corpus---where $p$ leaves the most headroom ($R^2=0.66$ from
$p+$composition, versus $0.94$ on OrthoMaM)---every frozen encoder adds nothing beyond $p$: each
$\Delta R^2$ CI includes zero or is negative. The only non-null anywhere is a negligible $+0.6\%$
from the human HyenaDNA on the mammalian OrthoMaM, a realm-matching effect that does not transfer to
the arthropod corpus. The phylogeny-supervised, realm-matched PhyloGPN---the model most likely to
carry rate signal---also adds nothing beyond $p$, even on realm-matched OrthoMaM
($\Delta R^2 = +0.002\ [-0.001, +0.005]$; 1KITE $\Delta R^2 = -0.003\ [-0.007, +0.002]$).

\medskip \noindent \textbf{Robustness to the readout.} The null is not an artifact of collapsing the
embedding to a scalar distance. We repeated the probe with a \emph{per-dimension} readout that lets the
ridge weight individual embedding coordinates, reduced to its top-$K$ submanifold ($K\in\{10,50,100\}$,
PCA fit on training genes only). On a synthetic control this readout recovers a planted
$40$-dimensional beyond-$p$ signal at $\Delta R^2=+0.82$ where the scalar norm gives $\approx0$, so it
can expose a low-dimensional submanifold if one is present. It does not: across all $K$, no frozen
encoder clears the $1\%$ bar, and PhyloGPN adds $\Delta R^2\le0.6\%$ on OrthoMaM and $\approx0$ on
1KITE, including at the $K{=}10$ regime of \citet{pearce2025evo2tree}.

\medskip \noindent \textbf{Interpretation.} 
This is consistent with the paper's finding that the information exposed by the pairwise channel is a limiting factor.
It complements \citet{phyla2025}, who show that \emph{protein} language models fail to recover phylogeny
without explicit phylogenetic supervision, with a DNA counterpart, and strengthens it: even a
phylogeny-\emph{supervised} genomic model adds no distance signal beyond $p$ when used as a frozen
per-sequence encoder. The result sits under a structural ceiling: a frozen encoder is a deterministic
function of the pairwise input, so by the data-processing inequality it cannot exceed the information
that input carries about the distance---the Term-1 ceiling of \cref{thm:conditional-shift}. Empirically
these encoders do not even reach that ceiling: none adds signal beyond the mismatch fraction $p$. This ablation concerns \emph{frozen} embeddings under a linear
readout; whether a fine-tuned or LoRA-adapted encoder helps---by changing the learned conditional map
rather than the representation---remains open. Consistent with this, \citet{pearce2025evo2tree} recover
a low-dimensional, \emph{geodesic} subspace of Evo~2 embeddings whose curved-manifold distances track
evolutionary distance; such a nonlinear, learned readout is exactly the door a frozen, linear encoder
leaves shut, and is a target of the follow-up work.

\begin{table}[t]
\centering
\small
\setlength{\tabcolsep}{5pt}
\begin{tabular}{llc}
\toprule
\textbf{Encoder} & \textbf{Pretraining} & \textbf{$\Delta R^2$ beyond $p+$comp (95\% CI)} \\
\midrule
\multicolumn{3}{l}{\emph{OrthoMaM (mammal, low divergence; $R^2(p{+}\mathrm{comp})=0.94$)}} \\
one-hot   & control (negative)              & $-0.000\ [-0.001,\, +0.001]$ \\
NT-v2     & function, $k$-mer, multispecies & $+0.004\ [-0.000,\, +0.008]$ \\
HyenaDNA  & single-nt, human                & $+0.006\ [+0.002,\, +0.011]$ \\
GPN       & conservation MLM, single-nt     & $-0.000\ [-0.005,\, +0.004]$ \\
PhyloGPN  & phylogeny-supervised, vertebrate & $+0.002\ [-0.001,\, +0.005]$ \\
\midrule
\multicolumn{3}{l}{\emph{1KITE (arthropod, high divergence; $R^2(p{+}\mathrm{comp})=0.66$)}} \\
one-hot   & control (negative)              & $-0.001\ [-0.002,\, +0.001]$ \\
NT-v2     & function, $k$-mer, multispecies & $-0.006\ [-0.012,\, -0.002]$ \\
HyenaDNA  & single-nt, human                & $+0.002\ [-0.005,\, +0.008]$ \\
GPN       & conservation MLM, single-nt     & $-0.002\ [-0.014,\, +0.011]$ \\
PhyloGPN  & phylogeny-supervised, vertebrate & $-0.003\ [-0.007,\, +0.002]$ \\
\bottomrule
\end{tabular}
\caption{Beyond-$p$ probe: out-of-fold $\Delta R^2$ from adding a frozen encoder's soft-Hamming
feature to a $p+$composition baseline, over ${\sim}42$k (OrthoMaM) and ${\sim}45$k (1KITE) real pairs,
with gene-clustered bootstrap $95\%$ CIs. An encoder carries usable beyond-$p$ signal only if its CI
is significantly positive (lower bound $>0$) and materially large ($\geq 1\%$); by that criterion
every frozen encoder is negative except a marginal HyenaDNA result on realm-matched OrthoMaM. PhyloGPN
is realm-matched to OrthoMaM (vertebrate) but not to arthropod 1KITE.}
\label{tab:fm_ablation}
\end{table}

\section{Future evaluation directions}
\label{app:future_directions}

\subsection{Extended neural-phylogenetics context}
\label{app:related_work}

Beyond pairwise distances, neural methods have addressed quartet topology classification \citep{zou2020phydl}, generative tree sampling \citep{zhou2024phylogfn,smith2023phylogan}, geometric tree optimization \citep{mimori2023geophy}, autoregressive tree construction \citep{xie2023artree}, branch-length estimation on fixed topologies \citep{suvorov2024branchlength}, and model selection \citep{burgstaller2023modelrevelator}. These neighboring tasks provide context but do not directly evaluate simulation-trained evolutionary-distance estimators against classical zero-training baselines on biological data. In the protein domain, \citet{phyla2025} found that standard protein language models require explicit phylogenetic supervision to recover phylogenetic signal; the foundation-model ablation in Appendix~\ref{app:fm_ablation} provides the complementary DNA evidence.

\textbf{Non-JC classical baselines on real data.} A direct head-to-head between neural methods and the log-det~\citep{steel1994recovering,lockhart1994recovering} and paralinear~\citep{lake1994reconstructing} distances on OrthoMaM and 1KITE---which are consistent on the strictly larger non-stationary non-reversible class---is the most informative remaining test.

\textbf{Non-GTR reference cross-check.} Re-evaluating against an HKY$+\Gamma_4$ or Bayesian reference would settle whether the JC win is partly a GTR-family artefact; Appendix~\ref{app:reference_choice} gives the current reference-choice evidence and qualification.

\textbf{Sub-MSA neural reasoning.} Quartet-level ($k = 4$) and small-clade ($k = 4$--$6$) neural estimators provide topology-aware context. Exhaustive processing has $O(N^k)$ scaling, so use on thousands of taxa would require sampled rather than exhaustive sub-alignments. The key open question is whether these estimators suffer the same sim-to-real gap as pairwise neural methods.

\textbf{Protein setting.} JC's protein analog (Poisson correction) is far weaker than DNA JC because amino-acid substitution rates vary by two orders of magnitude and fixed substitution matrices (LG, WAG) are averaged across protein families. The opportunity for neural methods may therefore be substantially larger with a 20-state alphabet. Appendix~\ref{app:fm_ablation} reports why substituting a frozen genomic foundation-model encoder alone does not resolve the DNA setting.

\section{The reversal landscape}
\label{app:reversal}

\begin{figure}[h]
\centering
\includegraphics[width=\textwidth]{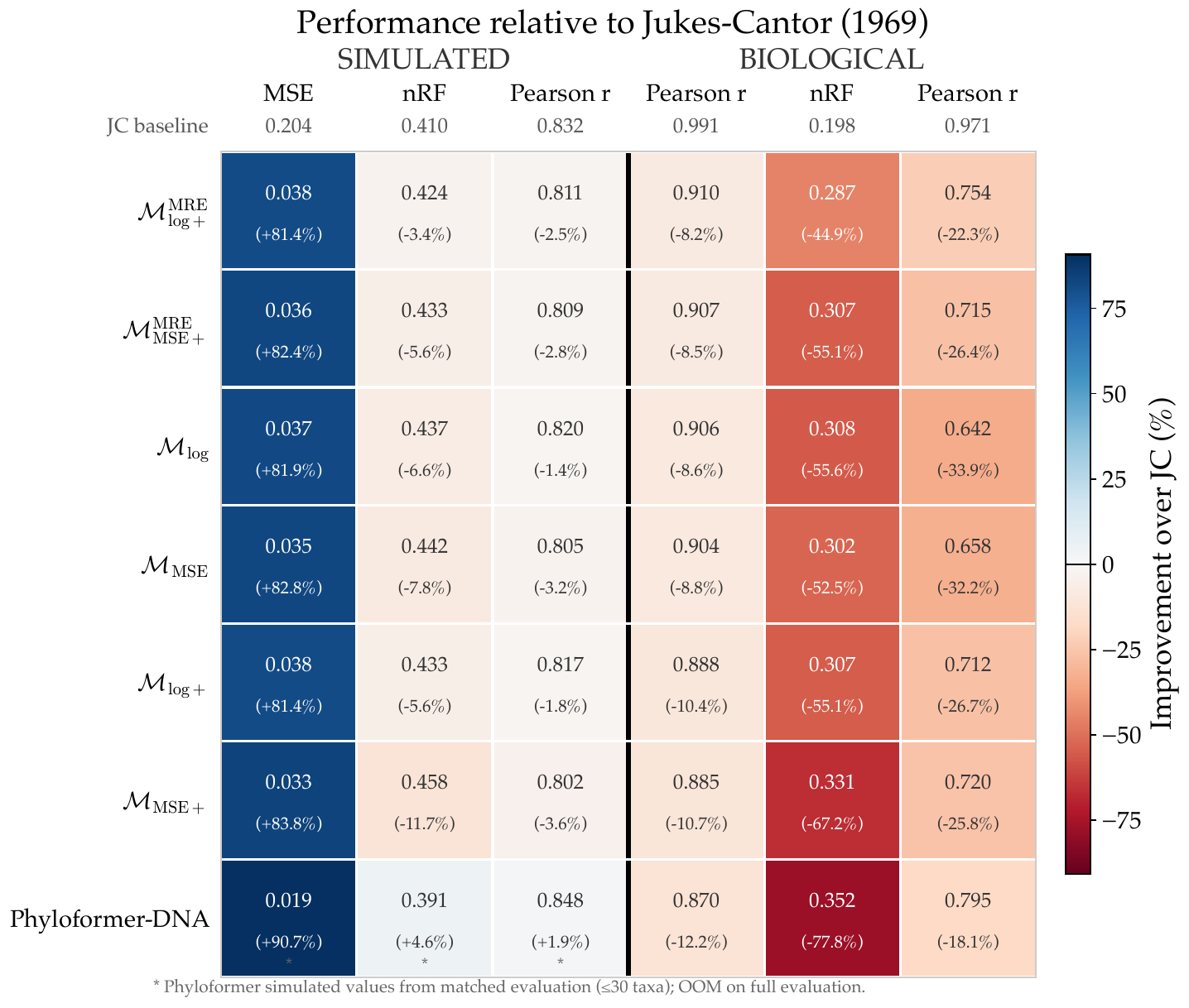}
\caption{The reversal landscape: percentage improvement over Jukes--Cantor (1969) across six evaluation metrics spanning simulated (left) and biological (right) regimes. Blue = beats JC, red = loses to JC. Seven neural methods (rows) span the six pair-encoder variants of \cref{tab:variants} plus Phyloformer-DNA. The JC baseline row shows absolute reference values. Phyloformer simulated values (*) are from matched evaluation ($\le 30$ taxa); OOM on full evaluation.}
\label{fig:reversal_heatmap}
\end{figure}

\Cref{fig:reversal_heatmap} presents the central empirical finding in a single image: percentage improvement over Jukes--Cantor for six pair-encoder variants and Phyloformer-DNA across simulated and biological evaluation regimes. Each cell shows the raw metric value (bold) and relative change (italic). Blue cells indicate the method beats JC; red cells indicate JC wins.

The lone blue column (simulated MSE, +81--91\% improvement) surrounded by red on all other metrics captures the reversal pattern: neural models trained on GTR+$\Gamma$ simulations dominate in-distribution MSE but lose to the zero-parameter JC formula on every real-data metric (correlation, nRF, tree quality). Notably, JC also wins on simulated nRF and Pearson $r$---neural models only dominate on MSE, the metric they directly optimize.

\FloatBarrier

\section{Isotonic calibration details}
\label{app:calibration}
The isotonic map is fitted on $50$ OrthoMaM calibration sub-alignments and evaluated on $200$ held-out test sub-alignments.
Post-hoc isotonic regression corrects the neural scale bias but leaves the ranking gap intact.

\begin{table}[h]
\centering

\renewcommand{\arraystretch}{1.15}
\small
\begin{tabular}{lcccccc}
\toprule
\textbf{Method} & \textbf{MSE (raw)} & \textbf{MSE (cal.)} & $\Delta$\textbf{MSE} & \textbf{nRF (raw)} & \textbf{nRF (cal.)} & $\Delta$\textbf{nRF} \\
\midrule
$\mathcal{M}_{\mathrm{MSE}}$  & 0.035 & 0.034 & $-$0.001 & 0.442 & 0.452 & $+$0.010 \\
$\mathcal{M}_{\mathrm{log}}$  & 0.037 & 0.037 & $-$0.000 & 0.437 & \textbf{0.429} & $-$0.007 \\
$\mathcal{M}_{\mathrm{MSE}+}$ & 0.033 & \textbf{0.032} & $-$0.001 & 0.458 & 0.460 & $+$0.002 \\
$\mathcal{M}_{\mathrm{log}+}$ & 0.038 & 0.037 & $-$0.001 & 0.433 & 0.437 & $+$0.004 \\
\bottomrule
\end{tabular}
\caption{Isotonic calibration on the simulated test set. Calibration provides marginal MSE improvements but mixed nRF effects.}
\label{tab:calibration_sim}
\end{table}

\begin{table}[h]
\centering

\renewcommand{\arraystretch}{1.15}
\small
\begin{tabular}{lcccccc}
\toprule
\textbf{Method} & \textbf{MSE (raw)} & \textbf{MSE (cal.)} & $r$ \textbf{(raw)} & $r$ \textbf{(cal.)} & \textbf{nRF (raw)} & \textbf{nRF (cal.)} \\
\midrule
JC & 0.0036 & \textbf{0.0009} & \textbf{0.966} & \textbf{0.965} & \textbf{0.197} & 0.207 \\
$\mathcal{M}_{\mathrm{log}}$       & 0.0124 & 0.0028 & 0.854 & 0.881 & 0.310 & 0.313 \\
$\mathcal{M}_{\mathrm{log}+}^{\mathrm{MRE}}$ & 0.0113 & 0.0028 & 0.836 & 0.882 & 0.291 & 0.303 \\
$\mathcal{M}_{\mathrm{MSE}+}$      & 0.0112 & 0.0031 & 0.851 & 0.870 & 0.332 & 0.354 \\
\bottomrule
\end{tabular}
\caption{Isotonic calibration on OrthoMaM ($200$ test sub-alignments). Scale is corrected; correlation and nRF gaps persist.}
\label{tab:calibration}
\end{table}

Calibration reduces neural MSE by $3.6$--$4.4\times$ (scale correction works: $1.3\times \to 1.03$--$1.05\times$). However, nRF worsens slightly for all methods after calibration, indicating that the isotonic transform adds noise that hurts rank ordering. The $r$ gap persists: calibrated neural $r \approx 0.88$ versus JC $r = 0.97$.

\section{Fine-tuning on IQ-TREE pseudo-labels}
\label{app:finetuning}

We fine-tuned $\mathcal{M}_{\mathrm{log}+}^{\mathrm{MRE}}$ on $250$ OrthoMaM sub-alignments using IQ-TREE GTR$+\Gamma_4$ distances as pseudo-labels ($5$-fold gene-level cross-validation, fold-$0$ results shown). Mixed batching ($50\%$ OrthoMaM, $50\%$ from the simulated training corpus) prevents catastrophic forgetting.

\begin{table}[h]
\centering

\renewcommand{\arraystretch}{1.15}
\small
\begin{tabular}{lcccc}
\toprule
\textbf{Variant} & \textbf{Trainable params} & \textbf{OrthoMaM $r$} & \textbf{OrthoMaM MSE} & \textbf{Sim $r$} \\
\midrule
Pretrained (no FT) & --- & 0.910 & --- & $\sim 0.99$ \\
Head-only FT & $66$k & 0.936 & $0.00367$ & 0.942 \\
Full FT + EWC ($\lambda{=}10^{-3}$) & $664$k & 0.943 & $0.00327$ & 0.945 \\
Full FT (no EWC) & $664$k & \textbf{0.945} & $\mathbf{0.00317}$ & 0.944 \\
\midrule
JC & 0 & 0.991 & --- & --- \\
\bottomrule
\end{tabular}
\caption{Fine-tuning on OrthoMaM with IQ-TREE pseudo-labels (fold $0$). The pretrained source model is $\mathcal{M}_{\mathrm{log}+}^{\mathrm{MRE}}$. ``Sim $r$'' is Pearson $r$ on the simulated held-out test set, included to verify the fine-tune does not destroy in-distribution performance. JC remains $0.046$ ahead in OrthoMaM Pearson $r$.}
\label{tab:finetuning}
\end{table}

Full fine-tuning narrows the gap from $0.081$ to $0.046$ in Pearson $r$. EWC regularization is unnecessary: mixed batching alone prevents forgetting (simulated-test $r \approx 0.944$ with or without EWC). The remaining gap of $0.046$ is structural---wrong rankings, not wrong scale.

\section{Residual-over-JC architecture}
\label{app:residual_jc}

To test whether a neural estimator can improve on JC without relearning its baseline mapping, we replace direct distance regression by
\[
\hat d_\theta(s,s')=d_{\mathrm{JC}}(s,s')+f_\theta(s,s'),
\]
where $f_\theta$ is a learned pair-dependent correction. The JC term is computed from the same aligned pair supplied to the pair encoder, and $f_\theta\equiv0$ therefore recovers JC exactly. The correction is learned from the simulated GTR$+\Gamma$ training corpus and evaluated against the IQ-TREE GTR$+\Gamma_4$ biological reference under the same Pearson-correlation protocol as the direct-regression variants.

On OrthoMaM, the residual model attains Pearson $r=0.894$, below JC ($0.991$) and the strongest direct pair encoder ($0.910$). Thus giving the model a training-free JC anchor does not make the learned correction revert to zero on biological data; the correction changes the IQ-TREE-relative ordering in a harmful direction.

\section{Dataset and Simulation Details}
\label{app:dataset_simulation_details}

\subsection{GTR$+\Gamma$ training-corpus generation}
\label{app:training_corpus_generation}

Training data consist of $448$ random phylogenetic trees with $5$ multiple sequence alignments simulated per tree under the GTR$+\Gamma$ substitution model. Trees are drawn from a Yule process with $N \in [10, 280]$ taxa and branch lengths $b \sim \mathrm{Uniform}(0.01, 0.5)$. For each tree we sample five GTR rate matrices $\mat{Q}$ (off-diagonal exchangeabilities $\sim \mathrm{LogNormal}(0, 0.5)$, stationary distribution $\vv{\pi} \sim \mathrm{Dirichlet}(1,1,1,1)$, normalized to unit substitution rate) and impose discrete-Gamma rate heterogeneity with shape parameter $\alpha \sim \mathrm{Uniform}(0.5, 5.0)$. Alignment lengths range from $200$ to $2{,}000$ nucleotides.

The $448$ trees are partitioned into $300$ training, $73$ validation, and $75$ test trees (seed $42$). Four test trees with malformed alignments are excluded from the evaluation, leaving $71$. After filtering MSAs with empty FASTA files or inconsistent alignment lengths, the training partition contributes $2{,}144$ MSAs and $5{,}697{,}363$ leaf-pair distance examples. Per-pair reference distances are tree-path branch-length sums (not pre-computed JC or IQ-TREE estimates). The resulting distance distribution has mean $0.31$, median $0.18$, $95$th percentile $1.30$, and $99$th percentile $1.69$ (\cref{tab:corpus_stats}); only $3.6\%$ of pairs have $d>1.4$.

\subsection{Distance distribution of the simulated training corpus}
\begin{table}[t]
\centering
\small
\renewcommand{\arraystretch}{1.15}
\begin{tabular}{lc}
\toprule
\textbf{Statistic} & \textbf{Value} \\
\midrule
N (trees) train / val / test & $300 / 73 / 75$ \\
N MSAs (train, filtered) & $2{,}144$ \\
N pair examples (train, filtered) & $5{,}697{,}363$ \\
Mean pair distance & $0.307$ \\
Median pair distance & $0.181$ \\
$95$th percentile & $1.298$ \\
$99$th percentile & $1.685$ \\
Fraction $d > 0.5$ & $16.9\%$ \\
Fraction $d > 1.0$ & $8.3\%$ \\
Fraction $d > 1.4$ & $3.6\%$ \\
Max $d$ & $\approx 2.0$ \\
\bottomrule
\end{tabular}
\caption{Distance distribution of the simulated training corpus (5.7M leaf pairs from 300 trees). The training distribution covers the low-divergence regime of OrthoMaM (mean $d \approx 0.18$) at its median but only sparsely covers the high-divergence regime of 1KITE (mean $d \approx 1.42$).}
\label{tab:corpus_stats}
\end{table}

\subsection{Codon-model out-of-distribution corpus}
\label{app:codon_corpus}

The dataset used for the out-of-distribution check (\cref{sec:codon}) is generated by re-simulating the test trees under a different substitution process, holding the trees and alignment widths fixed. For each of the $71$ test trees we reuse the topology from the GTR evaluation and rescale every branch length by a factor of $3$: codon-model branch lengths are measured in substitutions per \emph{codon} site and are therefore approximately $3\times$ the nucleotide-model length at equal divergence. Sequences are simulated along the rescaled tree with IQ-TREE~2's AliSim \citep{ly2022alisim} using \texttt{-{}-seqtype CODON} under the Goldman--Yang model \citep{goldman1994codon}, GY($\omega,\kappa$)$+$F3X4$+$G4, where F3X4 supplies codon frequencies constructed from position-specific nucleotide frequencies and G4 imposes four-category discrete-Gamma rate heterogeneity across sites.

For each tree we draw $\omega \sim \mathrm{Uniform}(0.05, 0.5)$ (the $\mathrm{d}N/\mathrm{d}S$ ratio) and $\kappa \sim \mathrm{Uniform}(2.0, 5.0)$ (the transition/transversion ratio), holding both fixed across that tree's replicates; the process is therefore site-homogeneous and lies in the purifying-selection regime ($\omega < 1$). Alignment length is inherited from the corresponding GTR replicate and rounded down to a multiple of three (approximately $650$--$1{,}000$ nucleotides). Five replicates per tree yield $355$ MSAs, written as nucleotide DNA so that every method receives the same alphabet and alignment width it would receive on GTR data.

\subsection{Full simulation results}
\label{app:full_simulation_results}

\subsubsection{All-taxa GTR evaluation and distance-stratified bias}

\begin{table}[!htbp]
\centering
\renewcommand{\arraystretch}{1.1}
\footnotesize
\setlength{\tabcolsep}{2.2pt}
\begin{tabular}{lccccccc}
\toprule
\textbf{Method} & \textbf{MSE} & \textbf{nRF} & $r$ &
\shortstack{$[0,0.2)$\\bias} & \shortstack{$[0.2,0.5)$\\bias} & \shortstack{$[0.5,1.0)$\\bias} & \shortstack{$[1.0,2.0)$\\bias} \\
\midrule
JC & 0.208 & \textbf{0.420} & \textbf{0.846} & $-$0.024 & $-$0.187 & $-$0.457 & $-$0.910 \\
\shortstack[l]{IQ-TREE\\GTR$+\Gamma$} & 0.089 & 0.531 & 0.689 & $-$0.036 & $-$0.164 & $-$0.271 & $-$0.737 \\
\midrule
$\mathcal{M}_{\mathrm{MSE}}$ & \underline{0.037} & 0.450 & 0.809 & $+$0.034 & $+$0.045 & $+$0.027 & $-$0.130 \\
$\mathcal{M}_{\mathrm{log}}$ & 0.038 & 0.445 & \underline{0.823} & $+$0.022 & $+$0.036 & $+$0.071 & $-$0.084 \\
$\mathcal{M}_{\mathrm{log}+}$ & 0.039 & 0.441 & 0.821 & $+$0.026 & $+$0.049 & $+$0.047 & $-$0.100 \\
$\mathcal{M}_{\mathrm{MSE}+}$ & \textbf{0.034} & 0.465 & 0.806 & $+$0.033 & $+$0.067 & $+$0.025 & $-$0.141 \\
$\mathcal{M}_{\mathrm{MSE}+}^{\mathrm{MRE}}$ & 0.038 & 0.442 & 0.811 & $+$0.029 & $+$0.042 & $+$0.006 & $-$0.169 \\
$\mathcal{M}_{\mathrm{log}+}^{\mathrm{MRE}}$ & 0.039 & \underline{0.433} & 0.816 & $+$0.022 & $+$0.026 & $-$0.009 & $-$0.182 \\
\bottomrule
\end{tabular}
\caption{Simulated GTR test set, all taxa on 71 trees. All methods evaluated on the same pair set. Phyloformer is omitted because its joint-MSA attention is $O(N^2L)$ and cannot fit trees of $>30$ taxa; FIREFLY is omitted because its per-MSA memory scales with (taxa $\times$ alignment length) and exhausts memory on the longest GTR alignments. Per-bin columns report signed bias ($\hat{d}-d$). Best neural value in \textbf{bold}, second underlined.}
\label{tab:full_eval}
\end{table}
\FloatBarrier

The MRE fine-tune ($\approx 9$ additional GPU hours) keeps MSE roughly flat while improving nRF by $0.008$--$0.023$, indicating that relative-error optimization helps tree reconstruction without sacrificing absolute accuracy. The seventh column-feature variant $\mathcal{M}_{\mathrm{log}+,\mathrm{col}}$ produces the worst MSE of all variants ($0.049$), suggesting that per-column conservation statistics on simulated MSAs introduce more noise than signal.

\subsubsection{Matched GTR evaluation with full-MSA baselines}

\begin{table}[!htbp]
\centering
\renewcommand{\arraystretch}{1.1}
\footnotesize
\setlength{\tabcolsep}{2.2pt}
\begin{tabular}{lccccccc}
\toprule
\textbf{Method} & \textbf{MSE} & \textbf{nRF} & $r$ &
\shortstack{$[0,0.2)$\\bias} & \shortstack{$[0.2,0.5)$\\bias} & \shortstack{$[0.5,1.0)$\\bias} & \shortstack{$[1.0,2.0)$\\bias} \\
\midrule
JC & 0.210 & \textbf{0.381} & \underline{0.847} & $-$0.022 & $-$0.193 & $-$0.495 & $-$1.118 \\
\midrule
\textbf{Phyloformer} & \textbf{0.019} & 0.391 & \textbf{0.852} & $+$0.005 & $-$0.008 & $-$0.001 & $-$0.193 \\
FIREFLY & 0.110 & \underline{0.385} & 0.825 & $-$0.011 & $-$0.037 & $+$0.148 & $+$0.302 \\
\midrule
$\mathcal{M}_{\mathrm{MSE}}$ & 0.037 & 0.405 & 0.813 & $+$0.024 & $+$0.021 & $+$0.006 & $-$0.251 \\
$\mathcal{M}_{\mathrm{log}}$ & 0.038 & 0.399 & 0.824 & $+$0.013 & $+$0.010 & $+$0.047 & $-$0.231 \\
$\mathcal{M}_{\mathrm{log}+}$ & 0.039 & 0.399 & 0.824 & $+$0.016 & $+$0.024 & $+$0.017 & $-$0.255 \\
$\mathcal{M}_{\mathrm{MSE}+}$ & \underline{0.034} & 0.421 & 0.808 & $+$0.021 & $+$0.039 & $+$0.011 & $-$0.196 \\
$\mathcal{M}_{\mathrm{MSE}+}^{\mathrm{MRE}}$ & 0.038 & 0.407 & 0.814 & $+$0.016 & $+$0.016 & $-$0.006 & $-$0.264 \\
$\mathcal{M}_{\mathrm{log}+}^{\mathrm{MRE}}$ & 0.039 & 0.393 & 0.821 & $+$0.012 & $+$0.004 & $-$0.017 & $-$0.300 \\
$\mathcal{M}_{\mathrm{log}+,\mathrm{col}}$ & 0.049 & 0.403 & 0.800 & $+$0.033 & $+$0.117 & $+$0.162 & $-$0.245 \\
\bottomrule
\end{tabular}
\caption{Matched evaluation under the $\le30$-taxon protocol (full width for $N\le30$; a $30$-taxon subsample otherwise). JC, Phyloformer, and all $\mathcal{M}$ variants are evaluated on the identical $126{,}120$ pairs; FIREFLY uses $126{,}005$ because its encoder drops a few unencodable sequences. Best across all methods in \textbf{bold}, second underlined.}
\label{tab:matched_eval}
\end{table}
\FloatBarrier

\subsubsection{All-taxa CODON evaluation}

\begin{table}[!htbp]
\centering
\renewcommand{\arraystretch}{1.1}
\footnotesize
\setlength{\tabcolsep}{2.2pt}
\begin{tabular}{lccccccc}
\toprule
\textbf{Method} & \textbf{MSE} & \textbf{nRF} & $r$ &
\shortstack{$[0,0.2)$\\bias} & \shortstack{$[0.2,0.5)$\\bias} & \shortstack{$[0.5,1.0)$\\bias} & \shortstack{$[1.0,2.0)$\\bias} \\
\midrule
JC & \underline{32.37} & \textbf{0.325} & \textbf{0.934} & $-$0.052 & $-$0.237 & $-$0.557 & $-$1.086 \\
\midrule
$\mathcal{M}_{\mathrm{MSE}}$ & 33.84 & 0.387 & 0.826 & $+$0.009 & $-$0.133 & $-$0.414 & $-$0.895 \\
$\mathcal{M}_{\mathrm{log}}$ & 34.71 & 0.411 & 0.769 & $-$0.006 & $-$0.155 & $-$0.457 & $-$0.964 \\
$\mathcal{M}_{\mathrm{log}+}$ & 34.50 & 0.383 & 0.805 & $-$0.001 & $-$0.149 & $-$0.471 & $-$0.949 \\
$\mathcal{M}_{\mathrm{MSE}+}$ & 34.33 & 0.400 & 0.805 & $+$0.007 & $-$0.153 & $-$0.470 & $-$0.968 \\
$\mathcal{M}_{\mathrm{MSE}+}^{\mathrm{MRE}}$ & 34.10 & 0.379 & 0.826 & $-$0.004 & $-$0.147 & $-$0.451 & $-$0.950 \\
$\mathcal{M}_{\mathrm{log}+}^{\mathrm{MRE}}$ & 34.19 & 0.374 & 0.831 & $-$0.012 & $-$0.150 & $-$0.468 & $-$0.939 \\
\midrule
FIREFLY & \textbf{30.20} & \underline{0.339} & \underline{0.932} & $-$0.047 & $-$0.222 & $-$0.503 & $-$0.940 \\
\bottomrule
\end{tabular}
\caption{Codon-model simulation test set ($71$ trees, $355$ MSAs, all taxa). Pairs where JC saturates ($112$ pairs) are excluded from every method. Sequences simulated under a codon substitution model \citep{goldman1994codon} and stored as nucleotide DNA. Reference distances are true patristic distances from the simulation tree, spanning $[0,\approx 6.4]$ (codon branch lengths are $\approx 3\times$ the nucleotide scale), so MSE is on a coarser scale. Per-bin columns report signed bias ($\hat{d} - d$). Best value in \textbf{bold}. Second best underlined.}
\label{tab:codon_eval}
\end{table}
\FloatBarrier

\subsubsection{Matched CODON evaluation with full-MSA baselines}

\begin{table}[!htbp]
\centering
\renewcommand{\arraystretch}{1.1}
\footnotesize
\setlength{\tabcolsep}{2.2pt}
\begin{tabular}{lccccccc}
\toprule
\textbf{Method} & \textbf{MSE} & \textbf{nRF} & $r$ &
\shortstack{$[0,0.2)$\\bias} & \shortstack{$[0.2,0.5)$\\bias} & \shortstack{$[0.5,1.0)$\\bias} & \shortstack{$[1.0,2.0)$\\bias} \\
\midrule
JC & \underline{34.47} & \textbf{0.276} & \textbf{0.933} & $-$0.040 & $-$0.233 & $-$0.554 & $-$1.089 \\
\midrule
\textbf{Phyloformer} & 35.22 & 0.301 & 0.922 & $-$0.041 & $-$0.220 & $-$0.511 & $-$0.988 \\
FIREFLY & \textbf{32.22} & \underline{0.280} & \underline{0.933} & $-$0.039 & $-$0.222 & $-$0.498 & $-$0.941 \\
\midrule
$\mathcal{M}_{\mathrm{MSE}}$ & 36.09 & 0.340 & 0.823 & $+$0.012 & $-$0.130 & $-$0.409 & $-$0.904 \\
$\mathcal{M}_{\mathrm{log}}$ & 36.97 & 0.369 & 0.763 & $-$0.005 & $-$0.153 & $-$0.453 & $-$0.962 \\
$\mathcal{M}_{\mathrm{log}+}$ & 36.77 & 0.339 & 0.801 & $-$0.002 & $-$0.151 & $-$0.464 & $-$0.965 \\
$\mathcal{M}_{\mathrm{MSE}+}$ & 36.61 & 0.357 & 0.799 & $+$0.008 & $-$0.154 & $-$0.462 & $-$0.982 \\
$\mathcal{M}_{\mathrm{MSE}+}^{\mathrm{MRE}}$ & 36.36 & 0.332 & 0.823 & $-$0.002 & $-$0.148 & $-$0.446 & $-$0.957 \\
$\mathcal{M}_{\mathrm{log}+}^{\mathrm{MRE}}$ & 36.45 & 0.332 & 0.827 & $-$0.008 & $-$0.152 & $-$0.463 & $-$0.953 \\
$\mathcal{M}_{\mathrm{log}+,\mathrm{col}}$ & 35.47 & 0.341 & 0.866 & $-$0.020 & $-$0.123 & $-$0.358 & $-$0.840 \\
\bottomrule
\end{tabular}
\caption{Codon-model simulation under the matched $\le30$-taxon protocol. Same codon test set as \cref{tab:codon_eval}, with larger alignments subsampled to $30$ taxa so Phyloformer can be included. Per-bin columns report signed bias ($\hat{d}-d$). Best in \textbf{bold}, second underlined.}
\label{tab:codon_matched}
\end{table}
\FloatBarrier

\subsection{SRH violation data generation}
\label{app:srh_generation}

To assess robustness to violations of standard substitution model assumptions, we generated synthetic data under seven conditions:

\begin{enumerate}
    \item \textbf{srh\_none}: Standard time-reversible model (GTR+$\Gamma$); control condition with no SRH violations.
    \item \textbf{Nonstationarity}: Base frequencies vary across lineages, violating the assumption of stationary nucleotide composition.
    \item \textbf{Nonhomogeneity}: Rate matrix parameters change along branches, violating homogeneity.
    \item \textbf{Nonreversibility}: The substitution process is not time-reversible, breaking detailed balance.
    \item \textbf{Heterotachy}: Site-specific rates change across branches, violating rate constancy across lineages.
    \item \textbf{CpG hypermutation}: Context-dependent substitution rates that standard models cannot capture.
    \item \textbf{Combined}: All violations applied simultaneously; worst-case scenario for model-based methods.
\end{enumerate}

All conditions use discrete Gamma rate heterogeneity ($\alpha = 0.5$, strong rate variation), medium evolutionary distances, 10{,}000 MSAs per condition, and 14 taxa per tree.

\begin{table}[!h]
\centering
\small
\renewcommand{\arraystretch}{1.15}
\begin{tabular}{lp{0.66\linewidth}}
\toprule
\textbf{Condition} & \textbf{Mechanism} \\
\midrule
Baseline & Standard GTR$+\Gamma$; control. \\
Nonstationarity & Stationary distribution $\vv{\pi}$ varies across branches. \\
Nonhomogeneity & Rate-matrix entries change along branches. \\
Nonreversibility & $\mat{Q}$ violates detailed balance ($\pi_a Q_{ab} \neq \pi_b Q_{ba}$). \\
Heterotachy & Site rates change along branches (rate variation in time). \\
CpG hypermutation & Context-dependent C$\to$T transitions at CpG dinucleotides. \\
Combined & All five violations active simultaneously; worst case. \\
\bottomrule
\end{tabular}
\caption{SRH-violating simulation conditions used for stress-testing (\cref{sec:srh}). Each condition contributes $10^4$ alignments of $14$ taxa, with the listed deviation from the standard GTR$+\Gamma$ generator.}
\label{tab:srh_conditions}
\end{table}

\begin{table}[!htbp]
\centering
\renewcommand{\arraystretch}{1.15}
\footnotesize
\setlength{\tabcolsep}{2.5pt}
\begin{tabular}{@{}lccc@{}}
\toprule
\textbf{Condition} & \textbf{JC $r$} & \textbf{Sim-trained $r$} & \textbf{SRH-trained $r$} \\
\midrule
Baseline (no violations) & 0.909 & 0.650 & 0.320 \\
Nonstationarity & 0.905 & 0.673 & 0.341 \\
Nonhomogeneity & 0.925 & 0.687 & 0.286 \\
Nonreversibility & 0.880 & 0.665 & 0.310 \\
Heterotachy & 0.908 & 0.607 & 0.348 \\
CpG hypermutation & 0.902 & 0.137 & 0.572 \\
Combined (all violations) & 0.953 & $-$0.130 & 0.339 \\
\bottomrule
\end{tabular}
\caption{SRH-violation breadth experiment. ``Sim-trained'' is the fixed headline neural variant; ``SRH-trained'' is trained on the union of all seven conditions. JC has the highest Pearson $r$ in every row. The matched-training depth experiment appears in Appendix~\ref{app:srh_depth}.}
\label{tab:srh}
\end{table}
\FloatBarrier

\subsection{Matched-training non-reversibility depth experiment}
\label{app:srh_depth}

\textbf{Generation and evaluation.} To isolate the training-distribution axis, we re-ran the non-reversibility condition with the clamp-fixed simulator at four non-reversibility magnitudes $\gamma\in\{0.05,0.10,0.20,0.23\}$, all within the achievable $\gamma_{\mathrm{eff}}$ envelope. For each $\gamma_{\mathrm{train}}$ we trained a fresh instance of the headline pair encoder of~\cref{sec:methods} from scratch on $500$ trees ($5$ MSAs each, $1{,}024$ sites, $8$--$20$ taxa) generated at that $\gamma$, then evaluated the trained model on each of four held-out test corpora (separate trees and seeds; all $\binom n2$ pairs, $48{,}610$ per cell). The JC baseline depends only on the test corpus and is reported as a single row.

\begin{table}[t]
\centering
\renewcommand{\arraystretch}{1.15}
\small
\begin{tabular}{lcccc}
\toprule
& $\gamma_{\mathrm{te}} = 0.05$ & $\gamma_{\mathrm{te}} = 0.10$ & $\gamma_{\mathrm{te}} = 0.20$ & $\gamma_{\mathrm{te}} = 0.23$ \\
\midrule
Neural ($\gamma_{\mathrm{tr}} = 0.05$) & 0.897 & 0.894 & 0.895 & 0.887 \\
Neural ($\gamma_{\mathrm{tr}} = 0.10$) & \textbf{0.908} & 0.906 & 0.905 & 0.902 \\
Neural ($\gamma_{\mathrm{tr}} = 0.20$) & 0.897 & 0.896 & 0.896 & 0.896 \\
Neural ($\gamma_{\mathrm{tr}} = 0.23$) & 0.902 & 0.902 & 0.904 & 0.899 \\
\midrule
JC (no training) & 0.811 & 0.808 & 0.808 & 0.802 \\
\bottomrule
\end{tabular}
\caption{Q2 $\gamma$-train $\times$ $\gamma$-test matrix on the clamp-fixed non-reversibility corpora. Each interior row trains one pair encoder at the listed $\gamma_{\mathrm{train}}$; each column reports Pearson $r$ over $48{,}610$ held-out pairs at the listed $\gamma_{\mathrm{test}}$. Matched-trained neural models attain $r\approx0.90$ in every cell versus $r\approx0.81$ for JC; neural MSE is approximately $18\times$ smaller (neural $\approx0.10$, JC $\approx1.85$, not shown).}
\label{tab:q2_gamma_matrix}
\end{table}

\Cref{tab:q2_gamma_matrix} shows that per-$\gamma$ matched-trained neural models beat JC in every cell ($r\approx0.90$ versus $\approx0.81$ and approximately $18\times$ smaller MSE). Off-diagonal cells stay close to diagonal cells: all $16$ cells lie in $r\in[0.887,0.908]$, and no off-diagonal cell differs from its row's diagonal by more than $0.010$; a model trained at $\gamma_{\mathrm{train}}=0.05$ retains $r=0.887$ at $\gamma_{\mathrm{test}}=0.23$. Thus the reversal in~\cref{tab:srh} disappears when training and test distributions are matched along this non-reversibility axis.

\textbf{Reconciliation with conditional shift.} The contrast between~\cref{tab:srh} and~\cref{tab:q2_gamma_matrix} is consistent with the conditional-shift mechanism but does not estimate the latent bias components in~\cref{cor:bias_decomp}. The sim-trained model faces a generator-class change, whereas the union-SRH model mixes seven condition priors and performs worse on five of seven rows. Per-$\gamma$ matched training removes the controlled train--test difference along the non-reversibility axis and reverses the ranking: the neural model attains $r\approx0.90$ versus JC's $r\approx0.81$. This finite-data result is the appropriate boundary case for~\cref{cor:matched-conditionals}; it does not establish that all components vanish or that the same match holds on biological data, where the true process is unknown.

\textbf{Scope caveat on the violation magnitude.} The non-reversibility condition uses a base JC matrix plus a scaled antisymmetric perturbation ($Q + \gamma A$) with off-diagonals clipped at $\epsilon = 10^{-10}$ to keep $Q$ a valid CTMC generator. A post-hoc audit showed that the clip silently caps the achievable asymmetry magnitude: for our base $Q$, the effective $\gamma$ saturates at $\approx 0.23$ regardless of the nominal value requested. \Cref{tab:q2_gamma_matrix} therefore covers the \emph{full} achievable envelope under this perturbation scheme. Probing strictly larger non-reversibility regimes would require a non-symmetric base $\mat{Q}$ (e.g., a GTR generator with larger off-diagonals); the open question of whether neural methods can leverage strongly non-reversible signals beyond this envelope is not settled by either~\cref{tab:srh} or~\cref{tab:q2_gamma_matrix}.

\subsection{IQ-TREE reference configuration}
\label{app:iqtree_config}

We invoke IQ-TREE~2 \citep{nguyen2015iqtree} per MSA with the flags \texttt{-m GTR+G4 -fast -T 1 -quiet}, fitting a $4$-rate-class discrete-Gamma GTR model jointly to the alignment. Pairwise distances are extracted from the model's \texttt{.mldist} file (the maximum-likelihood pairwise distance under the fitted GTR matrix). The same IQ-TREE configuration generates the reference distances for OrthoMaM and 1KITE evaluation.

\subsection{Evaluation metrics and statistical inference}
\label{app:evaluation_protocol}

We report Pearson $r$ and Spearman $\rho$ (linear and rank correlation between predicted and reference distances), mean squared error (MSE), mean absolute error (MAE), the scale ratio $\bar{\hat d}/\bar d$, and the normalized Robinson--Foulds distance (nRF; \citealt{robinson1981comparison}) between the NJ tree \citep{saitou1987neighborjoining} reconstructed from predicted distances and the reference tree. For an $N$-taxon unrooted bifurcating tree, nRF is normalized by $2(N-3)$. H2H is the fraction of MSAs for which a method's NJ tree has lower nRF than IQ-TREE NJ. The oracle analysis additionally reports the coefficient of determination $R^2$.

Unless an appendix table explicitly labels a pooled sensitivity analysis, correlation ($r$, $\rho$), nRF, MSE, and MAE are computed within each alignment and then averaged, so every MSA contributes equally regardless of its number of pairs. Scale is pooled across all pairs, $\bar{\hat d}/\bar d=(\sum_i\hat d_i)/(\sum_i d_i)$, because it measures global multiplicative bias rather than a within-tree quantity. Except for explicitly captioned encoder-specific exclusions, every method uses the same valid pair set within each comparison. On biological data, JC and IQ-TREE use the full alignment whereas neural inputs are capped at $L=2000$; Appendix~\ref{app:apples_to_apples} applies the same cap to JC and two evaluated pairwise variants. JC retains higher Pearson $r$ and Spearman $\rho$ in that check; full-MSA baselines and topology are not re-evaluated. Bootstrap $95\%$ confidence intervals use $10^3$ percentile-method iterations with resampling at the gene, not pair, level to account for within-gene dependence. Significance is assessed with paired Wilcoxon signed-rank tests and Holm--Bonferroni correction within each comparison family.

On biological data these metrics quantify agreement with the IQ-TREE GTR$+\Gamma_4$ reference, not accuracy against unobservable truth. If that reference is misspecified because of codon-level constraints, lineage-specific rate variation, indels, or other unmodeled processes, every comparison inherits the misspecification; Appendix~\ref{app:model_adequacy} reports the corresponding adequacy checks.

\subsection{Full biological-corpus results}
\label{app:full_biological_results}

\begin{table}[!htbp]
\centering
\renewcommand{\arraystretch}{1.1}
\footnotesize
\setlength{\tabcolsep}{2.2pt}
\begin{tabular}{lccccc}
\toprule
\textbf{Method} & \shortstack{\textbf{Pearson}\\\textbf{$r$}} & \shortstack{\textbf{Spearman}\\\textbf{$\rho$}} &
\textbf{Scale} & \textbf{nRF} & \textbf{H2H} \\
\midrule
\shortstack[l]{IQ-TREE\\NJ} & 1.000 & 1.000 & 1.00 & \textbf{0.190} & --- \\
JC & \textbf{0.991} & \textbf{0.996} & 0.77 & 0.198 & \textbf{23.2\%} \\
\midrule
$\mathcal{M}_{\mathrm{log}+}^{\mathrm{MRE}}$ & 0.910 & 0.917 & 1.33 & 0.287 & 11.2\% \\
$\mathcal{M}_{\mathrm{MSE}+}^{\mathrm{MRE}}$ & 0.907 & 0.905 & 1.38 & 0.307 & 13.2\% \\
$\mathcal{M}_{\mathrm{log}}$       & 0.906 & 0.910 & 1.39 & 0.308 & 9.2\% \\
$\mathcal{M}_{\mathrm{MSE}}$       & 0.904 & 0.900 & 1.35 & 0.302 & 12.4\% \\
$\mathcal{M}_{\mathrm{log}+}$      & 0.888 & 0.889 & 1.34 & 0.307 & 12.4\% \\
$\mathcal{M}_{\mathrm{MSE}+}$      & 0.885 & 0.876 & 1.32 & 0.331 & 10.0\% \\
\midrule
Phyloformer & 0.870 & 0.857 & 7.85 & 0.352 & 12.8\% \\
FIREFLY & 0.963 & 0.952 & 1.14 & 0.256 & 16.8\% \\
\bottomrule
\end{tabular}
\caption{OrthoMaM evaluation. $250$ mammalian sub-alignments spanning $50$ unique genes (low-divergence regime, mean $d \approx 0.18$). Reference: IQ-TREE GTR$+\Gamma_4$. Pearson $r$, Spearman $\rho$, and nRF are per-MSA averages, whereas the scale ratio is pooled across all pairs (mean predicted distance over mean reference distance). ``H2H'' is the fraction of MSAs in which a method's NJ tree has lower nRF than IQ-TREE NJ. JC and IQ-TREE see the full alignment; neural methods are truncated at $L = 2000$. The uniform-$L=2000$ check of JC and two pairwise variants preserves JC's Pearson/Spearman advantage on both biological datasets but does not re-evaluate full-MSA baselines or topology (\cref{app:apples_to_apples}).}
\label{tab:orthomam}
\end{table}
\FloatBarrier

\begin{table}[!htbp]
\centering
\renewcommand{\arraystretch}{1.1}
\footnotesize
\setlength{\tabcolsep}{2.2pt}
\begin{tabular}{lccccc}
\toprule
\textbf{Method} & \shortstack{\textbf{Pearson}\\\textbf{$r$}} & \shortstack{\textbf{Spearman}\\\textbf{$\rho$}} &
\textbf{Scale} & \textbf{nRF} & \textbf{H2H} \\
\midrule
\shortstack[l]{IQ-TREE\\NJ} & 1.000 & 1.000 & 1.00 & \textbf{0.395} & --- \\
JC & \textbf{0.971} & \textbf{0.981} & 0.38 & \textbf{0.426} & \textbf{27.4\%} \\
\midrule
Phyloformer & 0.795 & 0.785 & 1.55 & 0.500 & 26.2\% \\
FIREFLY & 0.893 & 0.886 & 1.09 & 0.485 & 25.6\% \\
$\mathcal{M}_{\mathrm{log}+}^{\mathrm{MRE}}$ & 0.754 & 0.729 & 0.55 & 0.604 & 7.7\% \\
$\mathcal{M}_{\mathrm{log}+}$      & 0.712 & 0.692 & 0.58 & 0.589 & 8.3\% \\
$\mathcal{M}_{\mathrm{MSE}+}^{\mathrm{MRE}}$ & 0.715 & 0.705 & 0.59 & 0.620 & 8.9\% \\
$\mathcal{M}_{\mathrm{MSE}+}$      & 0.720 & 0.702 & 0.60 & 0.623 & 7.1\% \\
$\mathcal{M}_{\mathrm{MSE}}$       & 0.658 & 0.642 & 0.58 & 0.643 & 4.8\% \\
$\mathcal{M}_{\mathrm{log}}$       & 0.642 & 0.626 & 0.52 & 0.654 & 4.2\% \\
\bottomrule
\end{tabular}
\caption{1KITE evaluation. $168$ arthropod sub-alignments spanning $106$ unique genes (high-divergence regime, mean $d \approx 1.42$). Reference: IQ-TREE GTR$+\Gamma_4$. Same evaluation protocol and truncation caveat as \cref{tab:orthomam}.}
\label{tab:onekite}
\end{table}
\FloatBarrier

Uniform-truncation and statistical-sensitivity checks are reported in Appendices~\ref{app:apples_to_apples} and~\ref{app:bootstrap}, respectively.

\section{Training Details and Model Variants}
\label{app:training_details}

\subsection{Column-wise pair-encoder architecture}
\label{app:architecture}

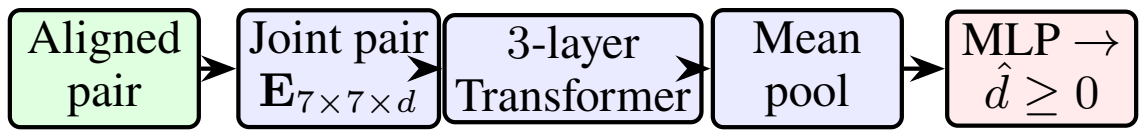
\begin{figure}[t]
\centering
\begin{tikzpicture}[>=Stealth,
    block/.style={draw, thick, fill=blue!8, minimum width=1.25cm, minimum height=0.58cm, rounded corners=2pt, font=\footnotesize, align=center, inner sep=2pt},
    feat/.style={draw, thick, fill=green!12, minimum width=1.25cm, minimum height=0.58cm, rounded corners=2pt, font=\footnotesize, align=center, inner sep=2pt},
    outp/.style={draw, thick, fill=red!8, minimum width=1.25cm, minimum height=0.58cm, rounded corners=2pt, font=\footnotesize, align=center, inner sep=2pt}]
\node[feat]  (input) at (0,0) {Aligned\\pair};
\node[block] (embed) at (1.55,0) {Joint pair\\$\mat E_{7\times7\times d}$};
\node[block] (trans) at (3.10,0) {$3$-layer\\Transformer};
\node[block] (pool)  at (4.65,0) {Mean\\pool};
\node[outp] (output) at (6.20,0) {MLP $\to$\\$\hat d\ge0$};
\draw[->, thick] (input) -- (embed);
\draw[->, thick] (embed) -- (trans);
\draw[->, thick] (trans) -- (pool);
\draw[->, thick] (pool) -- (output);
\end{tikzpicture}
\caption{Column-wise pair encoder $\mathcal M$. Each aligned nucleotide pair is represented by one joint $7\times7\times d$ lookup before contextualization.}
\label{fig:architecture}
\end{figure}

The column-wise pair encoder processes aligned sequence pairs $(s,s')\in{\Sigma'}^L\times{\Sigma'}^L$, where $\Sigma'=\Sigma\cup\{\text{`-'},\text{N}\}$ extends the DNA alphabet with a gap symbol and ambiguity placeholder. Its three stages are joint pair embedding, contextualization, and pair-level pooling and regression (Figure~\ref{fig:architecture}).

\textbf{Joint pair embedding.} For each alignment column $(s_m,s'_m)\in\Sigma'\times\Sigma'$, we look up one learned embedding $\mat E_{(s_m,s'_m)}\in\mathbb R^d$ from a $7\times7\times d$ table covering $\{\text{PAD},\text{UNK},A,C,G,T,\text{`-'}\}$. Thus the representation is indexed by the aligned \emph{pair}, rather than formed from separate per-sequence token embeddings. Adding sinusoidal positional encoding $\mat P_m$ gives
\begin{equation}\label{eq:embedding}
\mat X^{(0)}=\bigl[\mat E_{(s_1,s'_1)}+\mat P_1,\ldots,\mat E_{(s_L,s'_L)}+\mat P_L\bigr]\in\mathbb R^{L\times d}.
\end{equation}

\textbf{Contextualization.} A pre-norm Transformer encoder with $K=3$ layers, $4$ attention heads, feed-forward dimension $4d$, and dropout $0.1$ maps the joint column embeddings to $\mat X^{(K)}\in\mathbb R^{L\times d}$.

\textbf{Pooling and regression.} The contextualized representation is mean-pooled over valid non-padding positions,
$\bar{\vv x}=\tfrac{1}{L'}\sum_{m\in\mathcal V}\mat X_m^{(K)}$, where $\mathcal V\subseteq\{1,\ldots,L\}$ indexes the $L'\le L$ columns at which neither sequence contains a padding token. A two-layer MLP $h:\mathbb R^d\to\mathbb R$ with hidden dimensions $[256,128]$ produces
$\hat d_\theta(s,s')=\softplus(h(\bar{\vv x}))$. With $d=128$, the model has $664{,}129$ parameters (encoder $\approx525\text{k}$; regression head $\approx75\text{k}$; embeddings $\approx64\text{k}$).

\textbf{Symmetry.} The same parameters are used for both pair orderings; swapping $s$ and $s'$ changes predictions by $\le10^{-6}$ on $10^4$ random pairs. The auxiliary-feature extension $\mathcal M^{\mathrm{aux}}$ is specified and evaluated in Appendix~\ref{app:M_aux}.

\FloatBarrier

\subsection{Model variants and loss functions}
\label{sec:variants}

The choice of loss function and per-pair sampling strategy affects neural distance estimators along two intuitive axes.

\textbf{Loss functions.} The mean squared error:
\begin{equation}\label{eq:loss_mse}
\mathcal{L}_{\mathrm{MSE}}  =  \tfrac{1}{n} \textstyle\sum_i (\hat{d}_i - d_i)^2
\end{equation}
weighs all pairs equally on the absolute scale, naturally placing more emphasis on larger distances. The log-distance MSE:
\begin{equation}\label{eq:loss_log}
\mathcal{L}_{\mathrm{log}}  =  \tfrac{1}{n} \textstyle\sum_i \bigl(\log(1 + \hat{d}_i) - \log(1 + d_i)\bigr)^2
\end{equation}
is approximately scale-invariant: differentiating under integral, $\partial \mathcal{L}_{\mathrm{log}} / \partial \hat{d}_i \propto 1/(1 + d_i)$, sharpening the gradient signal at small $d$ where MSE would be drowned out by errors at large $d$. The mean relative error:
\begin{equation}\label{eq:loss_mre}
\mathcal{L}_{\mathrm{MRE}}  =  \tfrac{1}{n} \textstyle\sum_i |\hat{d}_i - d_i| / d_i
\end{equation}
is used as a fine-tuning loss to further sharpen small-distance accuracy.

\textbf{Sampling strategies.} Under \emph{uniform} sampling, the within-epoch distribution mirrors the corpus marginal of pair distances, which is heavy-tailed (\cref{tab:corpus_stats}). Under \emph{bin-balanced} sampling, we partition $[0, 2]$ into four bins $[0, 0.2)$, $[0.2, 0.5)$, $[0.5, 1.0)$, $[1.0, 2.0)$ and sample uniformly across bins per epoch, oversampling the high-divergence tail.

\textbf{The seven variants.} We train seven variants combining loss function, sampling strategy, an optional MRE fine-tune, and (for one variant) per-column conservation features (\cref{tab:variants}). The MRE fine-tune starts from the best-validation checkpoint of the corresponding base model and trains for $20$ further epochs at learning rate $10^{-4}$. The \texttt{+col} variant extends the column embedding with a learned per-column conservation score computed from the pair (entropy + gap fraction over the column, projected through a small MLP); this adds $\approx 1\text{k}$ parameters.

\begin{table}[t]
\centering
\small
\renewcommand{\arraystretch}{1.2}
\begin{tabular}{llllc}
\toprule
\textbf{Variant} & \textbf{Loss} & \textbf{Sampling} & \textbf{Initialization} & \textbf{Params} \\
\midrule
$\mathcal{M}_{\mathrm{MSE}}$        & $\mathcal{L}_{\mathrm{MSE}}$ & uniform & random & $664\text{k}$ \\
$\mathcal{M}_{\mathrm{log}}$        & $\mathcal{L}_{\mathrm{log}}$ & uniform & random & $664\text{k}$ \\
$\mathcal{M}_{\mathrm{MSE}+}$       & $\mathcal{L}_{\mathrm{MSE}}$ & bin-balanced & random & $664\text{k}$ \\
$\mathcal{M}_{\mathrm{log}+}$       & $\mathcal{L}_{\mathrm{log}}$ & bin-balanced & random & $664\text{k}$ \\
$\mathcal{M}_{\mathrm{log}+,\mathrm{col}}$ & $\mathcal{L}_{\mathrm{log}}$ & bin-balanced & random; +column features & $665\text{k}$ \\
$\mathcal{M}_{\mathrm{MSE}+}^{\mathrm{MRE}}$ & $\mathcal{L}_{\mathrm{MRE}}$ & bin-balanced & from $\mathcal{M}_{\mathrm{MSE}+}$ & $664\text{k}$ \\
$\mathcal{M}_{\mathrm{log}+}^{\mathrm{MRE}}$ & $\mathcal{L}_{\mathrm{MRE}}$ & bin-balanced & from $\mathcal{M}_{\mathrm{log}+}$ & $664\text{k}$ \\
\bottomrule
\end{tabular}
\caption{Model variants. Base variants train from random initialization with the specified loss and sampling strategy. The two MRE variants additionally fine-tune the corresponding base for $20$ epochs at $\eta = 10^{-4}$.}
\label{tab:variants}
\end{table}

\subsection{Training procedure}
\label{sec:training_procedure}

All variants share the optimizer recipe in \cref{tab:training}. We use AdamW with linear warmup over the first $5$ epochs followed by cosine annealing for the remaining $195$ epochs. Validation loss is monitored on the held-out validation split; the best checkpoint is saved for downstream evaluation. Early stopping triggers if validation loss does not decrease for $30$ consecutive epochs (or $10$ for the MRE fine-tune phase). Each epoch processes $5 \times 10^5$ pairs drawn with the specified sampling strategy.

Training runs on a single NVIDIA RTX 6000 Ada (48 GB). Base variants converge in $13$--$71$ epochs ($24$--$36$ wall hours per variant); MRE fine-tunes add $\approx 9$ hours. We record the random seed, framework version, and git commit hash for every training run for full reproducibility.

\begin{table}[t]
\centering
\small
\renewcommand{\arraystretch}{1.15}
\setlength{\tabcolsep}{3pt}
\begin{tabular}{@{}p{0.52\columnwidth}p{0.40\columnwidth}@{}}
\toprule
\textbf{Hyperparameter} & \textbf{Value} \\
\midrule
Optimizer & AdamW \\
Learning rate $\eta$ & $10^{-3}$ \quad ($\to$ MRE: $10^{-4}$) \\
Weight decay & $10^{-5}$ \\
Batch size & $128$ pairs \\
Gradient clip ($\ell_2$ norm) & $1.0$ \\
Max epochs & $200$ \quad ($\to$ MRE: $20$) \\
Patience (early stop) & $30$ \quad ($\to$ MRE: $10$) \\
LR schedule & linear warmup $5$ epochs, then cosine \\
Pairs per training epoch & $5 \times 10^5$ \\
Pairs per validation epoch & $10^5$ \\
Dropout (attention + FFN) & $0.1$ \\
Random seed (PyTorch + NumPy + Python RNG) & $42$ \\
GPU & NVIDIA RTX 6000 Ada, $48$ GB VRAM \\
CPU / RAM & AMD Ryzen Threadripper PRO 5955WX ($16$C/$32$T) / $251$ GB \\
OS & Ubuntu 22.04.5 LTS (kernel 6.8.0) \\
Framework & PyTorch 2.8.0 (CUDA 12.8) \\
\bottomrule
\end{tabular}
\caption{Training hyperparameters. Both the base and fine-tune phases share the listed values; the fine-tune phase overrides the entries marked ``$\to$ MRE''. All values are identical across the seven variants.}
\label{tab:training}
\end{table}

\section{Training cost and scalability}
\label{app:training}

\textbf{Full-MSA baseline reproduction.} We retrain Phyloformer-DNA from scratch on the same simulated corpus as the pair encoders, following the published axial-self-attention recipe: $6$ layers, $4$ heads, $d=64$, MAE loss, one MSA per batch, learning rate $10^{-4}$, and early stopping on validation loss. Training runs for $85$ epochs ($\approx8.6$ wall hours) and yields $307{,}201$ parameters. Its $O(N^2L)$ memory footprint on a $48$~GB GPU limits inference to $30$ taxa: the matched protocol retains full taxon width for $N\le30$ and subsamples larger simulated alignments to $30$ taxa. For FIREFLY, we use the released broadly pretrained $7{,}334{,}282$-parameter model; its learnable phylogenetic-bias module is a symmetric pairwise-similarity head added as a column-attention bias. FIREFLY embeds pairs in batches, so memory grows primarily with alignment length rather than quadratically in taxon count: it runs at full taxon count on CODON alignments ($\le1{,}000$ nt, up to $287$ taxa) but exhausts memory on the longest GTR alignments (up to $3{,}164$ nt at $280$ taxa).

\begin{table}[h]
\centering

\renewcommand{\arraystretch}{1.15}
\small
\begin{tabular}{lccccc}
\toprule
\textbf{Model} & \textbf{Loss} & \textbf{Epochs (best)} & \textbf{Wall time} & \textbf{Batch size} & \textbf{LR} \\
\midrule
$\mathcal{M}_{\mathrm{MSE}}$          & $\mathcal{L}_{\mathrm{MSE}}$ & $62$ ($32$) & $28$ h & $128$ & $10^{-3}$ \\
$\mathcal{M}_{\mathrm{log}}$          & $\mathcal{L}_{\mathrm{log}}$ & $50$ ($20$) & $20$ h & $128$ & $10^{-3}$ \\
$\mathcal{M}_{\mathrm{log}+}$         & $\mathcal{L}_{\mathrm{log}}$ + bin-bal. & $43$ ($13$) & $22$ h & $128$ & $10^{-3}$ \\
$\mathcal{M}_{\mathrm{MSE}+}$         & $\mathcal{L}_{\mathrm{MSE}}$ + bin-bal. & $71$ ($41$) & $33$ h & $128$ & $10^{-3}$ \\
$\mathcal{M}_{\mathrm{MSE}+}^{\mathrm{MRE}}$ & $\mathcal{L}_{\mathrm{MRE}}$ (FT) & $20$ ($10$) & $+9$ h & $128$ & $10^{-4}$ \\
$\mathcal{M}_{\mathrm{log}+}^{\mathrm{MRE}}$ & $\mathcal{L}_{\mathrm{MRE}}$ (FT) & $20$ ($1$) & $+9$ h & $128$ & $10^{-4}$ \\
\midrule
Phyloformer-DNA & MAE & $85$ ($55$) & $8.6$ h & $1$ MSA & $10^{-4}$ \\
\bottomrule
\end{tabular}
\caption{Training cost on a single RTX 6000 Ada ($48$~GB). ``Epochs (best)'' lists total epochs trained and the best-validation epoch in parentheses. ``$+\Delta$'' indicates additional wall time added by the MRE fine-tune phase on top of its base model.}
\label{tab:training_cost}
\end{table}

All base models train within $33$ hours on a single GPU. MRE fine-tuning adds $\approx 9$ hours. Phyloformer is faster per epoch ($\sim 6$ min vs.\ $\sim 28$ min) but processes a much smaller batch (one MSA at a time vs.\ $128$ pairs).

\subsection{Inference speed}
\label{sec:speed}

\begin{table}[t]
\centering
\renewcommand{\arraystretch}{1.15}
\small
\begin{tabular}{lcccc}
\toprule
\textbf{Method} & \textbf{Eval pairs} & \textbf{Wall time} & \textbf{Throughput} & \textbf{Memory} \\
\midrule
JC & 1.71M & $<$1 s & $>$1M pairs/s & $O(1)$ \\
IQ-TREE GTR+$\Gamma$ & 1.71M & $\sim$20 min & $\sim$1,500 pairs/s & $O(NL)$ \\
\midrule
Pair encoder (all taxa) & 1.71M & 2 min & $\sim$14K pairs/s & $O(L)$ \\
Phyloformer ($\le 30$ taxa) & 126K & 41 s & $\sim$3,200 pairs/s & $O(N^2 L)$ \\
Phyloformer (all taxa) & --- & \textbf{OOM} & --- & $O(N^2 L)$ \\
\bottomrule
\end{tabular}
\caption{Inference throughput on RTX 6000 Ada (48~GB).}
\label{tab:speed}
\end{table}

Our model processes 14K pairs per second (\cref{tab:speed}), a $9\times$ speedup over IQ-TREE's full pipeline. In the simulated regime where neural methods dominate on accuracy, this speed advantage is practically significant: evaluating 1.71 million pairs takes 2 minutes rather than 20. The pairwise architecture scales to arbitrarily large trees, while Phyloformer is limited to $\sim$30 taxa. JC remains orders of magnitude faster on CPU, as expected for a closed-form formula.

\section{Ensemble disagreement details}
\label{app:ensemble}

Across 50 OrthoMaM MSAs, ensemble standard deviation correlates with estimation error at mean $r = 0.64$, median $r = 0.75$, significant ($p < 0.05$) in 46/50 MSAs (92\%). Oracle model selection (choosing the best variant per pair) achieves $r = 0.973$, nearly matching JC ($r = 0.991$). The $0.028$ gap between oracle ($0.973$) and ensemble mean ($0.945$) quantifies the potential for improved model combination.

For each sequence pair, disagreement is the standard deviation of the seven variant predictions and error is the absolute difference from the IQ-TREE reference; their association is computed separately within each MSA before summarization. The oracle uses the reference to select a variant per pair and is therefore a diagnostic upper bound, not a deployable selector. These correlations show error indication but do not establish probabilistic calibration, coverage, or calibrated prediction intervals.

\section{Bootstrap confidence intervals}
\label{app:bootstrap}

Bootstrap confidence intervals (1{,}000 replicates, percentile method) for key comparisons on OrthoMaM:

\textbf{Pearson $r$.} JC: $0.991$ $[0.990, 0.991]$; best neural (v3\_combined\_mre): $0.910$ $[0.885, 0.930]$. The intervals do not overlap, confirming that the performance gap is statistically significant.

\textbf{Head-to-head NJ win rates vs.\ IQ-TREE NJ.}

\begin{table}[h]
\centering

\renewcommand{\arraystretch}{1.15}
\small
\begin{tabular}{lcc}
\toprule
\textbf{Method} & \textbf{OrthoMaM [95\% CI]} & \textbf{1KITE [95\% CI]} \\
\midrule
JC              & 23.2\% $[17.6,  28.0]$ & 27.4\% $[20.8,  34.5]$ \\
Phyloformer     & 12.8\% $[8.8,  17.2]$  & 26.2\% $[19.1,  33.4]$ \\
Best neural     & 13.2\% $[9.6,  17.6]$  & 8.9\% $[5.3,  13.7]$ \\
\bottomrule
\end{tabular}
\caption{Head-to-head NJ win rates on OrthoMaM and 1KITE with bootstrap 95\% CIs. Win rate is the fraction of genes where each method's NJ tree has lower nRF than IQ-TREE's NJ tree.}
\label{tab:h2h_bootstrap}
\end{table}

JC's win rate is significantly higher than neural methods on OrthoMaM. On 1KITE, Phyloformer's win rate approaches JC's, consistent with its superior handling of high-divergence data among neural methods.

\textbf{Independent OrthoMaM marker redraw.} To confirm that the OrthoMaM JC-versus-neural gap is not an artefact of gene selection, we drew an independent random set of $70$ OrthoMaM\,v12 markers disjoint from those used in the main evaluation. The gap reproduces: the gene-clustered bootstrap gap is $\Delta r_{\mathrm{JC-neural}} = 0.065$ ($95\%$ CI $[0.043, 0.088]$), versus $0.062$ for the reported marker set.

\section{Cross-$\mat{Q}$ rank-violation simulation}
\label{app:crossq_simulation}

\Cref{rmk:crossq} reports a cross-$\mat{Q}$ rank-violation rate of $11.8\%$ at the paper-like time range $\mathrm{Uniform}(0.05, 1.5)$, computed by Monte Carlo over $50\mathrm{K}$ trials. We sample two independent reversible GTR matrices: stationary distributions $\vv{\pi}_1, \vv{\pi}_2 \sim \mathrm{Dirichlet}(1, 1, 1, 1)$ (clipped at $10^{-3}$); the six exchangeability rates are drawn independently from $\mathrm{LogNormal}(0, 0.7)$; each $\mat{Q}$ is then normalized to unit expected substitution rate. Times $t_1, t_2$ are drawn independently uniform on $[0.05, 1.5]$. A trial counts as a rank violation if $\mathrm{sign}(t_1 - t_2) \ne \mathrm{sign}(\hat{d}_{\mathrm{JC}}(p_{\mat{Q}_1}(t_1)) - \hat{d}_{\mathrm{JC}}(p_{\mat{Q}_2}(t_2)))$.

\begin{table}[h]
\centering

\small
\begin{tabular}{lccc}
\toprule
\textbf{Time range} & \textbf{Violation rate} & \textbf{Top-tertile rate} & \textbf{Direction split} \\
\midrule
$\mathrm{Uniform}(0.05, 0.5)$ \emph{(short)} & $5.39\%$ & $9.7\%$ & $51.1 / 48.9$ \\
$\mathrm{Uniform}(0.05, 1.5)$ \emph{(paper-like)} & $11.81\%$ & $14.06\%$ & $50.6 / 49.4$ \\
$\mathrm{Uniform}(0.05, 3.0)$ \emph{(saturated)} & $19.35\%$ & $22.78\%$ & $50.8 / 49.2$ \\
\bottomrule
\end{tabular}
\caption{Cross-$\mat{Q}$ rank-violation rates across three time ranges, $50\mathrm{K}$ trials each. The violation rate rises monotonically with the larger of the two times. The directional split is near-symmetric in every regime, consistent with both estimates being underestimates differing only in degree (\cref{thm:underest_quant}).}
\label{tab:crossq_simulation}
\end{table}

The reproducible script is provided in the accompanying code repository.

\section{Control: raw mismatch fraction (per-MSA breakdown)}
\label{app:control}

\Cref{sec:control} reports that the raw mismatch fraction $p$ (no log-correction) reproduces JC's empirical advantage over neural pairwise estimators on real data. We give per-dataset detail here. The analysis uses the longest available alignment length per pair from the convergence-rate study ($L = 5000$ for the simulated test set, $L = 2000$ for OrthoMaM and 1KITE) and averages across repetitions; pair sets are intersected across estimators so every comparison is on identical pairs.

\begin{table}[h]
\centering

\small
\begin{tabular}{lcccc}
\toprule
\textbf{Dataset} & \textbf{Raw $p$ $\rho$} & \textbf{JC $\rho$} & \textbf{Best $\mathcal{M}$ $\rho$} & \textbf{Sub-MSAs raw $p$ wins} \\
\midrule
Simulated test (in-dist.) & $0.9487$ & $0.9500$ & $\mathbf{0.9735}$ & $215 / 357$ ($p = 3{\times}10^{-4}$) \\
OrthoMaM   & $\mathbf{0.9897}$ & $\mathbf{0.9897}$ & $0.9481$ & $198 / 200$ ($p = 4{\times}10^{-34}$) \\
1KITE      & $\mathbf{0.8172}$ & $\mathbf{0.8172}$ & $0.7325$ & $168 / 168$ ($p = 3{\times}10^{-29}$) \\
\bottomrule
\end{tabular}
\caption{Spearman~$\rho$ and per-MSA Wilcoxon signed-rank versus the best neural variant ($\mathcal{M}_{\mathrm{log}+}^{\mathrm{MRE}}$). Raw~$p$ and JC are statistically indistinguishable on $\rho$, since JC is a strictly monotone transform of $p$ on the unsaturated range. Both decisively dominate the neural model on OrthoMaM and 1KITE.}
\label{tab:pdist_control}
\end{table}

On the in-distribution simulated test set, the neural model wins on the pooled metric (as expected, since it was trained there). On both real datasets, raw~$p$ dominates the neural model in nearly every sub-alignment. The reproduction scripts \texttt{pdist\_control.py} and \texttt{logdet\_eval.py} implement raw mismatch, JC, log-det, and paralinear distances on identical pair samples. The log-det and paralinear implementations were validated on synthetic JC sequences and a $5$-tree simulated smoke test, on which all four estimators agree at the rank level to within $0.012$ in Spearman~$\rho$ of JC.

\section{Auxiliary-feature architecture variant $\mathcal{M}^{\mathrm{aux}}$}
\label{app:M_aux}

To test whether richer architecture closes the real-data gap, we trained the variant $\mathcal{M}^{\mathrm{aux}}$, which extends the headline architecture of \cref{sec:architecture}: $K = 4$ transformer layers (vs $K = 3$ for the headline model), attention pooling (vs mean pooling; a learnable query $\vv{q} \in \mathbb{R}^d$ computes $\bar{\vv{x}} = \sum_m \alpha_m \mat{X}_m^{(K)}$ with $\alpha_m \propto \exp(\vv{q}^\top \mat{X}_m^{(K)}/\sqrt{d})$), and eight hand-crafted pairwise statistics (the Jukes--Cantor distance, the $p$-distance, the transition/transversion ratio, the transversion fraction, and four $k$-mer divergences ($k \in \{3, 4\}$, with and without strand symmetrization)) concatenated to $\bar{\vv{x}}$ before the regression head. The model has $865{,}000$ parameters ($\approx 30\%$ more than $\mathcal{M}$), the same training recipe ($\mathcal{L}_{\mathrm{log}}$ + bin-balanced sampling, $200$-epoch budget, patience $30$), and the same random seed.

\begin{table}[h]
\centering

\small
\renewcommand{\arraystretch}{1.15}
\begin{tabular}{lcccccc}
\toprule
\textbf{Dataset} & \textbf{$\mathcal{M}^{\mathrm{aux}}$ $r$} & \textbf{$\mathcal{M}^{\mathrm{aux}}$ $\rho$} &
\textbf{$\mathcal{M}_{\mathrm{log}+}^{\mathrm{MRE}}$ $r$} & \textbf{$\mathcal{M}_{\mathrm{log}+}^{\mathrm{MRE}}$ $\rho$} &
\textbf{JC $r$} & \textbf{JC $\rho$} \\
\midrule
Simulated test ($60$k pairs) & $0.914$ & $0.967$ & $0.938$ & $0.974$ & $0.820$ & $0.957$ \\
OrthoMaM ($20$k pairs)       & $0.906$ & $0.935$ & $0.847$ & $0.936$ & $0.964$ & $0.983$ \\
1KITE ($45$k pairs)          & $0.640$ & $0.673$ & $0.688$ & $0.746$ & $0.807$ & $0.844$ \\
\bottomrule
\end{tabular}
\caption{$\mathcal{M}^{\mathrm{aux}}$ versus the headline pairwise architecture $\mathcal{M}_{\mathrm{log}+}^{\mathrm{MRE}}$, evaluated on identical pair sets with the uniform $L = 2000$ truncation. Pearson $r$ and Spearman $\rho$ are pooled across each displayed common pair set, unlike the per-MSA averages in \cref{tab:biological_summary}. JC is included as the classical reference. The richer pairwise architecture does not close the Pearson/Spearman gap to JC on either biological dataset.}
\label{tab:M_aux}
\end{table}

In this pooled, uniform-$L$ comparison, the auxiliary-feature variant $\mathcal{M}^{\mathrm{aux}}$ improves Pearson $r$ on OrthoMaM by $+0.06$ over $\mathcal{M}_{\mathrm{log}+}^{\mathrm{MRE}}$ (likely from the model leaning on the JC and $p$-distance features for scale calibration) but \emph{does not improve Spearman $\rho$}, which is unchanged at $\rho \approx 0.935$. Both variants remain below JC's $\rho = 0.983$ by $\approx 0.05$, and the relative ordering of real-data performance (JC $>$ $\mathcal{M}^{\mathrm{aux}}$ $\approx$ $\mathcal{M}_{\mathrm{log}+}^{\mathrm{MRE}}$) is the same. On 1KITE, $\mathcal{M}^{\mathrm{aux}}$ is slightly \emph{worse} than $\mathcal{M}_{\mathrm{log}+}^{\mathrm{MRE}}$ on both correlation metrics, consistent with the richer head over-fitting the training distribution. The information ceiling is robust to this architectural enrichment.

\section{Saturation handling and scale-corrected MSE}
\label{app:saturation}

The JC formula $\hat{d}_{\mathrm{JC}}(p) = -\tfrac{3}{4} \ln(1 - \tfrac{4}{3} p)$ is undefined for $p \ge \tfrac{3}{4}$. We drop such pairs from the common pair set for every method, so MSE and both correlations are computed on identical pairs ($112$ of $1{,}769{,}635$ codon pairs; none on the matched GTR set). Tree reconstruction is the exception: Neighbor-Joining needs a complete matrix, so nRF uses the full matrix over a group's leaves for every method, with undefined JC entries set to $5.0$ so that NJ can run.

As a descriptive sensitivity analysis, we also post-hoc fit the same one-dimensional affine least-squares calibration $\tilde d_i = a\hat d_i + b$ separately for each estimator and dataset on the pooled evaluation pairs, then compute pooled MSE between $\tilde d_i$ and the reference distances. Fitting and scoring use the same pairs, so this analysis isolates scale and offset effects but is not a held-out calibration experiment; the held-out isotonic experiment is reported in Appendix~\ref{app:calibration}. Under this scale-corrected analysis, JC's pooled MSE is lower than every neural method's on both real corpora: $0.0008$ on OrthoMaM versus the best neural variant's $0.0015$ ($1.9\times$ lower), and $0.261$ on 1KITE versus the best neural variant's $0.315$ ($1.2\times$ lower).

\section{Apples-to-apples re-evaluation on real data}
\label{app:apples_to_apples}

The headline OrthoMaM and 1KITE tables (\cref{tab:orthomam,tab:onekite}) follow the historical convention in which JC and IQ-TREE see the full alignment while neural inputs are truncated at $L = 2000$. To test whether JC's Pearson/Spearman advantage over the evaluated pairwise models is an artefact of this asymmetry, we re-evaluate JC and two pairwise variants on identical pair sets under a uniform $L = 2000$ truncation. 

\begin{table}[h]
\centering

\small
\renewcommand{\arraystretch}{1.15}
\begin{tabular}{llccc}
\toprule
\textbf{Dataset} & \textbf{Method} & \textbf{Pearson $r$} & \textbf{Spearman $\rho$} & \textbf{MSE} \\
\midrule
\multirow{3}{*}{Simulated test ($59.5$k pairs)}
 & $\mathcal{M}_{\mathrm{log}+}^{\mathrm{MRE}}$ & $\mathbf{0.938}$ & $\mathbf{0.974}$ & $\mathbf{0.020}$ \\
 & $\mathcal{M}^{\mathrm{aux}}$                  & $0.914$ & $0.967$ & $0.027$ \\
 & JC                                            & $0.820$ & $0.957$ & $0.132$ \\
\midrule
\multirow{3}{*}{OrthoMaM ($20.2$k pairs)}
 & JC                                            & $\mathbf{0.964}$ & $\mathbf{0.983}$ & $\mathbf{0.0035}$ \\
 & $\mathcal{M}^{\mathrm{aux}}$                  & $0.906$ & $0.935$ & $0.021$ \\
 & $\mathcal{M}_{\mathrm{log}+}^{\mathrm{MRE}}$ & $0.847$ & $0.936$ & $0.011$ \\
\midrule
\multirow{3}{*}{1KITE ($45.4$k pairs)}
 & JC                                            & $\mathbf{0.807}$ & $\mathbf{0.844}$ & $1.160$ \\
 & $\mathcal{M}_{\mathrm{log}+}^{\mathrm{MRE}}$ & $0.688$ & $0.746$ & $\mathbf{0.778}$ \\
 & $\mathcal{M}^{\mathrm{aux}}$                  & $0.640$ & $0.673$ & $0.467$ \\
\bottomrule
\end{tabular}
\caption{Re-evaluation of JC and two pairwise variants on real data under uniform $L = 2000$ truncation. Pearson $r$, Spearman $\rho$, and MSE are pooled across each displayed common pair set, unlike the per-MSA headline metrics in \cref{tab:biological_summary}. All methods use the same first $2{,}000$ columns and saturation convention (NaN-with-drop for JC). JC has higher Pearson $r$ and Spearman $\rho$ on both biological datasets; MSE does not preserve this ordering on 1KITE, and full-MSA baselines and topology are not re-evaluated.}
\label{tab:apples_to_apples}
\end{table}

Under the uniform truncation, JC's OrthoMaM Pearson $r$ drops by $0.027$ ($0.991 \to 0.964$) because losing the post-$L=2000$ alignment columns reduces the number of sites used to estimate $p$. The two evaluated pairwise variants are unaffected by the truncation (they already saw only $L = 2000$). On 1KITE, JC's $r$ drops more substantially ($0.971 \to 0.807$) because 1KITE's alignments are typically longer than OrthoMaM's, so the missing post-$L = 2000$ region had more signal. \emph{However}, JC's Spearman $\rho$ exceeds both evaluated pairwise variants' on OrthoMaM and 1KITE, with the gap exceeding $0.04$ in both cases. The MSE column favors the pairwise variants on 1KITE (lower MSE because JC saturates and is dropped on many high-divergence pairs); JC remains ahead of both variants in Pearson and Spearman correlation.

{\textbf{Cluster (gene-level) bootstrap.} The 1KITE subsample was constructed by selecting 50 genes at random and emitting up to four sub-alignments per gene (at $n = 8, 12, 16, 20$ taxa each). Pairs from sub-alignments of the same gene share evolutionary signal and are therefore not independent. The pair-level bootstrap used in standard practice inflates effective sample size accordingly. We recomputed CIs by cluster bootstrap with the cluster unit set to the underlying gene ID (50 OrthoMaM, 106 1KITE) and find pair-level CIs were too tight by a factor of $12.6\times$ on OrthoMaM and $9.2\times$ on 1KITE (\cref{tab:cluster_bootstrap}).}

\begin{table}[t]
\centering
{
\begin{tabular}{l|cc|cc}
\toprule
& \multicolumn{2}{c|}{OrthoMaM ($n_{\text{genes}} = 50$)} & \multicolumn{2}{c}{1KITE ($n_{\text{genes}} = 106$)} \\
Method & pair-CI & gene-CI & pair-CI & gene-CI \\
\midrule
JC          & $[0.982, 0.984]$ & $[0.971, 0.991]$ & $[0.831, 0.840]$ & $[0.792, 0.877]$ \\
Paralinear  & $[0.980, 0.981]$ & $[0.968, 0.988]$ & $[0.822, 0.832]$ & $[0.784, 0.868]$ \\
Log-det     & $[0.949, 0.953]$ & $[0.929, 0.969]$ & $[0.816, 0.826]$ & $[0.777, 0.862]$ \\
\bottomrule
\end{tabular}
}
\caption{{Cluster vs.\ pair bootstrap CIs on Spearman $\rho$ for classical baselines at $L = 2000$ ($n_{\text{boot}} = 1000$). Pair CIs treat each pair as i.i.d.; cluster CIs resample whole genes (handling the pseudo-replication from multiple sub-alignments per gene). The cluster-CI width is the honest one; pair-CIs the paper previously implicitly relied on were too tight by a factor of $\sim 10\times$.}}
\label{tab:cluster_bootstrap}
\end{table}

\section{{Model adequacy of the IQ-TREE reference: parametric bootstrap}}
\label{app:model_adequacy}

{A reviewer-anticipating concern is that we use IQ-TREE GTR$+\Gamma_4$ pairwise ML distances as the reference on biological corpora, but call neural methods ``wrong'' when they disagree with that reference. Since true biological distances are unobservable, agreement-with-reference and accuracy-on-truth are distinct quantities, and a poorly specified reference could systematically be ``corrected'' by JC (which is robust to misspecification, \cref{thm:rank,thm:underest_quant}) while neural methods, having been trained on a different distribution, may both genuinely err \emph{and} fail to agree with the misspecified reference.}

{We address this with a parametric-bootstrap model-adequacy check. The design is: $(i)$~for each biological MSA $M_i$ in OrthoMaM and 1KITE, fit GTR$+\Gamma_4$ via IQ-TREE to obtain $(\hat{\tau}_i, \hat{Q}_i, \hat{\vv{\pi}}_i, \hat{\alpha}_i)$ where $\hat{\tau}_i$ is the maximum-likelihood tree with branch lengths and the remaining quantities are the rate matrix, stationary frequencies, and Gamma shape; $(ii)$~simulate a replicate alignment $M_i^{\mathrm{sim}}$ at the same alignment length using these fitted parameters (substitutions only; indel processes are out-of-scope at first pass); $(iii)$~evaluate JC and the evaluated pair-encoder variants on $M_i^{\mathrm{sim}}$ against the tree-path branch-length sums of $\hat{\tau}_i$, which by construction is the ``ground truth'' for the simulator.}

{For matched REAL/SIM sets, the diagnostic logic is: if neural methods perform substantially \emph{better} on $\{M_i^{\mathrm{sim}}\}$ than on the original $\{M_i\}$ (with JC roughly unchanged), the neural--reference gap may partly reflect inadequacy of GTR$+\Gamma_4$ on the real data rather than neural error alone. If neural performance is comparable on simulated and real (with JC also unchanged), the reversal is robust to that model-adequacy concern. The reported OrthoMaM contrast below uses unequal REAL and SIM pair sets and is therefore interpreted descriptively rather than as a matched intervention.}

{\textbf{Results.} We ran this check on two evaluated pair-encoder variants, $\mathcal{M}^{\mathrm{aux}}$ and $\mathcal{M}_{\mathrm{log}+}^{\mathrm{MRE}}$, and on JC, using IQ-TREE 2.3.6 to fit and pyvolve 1.1.0~\citep{SpielmanWilke2015} to simulate, with one replicate per MSA, alignment length matched to the original, and the substitution-only assumption noted above. All displayed correlations are pooled across pairs, unlike the per-MSA averages in \cref{tab:biological_summary}. Each estimator scores all $\binom{n}{2}$ pairs per MSA; pair-set sizes are $n_{\text{ortho}} \approx 41{,}935$ real / $20{,}200$ simulated (the parametric bootstrap was generated for a 200-MSA subset) and $n_{\text{1KITE}} \approx 45{,}422$ on both. The unequal OrthoMaM pair sets make its displayed $\Delta$ a descriptive contrast rather than a matched-subset estimate; the 1KITE columns use equal reported pair counts. The results are in \cref{tab:model_adequacy}.}

\begin{table}[t]
\centering
{
\begin{tabular}{l|ccc|ccc}
\toprule
& \multicolumn{3}{c|}{OrthoMaM (mammalian)} & \multicolumn{3}{c}{1KITE (arthropod)} \\
Variant & REAL $r$ & SIM $r$ & $\Delta r$ & REAL $r$ & SIM $r$ & $\Delta r$ \\
\midrule
$\mathcal{M}^{\mathrm{aux}}$ & 0.904 & 0.933 & $+0.029$ & 0.640 & $\mathbf{0.120}$ & $-0.520$ \\
$\mathcal{M}_{\mathrm{log}+}^{\mathrm{MRE}}$ & 0.827 & 0.945 & $+0.118$ & 0.688 & $\mathbf{-0.670}$ & $-1.358$ \\
\midrule
JC               & 0.966 & 0.990 & $+0.024$ & 0.815 & 0.859 & $+0.045$ \\
\bottomrule
\end{tabular}
}
\caption{{Model-adequacy parametric bootstrap for two evaluated pair-encoder variants, with Pearson $r$ pooled across pairs. REAL denotes biological alignments and SIM alignments generated from fitted IQ-TREE models. $\Delta = r_{\mathrm{SIM}} - r_{\mathrm{REAL}}$; on a matched set, a positive $\Delta$ would indicate closer agreement when the data are exactly GTR+$\Gamma_4$. OrthoMaM uses unequal reported pair sets ($n_{\text{real}} \approx 41{,}935$, $n_{\text{sim}} \approx 20{,}200$), so its $\Delta$ is descriptive rather than a matched-subset estimate; 1KITE uses $n \approx 45{,}422$ in both columns.}}
\label{tab:model_adequacy}
\end{table}

\begin{table}[t]
\centering
{
\begin{tabular}{l|ccc|ccc}
\toprule
& \multicolumn{3}{c|}{OrthoMaM (mammalian)} & \multicolumn{3}{c}{1KITE (arthropod)} \\
Variant & REAL $\rho$ & SIM $\rho$ & $\Delta \rho$ & REAL $\rho$ & SIM $\rho$ & $\Delta \rho$ \\
\midrule
$\mathcal{M}^{\mathrm{aux}}$ & 0.934 & 0.956 & $+0.022$ & 0.673 & $\mathbf{0.249}$ & $-0.424$ \\
$\mathcal{M}_{\mathrm{log}+}^{\mathrm{MRE}}$ & 0.931 & 0.965 & $+0.034$ & 0.745 & $\mathbf{-0.724}$ & $-1.469$ \\
\midrule
JC               & 0.991 & 0.990 & $-0.001$ & 0.844 & 0.908 & $+0.064$ \\
\bottomrule
\end{tabular}
}
\caption{{Same pooled protocol and unmatched-OrthoMaM caveat as \cref{tab:model_adequacy}, but for Spearman~$\rho$ (rank-only, scale-invariant). The descriptive OrthoMaM contrast is modest, whereas on the equal-size 1KITE sets neural correlation drops sharply on SIM and becomes negative for $\mathcal{M}_{\mathrm{log}+}^{\mathrm{MRE}}$.}}
\label{tab:model_adequacy_spearman}
\end{table}

{Two findings emerge, qualitatively distinct between the two corpora:}

{\textbf{(i) OrthoMaM (low divergence, mean $d \approx 0.18$): the descriptive evidence is consistent with, but does not establish, a partial model-adequacy contribution.} The displayed pooled contrasts are positive for both evaluated pair encoders ($\mathcal{M}^{\mathrm{aux}}$: $\Delta r = +0.029$; $\mathcal{M}_{\mathrm{log}+}^{\mathrm{MRE}}$: $+0.118$) and for JC ($+0.024$). Because the REAL and SIM columns use unequal pair sets, however, these differences conflate generator change with subset composition and are not matched estimates. A complementary direct test, swapping the reference itself from GTR$+\Gamma_4$ to a codon-aware GY+F3X4+G4 model (see end of this appendix), narrows the gap by only $\approx 16\%$ without reversing it, a pattern consistent with a modest reference-choice contribution but not isolating it.}

{\textbf{(ii) 1KITE (high divergence, mean $d \approx 1.45$): the bootstrap points away from model inadequacy as the primary driver.} Both evaluated pair encoders \emph{collapse} when handed alignments simulated under the very GTR$+\Gamma_4$ fits IQ-TREE produced for the real 1KITE data---$\mathcal{M}^{\mathrm{aux}}$'s Pearson $r$ falls from $0.640$ to $0.120$ ($\Delta r = -0.52$), and $\mathcal{M}_{\mathrm{log}+}^{\mathrm{MRE}}$'s falls to \emph{negative} correlation ($0.688 \to -0.670$). JC instead improves slightly ($+0.045$). The interpretation: on 1KITE, model inadequacy is unlikely to be the primary driver---the neural estimator does not recover even when the data is, by construction, exactly GTR$+\Gamma_4$, a pattern more consistent with training-distribution mismatch. A relevant mismatch is divergence scale: the training corpus has mean pairwise distance $0.31$ and the $95$th percentile at $1.30$, while 1KITE has mean $1.45$ and $95$th percentile $2.75$ (\cref{sec:methods}). This saturation regime is sparsely represented in training, which may hinder extrapolation.}

{\textbf{Implications.} The bootstrap is consistent with two contributors without isolating either: on OrthoMaM, the gap narrows by approximately $16\%$ under a codon-aware reference but remains substantial, consistent with some contribution from reference choice or model inadequacy; on 1KITE, the pattern points primarily to training-distribution mismatch. These diagnostic tendencies do not rule out reference misspecification or other contributors. Two follow-up tests address these possibilities: (1) for OrthoMaM, evaluating against a codon-aware reference (or fitting the empirical generator more flexibly) would shift the comparison toward a model the data actually obeys; (2) for 1KITE, training on a divergence-matched simulation corpus---the natural follow-up to the matched-simulation literature \citep{nesterenko2025phyloformer,phyla2025}---would test whether the saturation gap closes when the regime is in-distribution.}

{\textbf{Caveats.} (a) The first-pass simulation is substitution-only (no indels); both corpora contain indels in the real alignments. (b) The nucleotide GTR$+\Gamma_4$ parameterization, while standard, ignores codon-level constraints relevant for the protein-coding OrthoMaM data; the bootstrap may therefore understate model inadequacy relevant to OrthoMaM. (c) pyvolve's rate-matrix normalization differs from IQ-TREE's by a factor of approximately $1.10\times$ on the OrthoMaM-fit sanity check, so simulated distances are slightly inflated; the signs of the displayed contrasts survive this check, but the unmatched-set caveat for OrthoMaM remains.}

{\textbf{Direct codon-reference check.} As a complementary test that does not rely on simulation, we re-fitted each OrthoMaM MSA with a codon model (GY+F3X4+G4 in IQ-TREE 2) and used the resulting per-MSA pairwise distances as the new reference, then recomputed Spearman~$\rho$ (the scale-invariant metric required since per-MSA codon-model fits use different rate normalizations). Switching the reference from GTR$+\Gamma_4$ to GY+F3X4+G4 shrinks the neural--JC gap on OrthoMaM from $\rho_{\mathrm{JC}} - \rho_{\mathrm{neural}} = 0.991 - 0.934 = 0.057$ (GTR reference) to $0.947 - 0.899 = 0.048$ (codon reference, $\mathcal{M}^{\mathrm{aux}}$), an $\approx 16\%$ reduction. The drop is real but modest: a codon-aware reference does not close the OrthoMaM gap. Both $\rho$ values fall under the codon model (JC $0.991 \to 0.947$, neural $0.934 \to 0.899$), with the gap narrowing only slightly. Plausible remaining mismatch sources include indel processes (codon$+$TKF), heterotachy (rate variation across branches), and genuine neural error.}

\section{{Exploratory architectural control: rate--time factorization}}
\label{app:factorization}

{We include this as an exploratory architectural control, not a clean identification test: a null result is consistent with several non-exclusive causes---insufficient MSA-level information, an inadequate constraint, or optimization difficulty---that this single experiment cannot separate. The non-identifiability result in \cref{sec:theory} states that a pair of sequences cannot disentangle rate $\mat{Q}$ from elapsed time $t$ without additional information. A natural architectural response is to factor the prediction as $d(s, s') = f(s, s') \cdot g(s, s')$, where $f$ is an unconstrained ``time'' head and $g$ is a ``rate'' head whose value is forced to be approximately constant across pairs drawn from the same MSA via a within-batch consistency penalty (the phylogenetic prior is that $\mat{Q}$ is shared within an MSA but pairwise distances vary). This bakes the missing identifiability constraint into the loss function, at the cost of requiring tree-aware batching. We implement this with a shared column-wise transformer backbone, two Softplus output heads, and a loss $\mathcal{L} = \mathcal{L}_{\mathrm{log1p\text{-}mse}}(d, d^\star) + \lambda \cdot \mathrm{Var}_{\mathrm{batch}}(\log g)$, where the batches are sampled by a tree-aware sampler that emits all pairs from one MSA together.}

{We trained four variants on the same GTR training corpus and evaluated against both real and parametric-bootstrap simulated alignments (\cref{tab:factorization}). The within-batch consistency penalty is detectable but modest: at $\lambda = 1$ on $\mathrm{Var}(\log g)$, OrthoMaM Pearson $r$ improves from $0.764$ (no consistency) to $0.828$. However all four factorization variants underperform the reported pair encoders ($r \approx 0.91$--$0.94$ on OrthoMaM). The 1KITE--simulated collapse is unchanged: factorization does not address the saturation-axis training-distribution gap.}

\begin{table}[t]
\centering
{
\begin{tabular}{l|cc|cc|cc}
\toprule
& & & \multicolumn{2}{c|}{OrthoMaM} & \multicolumn{2}{c}{1KITE} \\
Variant & $\lambda$ & target & REAL & SIM & REAL & SIM \\
\midrule
nocons          & 0   & ---     & 0.764 & 0.931 & 0.391 & $-0.627$ \\
base            & 1   & logvar  & \textbf{0.828} & 0.935 & 0.463 & $-0.624$ \\
var             & 1   & var     & 0.798 & 0.932 & \textbf{0.489} & $-0.572$ \\
heavy           & 5   & logvar  & 0.837 & 0.888 & 0.354 & $-0.606$ \\
\midrule
JC reference    &     &         & 0.947 & 0.987 & 0.758 & 0.833 \\
\bottomrule
\end{tabular}
}
\caption{{Rate--time factorization $d = f \cdot g$ ablation, Pearson $r$. The consistency penalty (column ``$\lambda$'') is detectable but small; factorization as a whole does not match the reported pair encoders on real biological data. The 1KITE--simulated negative correlation matches the pattern observed in \cref{tab:model_adequacy}: factorization does not remediate training-distribution mismatch.}}
\label{tab:factorization}
\end{table}

{This negative result does not distinguish insufficient MSA-level information from limitations of the constraint or its optimization. The constraint forces \emph{consistency} of $g$ within an MSA but does not provide the model with additional MSA-level information (the rate matrix $\mat{Q}$, alignment-level statistics, or sub-MSA context) that could help determine $g$'s value. Moreover, the within-MSA assumption of constant $g$ is itself a simplification: real evolutionary rates vary across sites and lineages (heterotachy), so even with a perfect $\lambda$ the local rate $g$ for a pair may genuinely differ. Exposing the model to additional taxa as input---sub-MSA or quartet-level context, rather than only a within-batch regularization signal---is a natural follow-up.}

\section{{Third-corpus evaluation: DS1--DS8 (Lakner 2008)}}
\label{app:ds_lakner}

{To check whether the reversal generalises beyond OrthoMaM and 1KITE, we evaluate on the DS1--DS8 benchmark of \citet{lakner2008efficiency}, the standard set of empirical DNA alignments curated from TreeBASE that the Bayesian-phylogenetics literature uses as the de-facto comparison set (PhyloGFN \citep{zhou2024phylogfn}, VBPI~\citep{zhang2018generalizing}, PhylaFlow~\citep{ektefaie2026phylaflow}). We used the processed FASTAs from the PhyloGFN repository (\texttt{zmy1116/phylogfn}), which contain 27--64 taxa per dataset and alignment lengths 378--2520\,bp; these are the same alignments PhyloGFN reports posterior numbers on. We fitted GTR$+\Gamma_4$ per dataset with IQ-TREE 2 to produce the pairwise ML reference, then evaluated JC, log-det, paralinear, $\mathcal{M}^{\mathrm{aux}}$, and $\mathcal{M}_{\mathrm{log}+}^{\mathrm{MRE}}$ against the GTR$+\Gamma_4$ reference. Pooled Spearman~$\rho$ across all $8{,}384$ pairs is reported in \cref{tab:ds_lakner}.}

\begin{table}[t]
\centering
{
\begin{tabular}{lc}
\toprule
Method & Pooled Spearman $\rho$ (DS1--DS8) \\
\midrule
JC                              & $\mathbf{0.992}$ \\
Paralinear (Lake 1994)          & $0.991$ (per-DS mean) \\
Log-det (Lockhart 1994)         & $0.994$ (per-DS mean) \\
\midrule
$\mathcal{M}^{\mathrm{aux}}$    & $0.882$ \\
$\mathcal{M}_{\mathrm{log}+}^{\mathrm{MRE}}$ & $0.768$ \\
\bottomrule
\end{tabular}
}
\caption{{DS1--DS8 (Lakner 2008) evaluation. All distance estimators scored against IQ-TREE GTR$+\Gamma_4$ pairwise ML reference. Pooled Spearman $\rho$ across all $8{,}384$ pairs from the 8 datasets. The classical baselines (JC, paralinear, log-det) all sit at $\rho > 0.99$, reflecting the low-divergence regime of these canonical alignments. The stronger evaluated pair encoder, $\mathcal{M}^{\mathrm{aux}}$, trails JC by $0.110$ in $\rho$ ($0.882$ vs $0.992$), a reversal at least as large as on OrthoMaM ($0.043$) and 1KITE ($0.084$). The reversal therefore generalises to a third real-data corpus, externally validated by the field's standard benchmark.}}
\label{tab:ds_lakner}
\end{table}

{Per-dataset Spearman $\rho$ values for the classical baselines are: DS1 $0.999$ / $0.998$ / $1.000$ (JC / log-det / paralinear); DS2 $0.999/0.999/0.999$; DS3 $0.994/0.989/0.991$; DS4 $0.999/0.998/0.999$; DS5 $0.989/0.983/0.980$; DS6 $0.999/0.997/0.999$; DS7 $0.997/0.995/0.995$; DS8 $0.998/0.994/0.995$. The lowest-agreement dataset is DS5 (50 taxa, only 378\,bp), consistent with shorter alignments giving noisier estimates of the mismatch fraction. Per-dataset values for the neural variants are highly variable on individual DS datasets the model has not been trained on, and we report the pooled summary in \cref{tab:ds_lakner}.}

{Two observations from this third corpus. First, the DS1--DS8 reversal is the \emph{largest} gap to JC we have measured ($0.110$ in pooled $\rho$ for $\mathcal{M}^{\mathrm{aux}}$), exceeding both the OrthoMaM ($0.043$) and 1KITE ($0.084$) gaps, with per-dataset neural performance highly variable---suggesting the OOD generalization surface is rough for these benchmark alignments. Second, the field-standard nature of these datasets ($\ge 6$ neural-phylogenetics papers from 2018--2026 use DS1--DS8 as the canonical empirical evaluation set) means the negative result is directly comparable to PhyloGFN, VBPI, PhylaFlow and related work, and supports the conclusion that pairwise-distance learning is information-limited on the full landscape of empirical DNA benchmarks, not just on our two original corpora.}

\section{Dataset difficulty prediction with Pythia}
\label{app:difficulty}

\subsection{Dataset difficulty: the reversal is not a problem-hardness artefact}
\label{sec:difficulty}

A final alternative explanation is that JC wins simply because the real corpora are intrinsically \emph{harder} phylogenetic problems---on which a low-variance zero-parameter estimator is the safe choice---or, conversely, that the neural collapse reflects real data being noisier or less regular than any simulation. We test this directly with Pythia~\citep{haag2022pythia,haag2025pythia2}, a learned predictor of the \emph{ruggedness} of the maximum-likelihood tree space, scored per alignment on a scale from $0$ (a single likelihood peak, where independent searches converge) to $1$ (many statistically indistinguishable yet topologically distinct optima); it is a property of the alignment, not a runtime estimate, and the $0.7$ level is a conventional soft ``difficult'' marker rather than a formal threshold. \Cref{tab:difficulty} reports the median predicted difficulty of every evaluation corpus, and the finding inverts the naive expectation: the real alignments on which neural methods \emph{fail} are uniformly \emph{easy} (median $0.04$--$0.17$; none reaches the difficult zone), whereas the simulated data on which they \emph{succeed} is markedly harder (median $0.56$, with $16\%$ of alignments in the difficult zone). Because predicted difficulty rises with taxon count, we also score the simulated test set under our $\le 30$-taxon protocol (\cref{tab:matched_eval}): size-matching halves the simulated median to $0.28$ but does not close the gap---a randomly drawn simulated alignment is still harder than a random real one $75\%$ of the time ($p < 10^{-30}$; \cref{app:difficulty}). The sim-to-real gap is therefore neither a train-easy/test-hard generalisation failure nor an artefact of the real corpora being difficult: neural methods lose on intrinsically easy alignments that differ from the training data primarily in \emph{distribution}, consistent with the training-mismatch account of \cref{sec:srh}.

\begin{table}[t]
\centering
\small
\renewcommand{\arraystretch}{1.15}

\begin{tabular}{llcc}
\toprule
\textbf{Corpus} & \textbf{Type} & \textbf{Median difficulty} & \textbf{\% $\ge 0.7$} \\
\midrule
Simulated test (full taxa)        & simulated & $0.563$ & $16.3$ \\
Simulated test ($\le 30$ taxa)    & simulated & $0.278$ & $6.4$ \\
\midrule
1KITE (arthropod)                 & real & $0.165$ & $0.0$ \\
DS1--DS8 (Lakner)                 & real & $0.119$ & $0.0$ \\
OrthoMaM (mammal)                 & real & $0.044$ & $0.0$ \\
\bottomrule
\end{tabular}
\caption{Predicted phylogenetic difficulty (Pythia~2.0~\citep{haag2025pythia2}; $0$=easy, $1$=difficult), scored per alignment, for every evaluation corpus. The real corpora---on which neural methods lose to JC (\cref{tab:orthomam,tab:onekite,tab:ds_lakner})---are all easy; the simulated corpus is markedly harder even after matching taxon count. Method, size-matching, and per-feature analysis in \cref{app:difficulty}.}
\label{tab:difficulty}
\end{table}

This appendix details the difficulty analysis summarised in \cref{sec:difficulty} (\cref{tab:difficulty}).

\textbf{Method.} Pythia~\citep{haag2022pythia,haag2025pythia2} predicts, on a scale from $0$ (easy) to $1$ (difficult), the ruggedness of the maximum-likelihood tree space for a multiple sequence alignment. The ground-truth difficulty on which it is trained is obtained by running $100$ independent ML tree searches per alignment and combining the pairwise Robinson--Foulds distances among the resulting trees with the proportions of unique and statistically indistinguishable topologies into a single score; Pythia then predicts that score at negligible cost from cheap alignment attributes and $24$ parsimony trees, avoiding the $100$ searches. We use PyPythia~2.0.0 with the gradient-boosted-tree (LightGBM) \texttt{pythia\_200} predictor---trained on $10{,}461$ empirical DNA, amino-acid, and morphological alignments (reported mean absolute error $\approx 0.08$)---and RAxML-NG~2.0.2~\citep{stamatakis2014raxml} for the parsimony-tree features. Difficulty is a per-alignment property, so each MSA is scored as a whole file. Following the Pythia authors, the score predicts search-space ruggedness and is \emph{not} a measure of runtime, and the $0.3/0.7/0.8$ levels are conventional soft zones, not formal category boundaries.

\textbf{Corpora and taxon-count matching.} We score every evaluation corpus of \cref{sec:results}: the full $75$-tree test pool at full taxon count ($362$ alignments after excluding truncated or degenerate files; Pythia scores individual alignments, so the four trees dropped from the distance evaluations still contribute their well-formed alignments here) and under the $\le 30$-taxon subsampling protocol used for the Phyloformer-matched evaluation (\cref{tab:matched_eval}; $361$ alignments), together with OrthoMaM ($250$), 1KITE ($168$), and DS1--DS8 ($8$). The real-corpus and DS1--DS8 alignments are the identical files evaluated in \cref{sec:realdata,app:ds_lakner}. Because predicted difficulty increases with the number of taxa, the full-taxa simulated median ($0.563$) overstates the gap to the small real alignments ($\le 30$ taxa); the size-matched simulated set (median $0.278$) is the fair comparison and is what \cref{sec:difficulty} emphasises. Even size-matched, a randomly drawn simulated alignment exceeds a randomly drawn real one in difficulty $75\%$ of the time (Mann--Whitney $U$, $p = 6\times10^{-33}$; common-language effect size $0.75$), versus $95\%$ at full size ($p = 6\times10^{-103}$). Per-corpus statistics are in \cref{tab:difficulty_full}.

\begin{figure}[t]
\centering
\includegraphics[width=\textwidth]{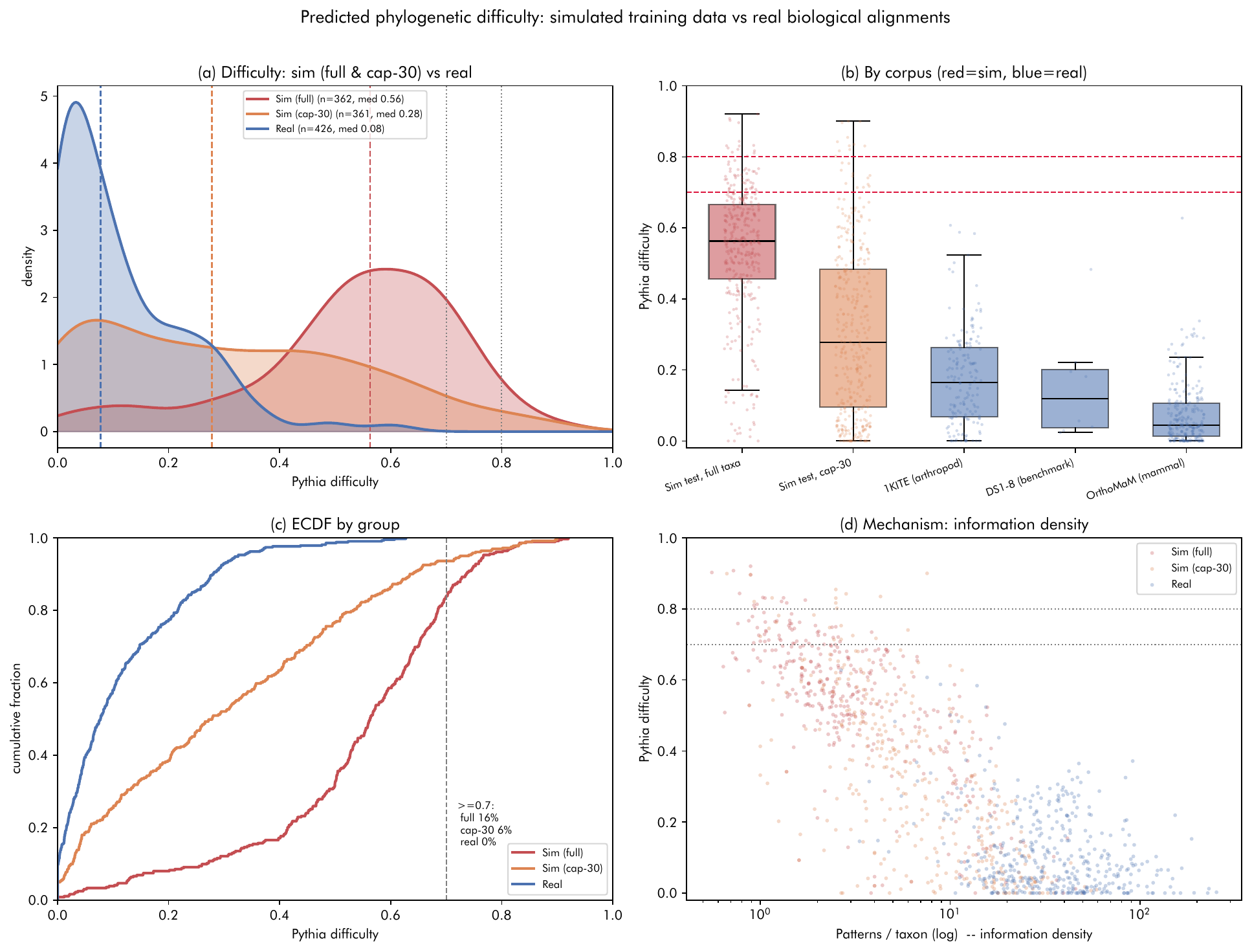}
\caption{Predicted Pythia difficulty of the simulated test corpus versus the real biological alignments. (a)~Difficulty densities for the simulated test set at full taxon count and under the $\le 30$-taxon protocol, and for the pooled real corpora. (b)~By corpus (red = simulated, blue = real). (c)~Empirical CDFs by group. (d)~Difficulty versus patterns-per-taxon, the strongest single correlate. The real alignments are uniformly easy; the simulated corpus is harder even after matching taxon count.}
\label{fig:difficulty}
\end{figure}

\textbf{What predicts difficulty.} Across all scored alignments ($n = 1{,}149$), difficulty is most strongly associated (Spearman $\rho$) with low information density---patterns per taxon ($\rho = -0.79$), sites per taxon ($-0.71$)---and with parsimony-tree instability---the proportion of unique parsimony topologies ($+0.75$) and the average parsimony RF-distance ($+0.70$)---and it rises with the proportion of invariant sites ($+0.55$). The real alignments are both smaller and more information-dense per taxon, and the simulated alignments comparatively conserved; we report these as associations, not causal claims, and note that this ruggedness notion of difficulty is distinct from the pairwise-distance regression accuracy that is the subject of the main text. \Cref{fig:difficulty} contrasts the simulated and real difficulty distributions.

\begin{table}[t]
\centering
\small
\renewcommand{\arraystretch}{1.15}

\begin{tabular}{llccccc}
\toprule
\textbf{Corpus} & \textbf{Type} & $n$ & \textbf{Median} & \textbf{Mean} & \textbf{Max} & \textbf{\% $\ge 0.7$} \\
\midrule
Simulated test (full taxa)     & simulated & $362$ & $0.563$ & $0.535$ & $0.920$ & $16.3$ \\
Simulated test ($\le 30$ taxa) & simulated & $361$ & $0.278$ & $0.310$ & $0.900$ & $6.4$ \\
\midrule
1KITE (arthropod)              & real & $168$ & $0.165$ & $0.175$ & $0.607$ & $0.0$ \\
DS1--DS8 (Lakner)              & real & $8$   & $0.119$ & $0.154$ & $0.483$ & $0.0$ \\
OrthoMaM (mammal)              & real & $250$ & $0.044$ & $0.074$ & $0.628$ & $0.0$ \\
\bottomrule
\end{tabular}
\caption{Per-corpus predicted Pythia difficulty. $n$ is the number of scored alignments; median, mean, and maximum are of the per-alignment difficulty; ``\% $\ge 0.7$'' is the fraction in the conventional ``difficult'' zone.}
\label{tab:difficulty_full}
\end{table}

\end{document}